\documentclass[10pt,a4paper,oneside]{article}

\usepackage[a4paper,margin=20mm]{geometry}

\usepackage[T1]{fontenc}
\usepackage{newtxtext}
\usepackage[authoryear,round]{natbib}
\usepackage{microtype}

\usepackage{graphicx,needspace}
\usepackage{booktabs,tabularx,longtable,array,multirow}

\usepackage{amsmath,amssymb,amsfonts}
\usepackage{newtxmath}

\usepackage{xcolor}
\usepackage{caption}
\usepackage[
    colorlinks=true,
    linkcolor=black,
    citecolor=blue,
    urlcolor=blue
]{hyperref}

\newcommand{\titlelead}{When Medical Attributes Disagree:}
\newcommand{\titleend}{Testing Query-Specific Visual Judgment in Vision--Language Models}
\newcommand{\papertitle}{\titlelead\space\titleend}
\hypersetup{pdftitle={\papertitle},pdfauthor={Ruibo Hou and Wenhao Xu},pdfkeywords={Vision--language models; Medical image analysis; Visual question answering; Pairwise comparison; Joint accuracy},bookmarksnumbered=true}

\begin{document}
\begin{center}
{\Large\bfseries \titlelead\\[3pt]\titleend\par}
\vspace{4pt}
{\large Ruibo Hou\textsuperscript{\textdagger,*} \quad Wenhao Xu\textsuperscript{\textdagger}\par}
{\small Graduate School of Information Science and Engineering, Ritsumeikan University, Ibaraki, Osaka 567-8570, Japan\par}
{\footnotesize \textsuperscript{\textdagger}These authors contributed equally.\quad
\textsuperscript{*}Corresponding author: Ruibo Hou.\par
\href{mailto:is0539vv@ed.ritsumei.ac.jp}{is0539vv@ed.ritsumei.ac.jp} (R. Hou)\qquad
\href{mailto:is0759pf@ed.ritsumei.ac.jp}{is0759pf@ed.ritsumei.ac.jp} (W. Xu)\par}
\end{center}
\smallskip

\pdfbookmark[1]{Abstract}{frontabstract}\noindent\textbf{Abstract.}\enspace Which of two pulmonary nodules shows more spiculation, and which shows more lobulation? The same nodule may rank higher for both features, or each may rank higher for one. We asked how often vision--language models make two correct comparisons on the same image pair, one for each of two medical attributes. We evaluated five open-weight models from the Qwen3-VL and Gemma families, four general-purpose and one medically adapted, on 344 image pairs from lung computed tomography (CT), dermoscopy and breast ultrasound. For CT, models saw one axial slice per nodule, whereas readers rated the original examinations. Of 183 pairs with two questions, the reference annotations favoured the same image on 91 pairs and different images on 92. We presented the images together, asked each question separately and averaged candidate probabilities across four combinations of image order and answer mapping. All five models answered both questions correctly more often when the reference choices agreed (45--52 of 91 pairs) than when they differed (11--28 of 92). Across models, mean accuracy per question differed between groups by 4.0--15.4 percentage points and joint accuracy by 25.6--37.5 points. On pairs with different reference choices, majority voting on generated answers to the original questions resolved both questions in 264 of 460 model--pair observations. On this subset, voting and probability averaging differed on just one of 528 choices. Joint accuracy shows how often both comparisons are correct on pairs with two resolved choices. Coverage shows what fraction of all pairs contribute to that estimate.
\par
\par\smallskip
{\small\noindent\textbf{Keywords:} Vision--language models; Medical image analysis; Visual question answering; Pairwise comparison; Joint accuracy\par}
\section{Introduction}
\label{sec:introduction}

How often can a vision--language model (VLM) compare the same two medical images on two different attributes and get both comparisons right? Consider two pulmonary nodules on computed tomography (CT). Thin strands radiating from the margin may make spiculation more pronounced in one nodule, while rounded bulges make lobulation more conspicuous in the other. Radiologists rated these features separately in LIDC-IDRI \citep{armato2011}. Both can occur in the same nodule.

If one nodule ranks higher for both features, selecting it twice answers both questions correctly. If each ranks higher for one feature, selecting either twice gives exactly one correct answer. The distinction matters in image retrieval, where the feature of interest determines how cases are ranked. MONET, for example, uses concept scores to retrieve skin images \citep{kim2024}. Separate accuracy scores count successful comparisons for each feature. Joint evaluation requires knowing how often those successes occur on the same pairs and how many pairs yield two resolved choices.

MediConfusion asks the same question about two separately presented medical images \citep{sepehri2025}. Winoground requires two captions to be matched to a fixed image pair, and NaturalBench scores four image--question combinations jointly \citep{thrush2022,li2024}. MLLM-CompBench and the medical subset of VLM-SubtleBench score individual comparisons \citep{kil2024,kim2026subtle}. Other paired tests change the medical image or spatial description so that the correct answer changes \citep{madarapu2026swaps,qi2026}. For coexisting medical features, the same two questions can require the same choice on one pair of cases and different choices on another.

We asked how often five open-weight VLMs made both comparisons correctly on lung CT, dermoscopy and breast ultrasound images (Figure~\ref{fig:proof1}). For each attribute combination we grouped pairs according to whether the reference choices agreed (concordant pairs) or differed (opposing pairs). We measured agreement with the annotations for each question and for both together. We also examined how the results changed when models scored images individually, when we rephrased the questions and when a vote replaced the mean candidate probability.

For all five models, the gap between concordant and opposing pairs was larger for joint accuracy than for mean accuracy per question. On opposing pairs, voting on generated answers often left one or both questions unresolved. On pairs resolved by both rules, the choices almost always agreed.
\section{Related Work}
\label{sec:related-work}

\subsection{Assessing medical image attributes}

Evaluations of medical image interpretation often score each finding separately. On LIDC-IDRI, \citet{wang2026purevision} sampled questions for seven nodule attributes and reported PureVision's accuracy for each, including spiculation and lobulation. In dermoscopy, the Derm1M study evaluated DermLIP's zero-shot recognition of individual clinical features on Derm7pt \citep{yan2025derm}. Using Derm7pt images of naevi and melanomas, \citet{patricio2025} assessed CBVLM, which uses predicted concepts for classification, on features including streaks and regression structures.

Relative attribute ranking compares the strength of a visual feature across images \citep{parikh2011relative}. In the medical subset of VLM-SubtleBench, \citet{kim2026subtle} presented chest radiographs from different visits of the same patient. They asked about visible differences, such as which radiograph showed whiter lungs, and reported accuracy over individual comparison questions.

A related question is whether a model that grades disease risk correctly also identifies the findings used to assign the grade. Using fundus images from IDRiD and e-Ophta, \citet{tascon2022} studied diabetic macular oedema risk grades that depended on the presence and location of hard exudates. The authors measured accuracy on questions about exudates among correctly graded cases. They also measured grading accuracy when the model answered all related subquestions correctly.

\subsection{Joint evaluation of image choices}

Two answers can have the expected relationship even when both are wrong. In CARETS, a paraphrase preserves the expected answer, whereas negating a binary question can reverse it \citep{jimenez2022}. The consistency score checks whether predictions agree or differ as required. Comprehensive accuracy measures how often both predictions are correct.

In a medical visual question answering preprint, \citet{madarapu2026swaps} held the question and options fixed and presented two images separately, selecting the second image to require a different answer. They reported accuracy on each side of the pair, the proportion with both answers correct and the frequency of answer changes. Their guessing reference for two correct answers was $1/K^2$ for $K$ options.

Working with 622 spatial relation groups from VisMin \citep{awal2024}, \citet{qi2026} held the image pair fixed. They asked the model to choose an image for each of two opposing captions. They reported joint accuracy across all groups and among groups in which the model chose different images (their Table~4).

As in the medical comparisons in VLM-SubtleBench \citep{kim2026subtle}, we asked the model to choose between two images. We then asked a second question about a different attribute that could coexist with the first. The images stayed fixed across questions, and the annotations determined whether the correct choices coincided or differed. Within each group, we used the observed accuracy for each attribute to calculate the overlap expected under independence.

\subsection{Sensitivity to wording, order and scoring}

Estimates of sensitivity to wording depend on how response changes are counted. For chest radiographs, the PSF-Med preprint reports both the proportion of questions for which at least one paraphrase changes the binary answer and the proportion of individual question--paraphrase pairs with different answers \citep{sadanandan2026}. Image order can also affect predictions even when the correct choice is independent of position \citep{tian2025}. Tracking image identity across presentations distinguishes a change of image from a change of answer letter.

\citet{wienholt2026} varied the classification threshold on a continuous score derived from the probabilities of the yes and no tokens. In pairwise ranking, continuous scores can distinguish images assigned the same class. For direct comparisons, we ask whether changing the aggregation rule changes the selected image, the set of resolved pairs or both.
\section{Methods}
\subsection{Cohorts and reference attributes}
\label{sec:cohorts}

The reference image for each question was the one with the higher median reader rating on CT or the positive attribute label on dermoscopy or ultrasound.

We obtained LIDC-IDRI scans from The Cancer Imaging Archive (TCIA) \citep{armato2011,armato2015data}. We excluded 40 pilot patients. Uncertainty about early rating scales led us to exclude patients flagged for the initial release. We selected one pulmonary nodule from each of 120 patients. Three or four readers rated spiculation and lobulation from 1 (none) to 5 (marked) in the original CT examination. We retained half-grade medians. The models saw only the axial slice on which the 50\% consensus mask had the largest area. We showed an unmarked $512\times512$ crop with a lung window and a margin of at least 10~mm around the consensus bounding box (Appendix~\ref{app:a}).

We used one image from each of 480 Derm7pt cases (release v0) \citep{kawahara2019derm7pt} across the training, validation and test splits. We coded atypical pigment network, irregular pigmentation, irregular streaks and regression structures as binary attributes (Table~\ref{tab:coding}). Both typical and absent networks counted as negative for atypical network.

The BrEaST study reports 256 scans from 256 patients \citep{pawlowska2024breast}. We used the Breast-Lesions-USG collection from TCIA \citep{pawlowska2024data}. Of the 256 scans, 245 had a single eligible index mass. The models saw 88 full ultrasound images without mask overlays. The Breast Imaging Reporting and Data System (BI-RADS) descriptors were irregular shape, a non-circumscribed margin, posterior acoustic shadowing and calcification. We compared shadowing alone with no posterior feature, excluding enhancement and combined patterns. Calcification in a mass or duct counted as positive at the image level. We excluded indeterminate calcification labels from this task.
\subsection{Pair construction}
\label{sec:pair-construction}

\begin{figure}[p]
\centering
\includegraphics[width=\linewidth]{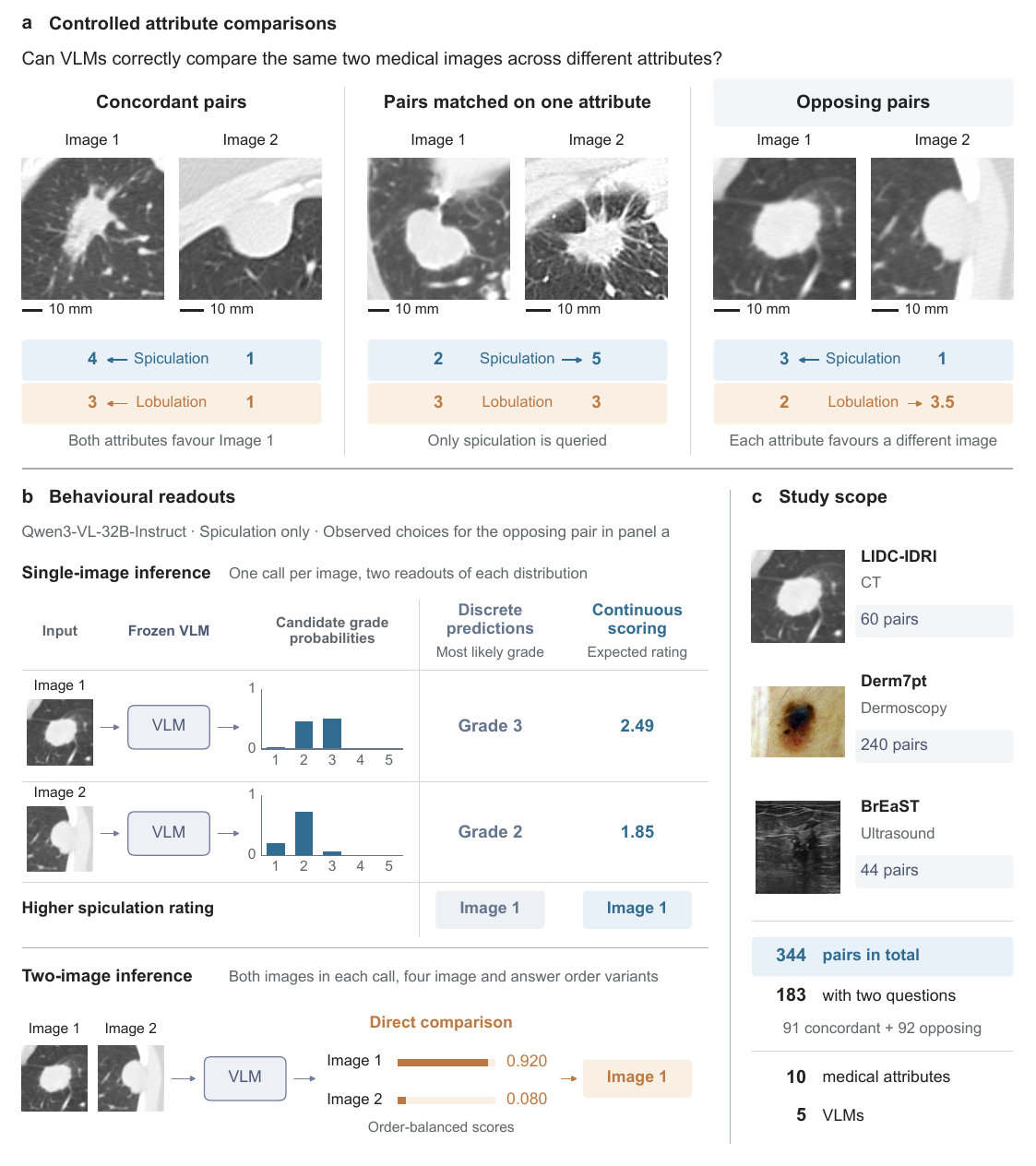}
\caption[Comparing two attributes on the same image pair]{\textbf{Comparing the same two medical images across attributes.}
\textbf{a,} Three LIDC-IDRI pairs illustrate how annotations determine the correct choices. In the concordant pair, both attributes favour Image~1. In the matched pair, both lobulation medians are 3, so only spiculation is queried. In the opposing pair, Image~1 has the higher spiculation rating and Image~2 the higher lobulation rating. Arrows point to the higher median reader rating (scale 1--5). Scale bars represent 10~mm.\par
\textbf{b,} Observed Qwen3-VL-32B results for the spiculation question alone on the opposing pair in a. The same single-image distributions yield discrete predictions of 3 and 2 and expected grades of 2.49 and 1.85 under continuous scoring. Direct comparison presents both images together. Mean probabilities aligned to image identity across four presentations are 0.920 and 0.080. All three readouts select Image~1.\par
\textbf{c,} Five models evaluated ten attributes across 60 CT, 240 dermoscopy and 44 breast ultrasound pairs. Of the 344 pairs, 183 supplied two questions (91 concordant and 92 opposing). CT crops and the ultrasound example are from LIDC-IDRI (\href{https://creativecommons.org/licenses/by/3.0/}{CC BY 3.0}) and BrEaST (\href{https://creativecommons.org/licenses/by/4.0/}{CC BY 4.0}), respectively \citep{armato2015data,pawlowska2024data}. The dermoscopic example is from Derm7pt \citep{kawahara2019derm7pt}.}\label{fig:proof1}
\end{figure}

In concordant pairs, the same image was correct for both attributes. In opposing pairs, each attribute favoured a different image. In pairs matched on one attribute (matched pairs), only the other attribute differed enough to query. In the rightmost example in Figure~\ref{fig:proof1}a, Image~1 had the higher median for spiculation (3 versus 1) and Image~2 for lobulation (3.5 versus 2). Both nodules in the centre example scored 3 for lobulation, leaving only spiculation to compare.

For CT, we selected ten pairs of each type per enrolment target (spiculation or lobulation). The target medians had to differ by at least two grades, with a reader range of at most two grades per nodule. The other attribute had no such range limit. Its medians had to differ by at least one grade in the same direction for concordant pairs or the opposite direction for opposing pairs. In matched pairs, they could differ by at most half a grade. We capped the ratio of larger to smaller median nodule diameter at 1.25.

For binary attributes, we asked about a feature only if one image was positive and the other negative. Splitting matched pairs by which attribute differed gave four groups per combination (Table~\ref{tab:pair-design}). We matched Derm7pt cases on the original diagnosis and selected 20 pairs per group. For BrEaST, we selected six pairs per group, matching on the dataset's \emph{Classification} field. Neither BI-RADS assessment category nor histological diagnosis was a matching criterion. The ratio of mass sizes, measured by the longest physical side of the tumour mask's bounding box, could not exceed 1.25.

For Derm7pt and BrEaST, a researcher confirmed eligibility after AI-assisted screening for image quality and target identification (Appendix~\ref{app:a}). We removed four shadowing--calcification pairs without replacement, retaining all six opposing pairs for this combination. The final ultrasound cohort comprised 24 benign and 20 malignant pairs. We fixed each cohort before its first recorded formal model score. The saved inputs, reference directions, image orders and answer mappings agreed with the frozen pair lists and presentation rules.
\begin{table*}[!htbp]
\centering
\caption{Controlled image pairs by medical attribute combination and pair type}
\label{tab:pair-design}
\small
\setlength{\tabcolsep}{3pt}
\renewcommand{\arraystretch}{1.22}
\begin{tabular*}{\linewidth}{@{\extracolsep{\fill}}lllrrrr@{}}
\toprule
& & & \multicolumn{4}{c}{Image pairs} \\
\cmidrule(l){4-7}
Dataset & Attribute A & Attribute B & Concordant & Matched & Opposing & Total \\
\midrule
LIDC-IDRI & Spiculation & Lobulation & 20 & 20 & 20 & 60 \\
\addlinespace[4pt]
Derm7pt & Atypical network & Irregular pigmentation & 20 & 40 & 20 & 80 \\
 & Atypical network & Regression & 20 & 40 & 20 & 80 \\
 & Irregular streaks & Regression & 20 & 40 & 20 & 80 \\
\addlinespace[4pt]
BrEaST & Irregular shape & Non-circumscribed margin & 6 & 12 & 6 & 24 \\
 & Posterior shadowing & Calcification & 5 & 9 & 6 & 20 \\
\midrule
\multicolumn{3}{@{}l}{\textbf{Total}} & \textbf{91} & \textbf{161} & \textbf{92} & \textbf{344} \\
\bottomrule
\end{tabular*}\par
\vspace{5pt}
\begin{minipage}{\linewidth}
\footnotesize\raggedright
Concordant pairs require the same image for both questions and opposing pairs require different images. Matched pairs include both targets and contribute one question each. Four exclusions left five concordant and nine matched shadowing--calcification pairs. All six opposing pairs remained (Appendix~\ref{app:a}).
\end{minipage}
\end{table*}
\subsection{Models and readouts}
\label{sec:models-readouts}

We evaluated five open-weight VLMs from two families. The four general-purpose models were the 4B, 8B and 32B Instruct variants of Qwen3-VL \citep{bai2025qwen} and Gemma~3 27B IT \citep{gemmateam2025}. The fifth was the multimodal MedGemma 27B IT, a Gemma~3 variant adapted for medical tasks \citep{sellergren2025medgemma}. We omit the Instruct and IT (instruction-tuned) suffixes in short model names.

We used frozen bfloat16 (BF16) weights and each model's native image processor and chat template. Each request defined one attribute and listed the allowed answers, each of which occupied one token in that context. We computed log probabilities over the full vocabulary in 32-bit floating point (FP32), then normalised over the allowed answers alone using a float64 softmax.

\Needspace{7\baselineskip}
For single-image inference, one call per image and attribute supplied both readouts (Figure~\ref{fig:proof1}b). Discrete predictions assigned the most probable grade (1--5) or class (0 for negative, 1 for positive), taking the lower value in a tie for first place. Continuous scoring used the expected grade under the fixed 1--5 coding for CT and the probability assigned to class~1 for binary attributes. The higher value determined the choice. For example, Qwen3-VL-32B assigned spiculation grades of 3 and 2 to the opposing pair in Figure~\ref{fig:proof1}a. The same two distributions gave expected grades of 2.49 and 1.85.

For direct comparison, we presented both images together and asked the model to choose one for the specified attribute. We crossed the two image orders with both assignments of answer letters A and B to image positions. We mapped the candidate probabilities back to image identity and chose the image with the higher mean probability across the four presentations. For the spiculation question in Figure~\ref{fig:proof1}b, these means were 0.920 for Image~1 and 0.080 for Image~2. This rule used candidate probabilities without parsing generated text. For all three readouts, exact equality of the two final scores gave a tied ranking.
\subsection{Outcomes and uncertainty}
\label{sec:outcomes-uncertainty}

We calculated ranking accuracy separately for each dataset, using all three pair types. We queried each attribute in a separate request for the 91 concordant and 92 opposing pairs. For the 161 matched pairs, we asked only about the attribute that differed. The 344 pairs comprised 688 cases across the three datasets and yielded 527 questions before varying model, wording or presentation order. We scored a correct ranking as 1, an incorrect ranking as 0 and a tie as 0.5. We averaged these scores within each pair and then across pairs, giving each pair equal weight. We calculated the tie rate over queries.

For pairs with two questions, joint accuracy measured how often both choices agreed with the reference annotations. We used direct comparison for the primary analysis and continuous scoring of individual images as a control. Crossing five models with six attribute combinations gave 30 settings per readout. We analysed concordant and opposing pairs separately. Within each setting, complete-pair coverage was $n/N$, where $N$ pairs were enrolled and $n$ had two resolved choices. A tie or an unresolved answer on either question excluded the pair from the joint counts. The frequent ties with discrete predictions would limit coverage under this rule.

We used $N_{ij}$ to count complete pairs with outcomes $i$ for attribute A and $j$ for B (1 for correct, 0 for incorrect). A \emph{switch} denotes different image choices for the two attributes. Neither request included the answer to the other. On opposing pairs, a correct switch gave two correct choices ($N_{11}$), choosing the same image twice gave exactly one ($N_{10}+N_{01}$), and switching in the wrong direction gave two errors ($N_{00}$). On concordant pairs, both correct choices pointed to the same image. We calculated joint accuracy $J$ and both marginal accuracies on the same complete pairs.
\[
J=\frac{N_{11}}{n},\qquad
p_A=\frac{N_{11}+N_{10}}{n},\qquad
p_B=\frac{N_{11}+N_{01}}{n}.
\]

For each model, we also summarised performance across attribute combinations within each group of two-question pairs. Mean accuracy per question was $(2N_{11}+N_{10}+N_{01})/(2n)$, using counts summed over combinations. The same-image rate was the fraction of complete pairs on which both choices identified the same image. We kept the two attribute accuracies separate within each combination when calculating the reference for joint accuracy.

The independence reference $p_Ap_B$ is the expected overlap of correct judgments if correctness on the two questions were independent at the observed marginal rates. We defined the joint residual as a proportion, $R=J-p_Ap_B$, and report $100R$ in percentage points (pp). A negative value indicates less overlap than expected under independence. At fixed margins, less overlap also means fewer pairs with two errors. This residual is the empirical covariance of the two binary correctness indicators, with denominator $n$. Appendix~\ref{app:b} relates it to the frequency of choosing the same image twice. We determined the sign of $R$ from $N_{11}N_{00}-N_{10}N_{01}$ to avoid rounding errors. If either marginal accuracy is zero or one, $R$ is necessarily zero.

We calculated $R$ separately for each attribute combination. For each dataset, model and readout, we then averaged the residuals on opposing pairs, weighting each combination by its number of complete pairs. In a post hoc analysis, we counted negative residuals among settings in which both unrounded marginal accuracies exceeded 50\% on the same complete opposing pairs.

\Needspace{4\baselineskip}
We estimated pointwise 95\% percentile confidence intervals (CIs) from 5,000 bootstrap samples of whole pairs, stratified by attribute combination, pair type and enrolment target (seed 42). Each pair retained both images, all queries, presentation orders and readouts. We recalculated marginal products, weights and paired differences in each sample. We required at least ten contributing pairs and finite estimates in at least 95\% of samples for a bootstrap interval.

We also applied Fisher's two-sided exact test of independence to each of the 60 contingency tables for opposing pairs, conditioning on both margins (SciPy 1.13.1). The CT tests pooled both enrolment targets, whereas the primary bootstrap preserved their separate sample sizes. We compared counts of negative residuals with unadjusted $p<0.05$ and counts with bootstrap CIs entirely below zero. These counts are descriptive because the models shared image pairs.
\subsection{Sensitivity analyses}
\label{sec:sensitivity}

We checked the stability of CT reference rankings in a post hoc analysis. For each two-question CT pair we removed one rating at a time from one nodule, recalculated the median and checked whether the ranking tied or reversed for either attribute. We kept the original pairs and model choices fixed.

CT enrolment required a larger minimum rating gap for the target attribute than for the other attribute on opposing pairs. We therefore calculated $R$ separately for pairs selected for spiculation and for lobulation, then averaged the two residuals in proportion to the number of complete pairs. The difference between the pooled residual and this average measures the contribution of differences in marginal accuracy between the two groups.

We also examined how wording and aggregation affected choices on opposing pairs. The underlying evaluation covered all 183 two-question pairs under both wordings. For each attribute we paraphrased only the question sentence, leaving the definition, scale, options and response instructions unchanged. Under each wording, we compared candidate means with voting on directly generated answers. We reused the direct comparison scores for the original questions. As an aggregation control, we also counted votes for the higher-scoring image in each presentation using the scores underlying each mean.

A tied score or an invalid generated answer contributed no vote. Both voting rules required at least three of four presentations to favour one image. A 2--2 split therefore left the question unresolved. For each wording and rule, coverage included all 460 model--pair observations in the denominator (five models on the same 92 opposing pairs). Joint accuracy included only observations with both choices resolved.

In a post hoc analysis of each wording, we calculated joint accuracy under probability averaging twice, first on all complete observations and then on the subset that generation voting also resolved. We then calculated joint accuracy under generation voting on that same subset. At each step, we divided the total number of joint successes by the total number of complete observations across models. On the shared subset, we also counted individual choices that differed between rules.

We tracked the sign of $R$ within each setting through these steps. We also counted settings with negative $R$ under both wordings and both rules, using each condition's own complete pairs. The wording and aggregation intervals used 5,000 whole-pair bootstrap samples stratified by attribute combination and pair type, omitting the CT enrolment target used in Section~\ref{sec:outcomes-uncertainty}.

Appendices~\ref{app:a}--\ref{app:d} describe cohort construction, statistical checks, response aggregation and exploratory analyses of model representations. Supplementary Tables~S1--S4 report detailed estimates, and Note~S1 lists the prompts. The Supporting Tables workbook gives concordant counts, results by condition on opposing pairs and comparisons on common complete pairs.
\section{Results}
\subsection{Attribute discrimination}
\label{sec:attribute-discrimination}

\begin{figure}[!htbp]
\centering
\includegraphics[width=\linewidth]{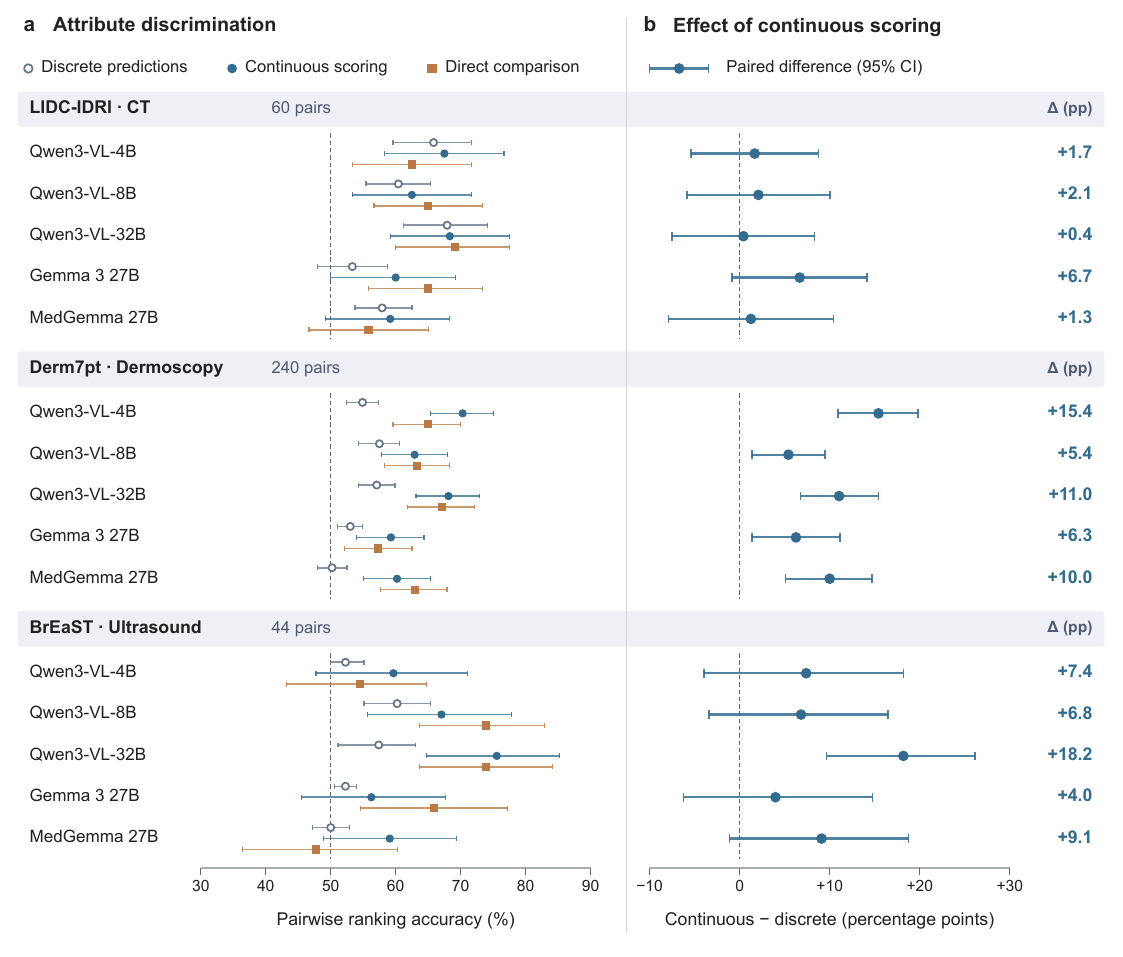}
\caption[Ranking accuracy across all pair types]{\textbf{Attribute discrimination across all pair types.}
\textbf{a,} Discrete predictions (open circles) rank images by the most probable grade or class. Continuous scoring (filled circles) uses the expected grade or positive-class probability from the same outputs. Direct comparison (squares) presents both images together, changing the input and task. The dashed line marks 50\% chance accuracy. Ties receive half credit. We averaged within pairs and weighted pairs equally in each dataset (60 CT, 240 dermoscopy and 44 ultrasound pairs).\par
\textbf{b,} Points show paired differences in percentage points (continuous scoring minus discrete predictions). The dashed line marks zero. Models share pairs within each dataset. In both panels, lines show pointwise 95\% percentile intervals from 5,000 whole-pair bootstrap samples stratified by attribute combination, pair type and enrolment target.}\label{fig:proof2}
\end{figure}

When we pooled the three pair types within each dataset, all five models had higher estimated ranking accuracy with continuous scores than with discrete predictions (Figure~\ref{fig:proof2}a). Six of the 15 paired differences had pointwise 95\% CIs entirely above zero, including all five on Derm7pt and Qwen3-VL-32B on BrEaST (Figure~\ref{fig:proof2}b).

For binary attributes, continuous scores preserve the ordering of images assigned different classes and can separate images assigned the same class. On Derm7pt, ranking accuracy for Qwen3-VL-4B rose from 54.90\% to 70.31\% across 240 pairs, a gain of 15.42~pp (95\% CI 10.94 to 19.79). For CT, the most probable and expected grades can rank nodules differently. Continuous scoring resolved all 55 ties in 100 queries for the same model, yet accuracy rose by only 1.67~pp (95\% CI $-5.42$ to $8.75$).
\subsection{Joint accuracy and image choices}
\label{sec:joint-accuracy}

On the 183 pairs with two questions, mean accuracy per question was 4.0--15.4~pp higher on concordant than on opposing pairs. Across the five models, the corresponding differences in joint accuracy ranged from 25.6 to 37.5~pp (Table~\ref{tab:opposing-choices}). For Qwen3-VL-32B, mean accuracy per question was 67.0\% versus 63.0\%, while joint accuracy was 56.0\% versus 30.4\%. The two groups comprised different cases.

Gemma~3 chose the same image twice on 73/91 concordant pairs and 75/92 opposing pairs. On the concordant pairs, those repeated choices gave 45 joint successes and 28 double errors. On the opposing pairs, each repeated choice gave exactly one correct answer (Table~\ref{tab:full-counts}).

\begin{figure}[p]
\centering
\includegraphics[width=\linewidth]{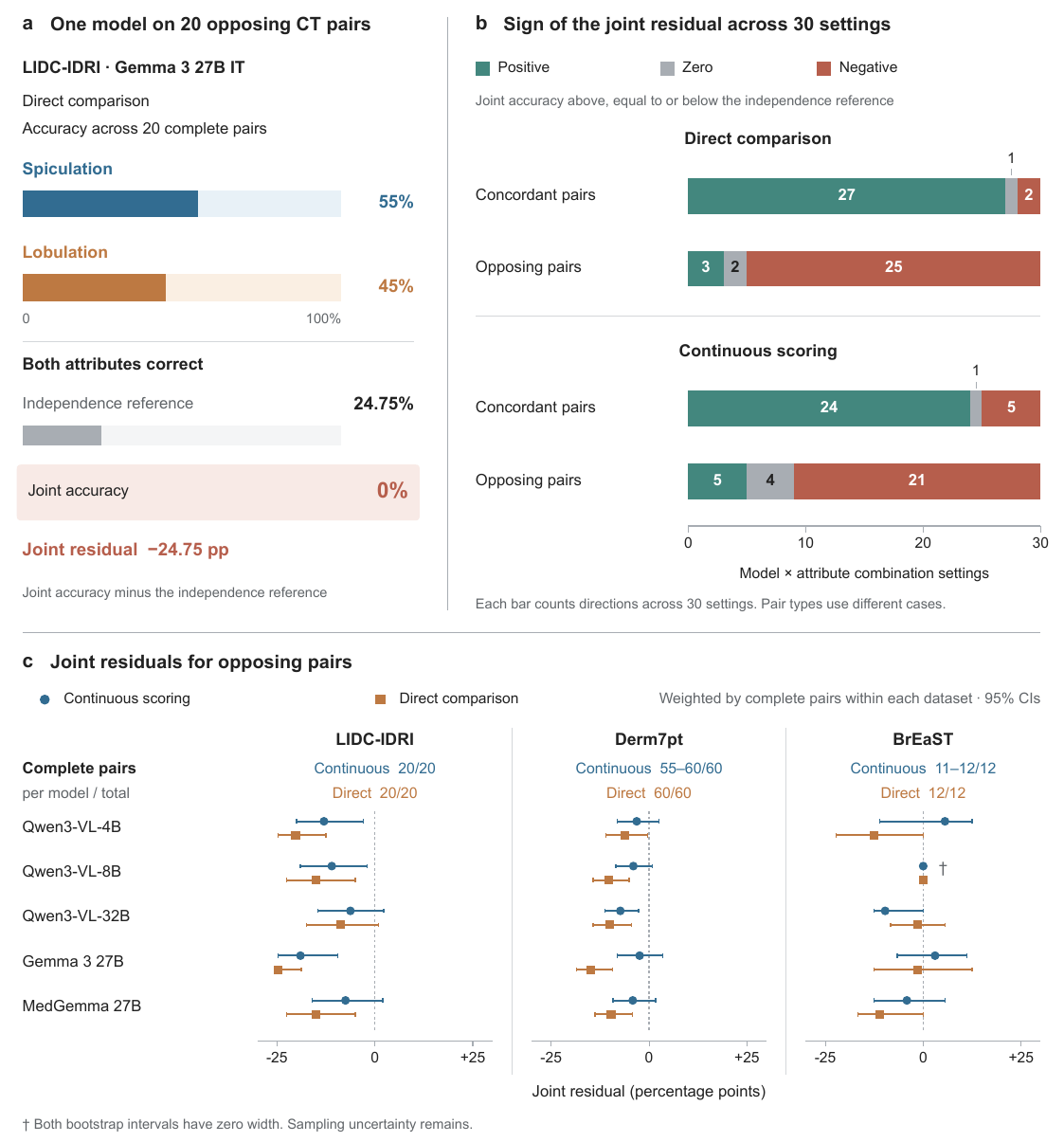}
\caption[Joint accuracy for concordant and opposing pairs]{%
\textbf{How often were both attribute judgments correct?}
Joint accuracy ($J$) is the proportion of complete pairs with both judgments correct. A pair is complete if both judgments are resolved. The joint residual $R=J-p_Ap_B$ compares $J$ with the product of the marginal accuracies on the same pairs. We report $100R$ in percentage points (pp).\par\noindent
\textbf{a,} Gemma 3 27B IT chose the same nodule twice in all 20 opposing CT pairs under direct comparison with the original questions. This agreed with the reference for spiculation in 11 pairs and for lobulation in the other nine.\par\noindent
\textbf{b,} Each bar counts positive, zero and negative residuals across 30 settings (five models and six attribute combinations). The two groups contain different cases. Counts describe direction only.\par\noindent
\textbf{c,} Circles show continuous scoring and squares show direct comparison on opposing pairs. Each point represents one dataset, model and readout (30 points in total). Residuals were averaged across attribute combinations, weighted by the number of complete pairs in each. Direct comparison retained all 20 LIDC-IDRI, 60 Derm7pt and 12 BrEaST pairs for every model. Continuous scoring retained 20/20, 55--60/60 and 11--12/12 pairs, respectively. Lines show pointwise 95\% confidence intervals from 5,000 stratified whole-pair bootstrap samples. $\dagger$ For Qwen3-VL-8B on BrEaST, both intervals collapsed to zero under resampling of the observed pairs.}
\label{fig:proof3}
\end{figure}

\begin{table}[!htbp]
\centering
\caption{Individual and joint accuracy and same-image rates under direct comparison (\%)}\label{tab:opposing-choices}
\small\setlength{\tabcolsep}{2pt}\renewcommand{\arraystretch}{1.16}
\begin{tabular*}{\linewidth}{@{\extracolsep{\fill}}l*{6}{r}@{}}
\toprule
& \multicolumn{2}{c}{Mean accuracy per question} & \multicolumn{2}{c}{Joint accuracy} & \multicolumn{2}{c}{Same-image rate} \\
\cmidrule(lr){2-3}\cmidrule(lr){4-5}\cmidrule(l){6-7}
Model & Concordant & Opposing & Concordant & Opposing & Concordant & Opposing \\
\midrule
Qwen3-VL-4B & 69.2 & 59.2 & 57.1 & 25.0 & 75.8 & 68.5 \\
Qwen3-VL-8B & 63.7 & 56.0 & 49.5 & 19.6 & 71.4 & 72.8 \\
Qwen3-VL-32B & 67.0 & 63.0 & 56.0 & 30.4 & 78.0 & 65.2 \\
Gemma 3 27B & 59.3 & 52.7 & 49.5 & 12.0 & 80.2 & 81.5 \\
MedGemma 27B & 67.0 & 51.6 & 52.7 & 15.2 & 71.4 & 72.8 \\
\bottomrule
\end{tabular*}\par\smallskip
\begin{minipage}{\linewidth}\footnotesize\raggedright
Each model resolved both original questions on all 91 concordant and 92 opposing pairs after averaging candidate probabilities over four presentations per question. Mean accuracy uses 182 and 184 questions, respectively. Joint accuracy counts pairs with both answers correct. The same-image rate counts pairs with the same image chosen twice, irrespective of correctness. Table~\ref{tab:full-counts} gives the counts.
\end{minipage}
\end{table}
\Needspace{5\baselineskip}
On opposing CT pairs, joint accuracy ranged from 0/20 to 5/20. Gemma~3 27B chose the same nodule for both questions in every pair (Figure~\ref{fig:proof3}a). Its choice agreed with the spiculation rating in 11 pairs and the lobulation rating in the other nine. At these marginal accuracies of 55\% and 45\%, the independence reference was 24.75\% ($J=0/20$, $100R=-24.75$~pp, 95\% CI $-25.00$ to $-18.75$). Qwen3-VL-4B also scored 0/20. It chose the same nodule twice in 18 pairs and switched in the wrong direction in two.

\Needspace{5\baselineskip}
With direct comparison, joint accuracy exceeded the product of the two marginal accuracies in 27 of 30 concordant settings and fell below it in 25 of 30 opposing settings (Figure~\ref{fig:proof3}b). With continuous scoring of individual images, the corresponding counts were 24 and 21. The Supporting Tables workbook gives the concordant counts by setting, and Supplementary Table~S2 gives the opposing counts.

Continuous scoring retained 20/20 opposing CT pairs, 55--60/60 dermoscopy pairs and 11--12/12 ultrasound pairs (Figure~\ref{fig:proof3}c). In CT, both attributes differed by at least two grades in nine concordant pairs but only one opposing pair. In direct comparisons, all five models had negative residuals on opposing pairs within each enrolment target and on the subset with stable reference rankings (Appendix~\ref{app:b}).

\Needspace{4\baselineskip}
The overall difference in joint accuracy varied by attribute combination. On Derm7pt, Qwen3-VL-4B answered both questions about atypical network and irregular pigmentation correctly on 14/20 concordant and 4/20 opposing pairs. For atypical network and regression, it answered 14 and 15 questions correctly on the 20 concordant pairs, with 12 joint successes. On the 20 opposing pairs, the corresponding counts were 15, 17 and 13. Here joint accuracy slightly exceeded the marginal product even on opposing pairs (65\% versus 63.75\%).

\Needspace{4\baselineskip}
On six opposing BrEaST pairs, Qwen3-VL-32B and Gemma~3 each answered four shadowing questions and five calcification questions correctly under direct comparison. The correct answers overlapped on three pairs for Qwen3-VL-32B and four for Gemma~3, on opposite sides of the same 55.56\% reference. Gemma~3 also made both errors on one pair, whereas Qwen3-VL-32B never did.

\Needspace{4\baselineskip}
In the post hoc subset analysis, both observed marginal accuracies under direct comparison exceeded 50\% in 11 opposing settings. Eight had negative residuals, including seven of the eight eligible dermoscopy settings. No CT setting qualified. With continuous scoring, 11 of 15 qualifying settings had negative residuals (Table~\ref{tab:subset}).

For the joint residual on opposing pairs, 5 of 20 available pointwise intervals for continuous scoring and 14 of 20 for direct comparison lay below zero. Of all 30 settings per readout, 2 and 9, respectively, had negative residuals and unadjusted two-sided Fisher $p$ values below 0.05. The two criteria disagreed in eight settings (Appendix~\ref{app:b}).

\Needspace{7\baselineskip}
\subsection{Question wording, response aggregation and evaluation coverage}
\label{sec:wording-readout}

\begin{figure}[!htbp]
\centering
\includegraphics[width=\linewidth]{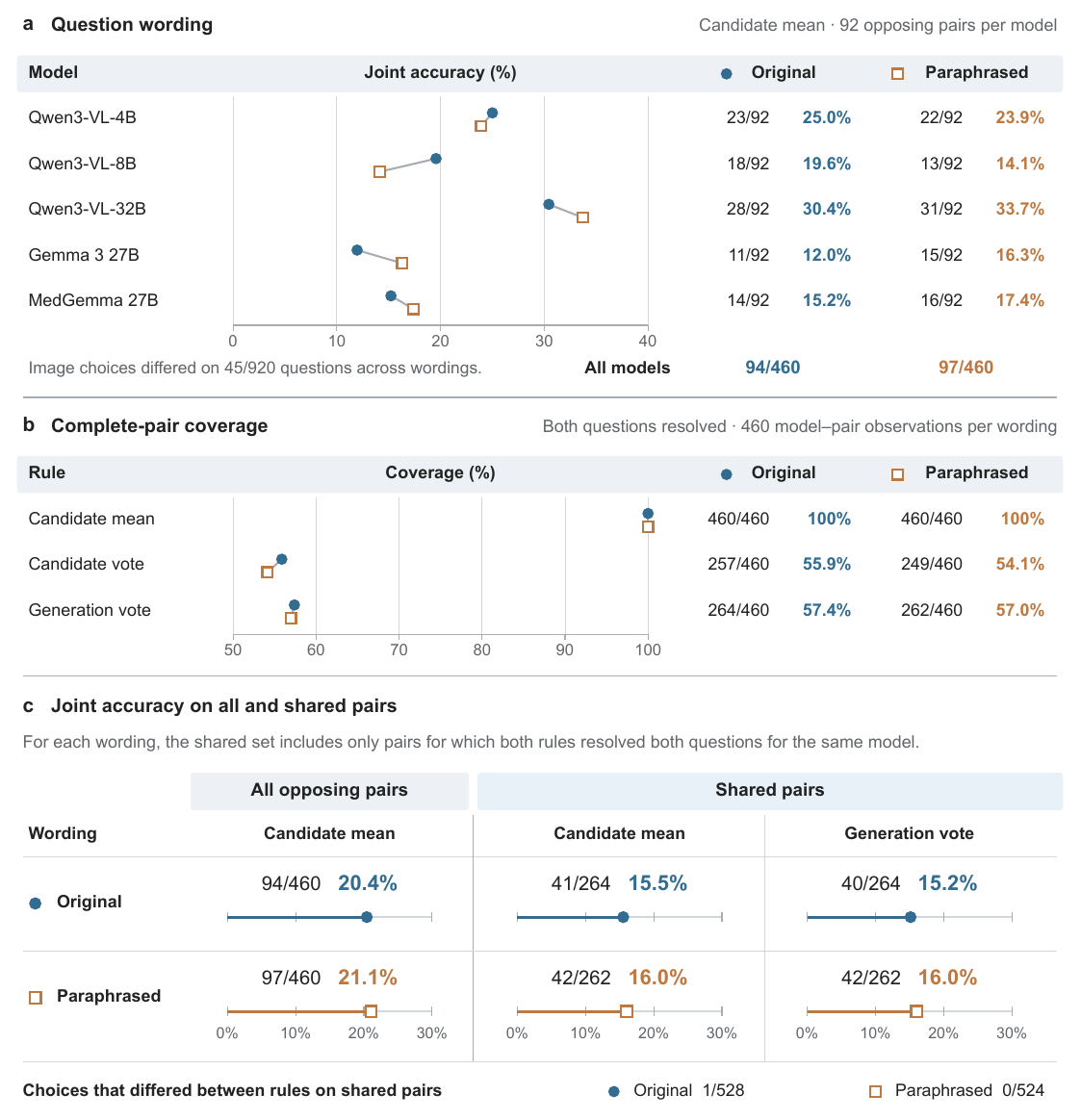}
\caption[Joint accuracy and coverage on opposing image pairs]{\textbf{Joint accuracy and coverage on opposing image pairs.}
Five models evaluated the same 92 pairs, yielding 460 model--pair observations per wording.
\textbf{a,} Joint accuracy under the candidate mean rule for the original and paraphrased questions.
\textbf{b,} Coverage is the proportion of observations with both questions resolved. Candidate vote and generation vote each require at least three of four presentations to favour one image per question.
\textbf{c,} Within each wording, the first two columns compare the candidate mean on all observations and on those resolved by both the mean and generation voting. The last two columns compare the rules on this shared subset. Counts are pooled across models.}\label{fig:proof4}
\end{figure}

On the 92 opposing pairs, paraphrasing each question once changed 5--13 of 184 image choices per model under the candidate mean rule (45/920 overall). Both answers were correct on 94/460 model--pair observations with the original questions and 97/460 with the paraphrases (Figure~\ref{fig:proof4}a). The largest changes in joint successes were a decrease from 18 to 13 for Qwen3-VL-8B and an increase from 11 to 15 for Gemma~3.

Candidate means resolved both questions on all 460 observations under each wording. Candidate votes retained 257 observations with the original questions and 249 with the paraphrases. Generation votes retained 264 and 262, respectively (Figure~\ref{fig:proof4}b). All generated answers were valid, but a 2--2 split left the question unresolved.

In the post hoc comparison, restricting the original candidate means to observations also resolved by generation voting changed joint accuracy from 94/460 (20.4\%) to 41/264 (15.5\%). On those same observations, generation voting gave 40/264 (15.2\%). Only one of 528 choices differed. For the paraphrases, restricting the means changed joint accuracy from 97/460 (21.1\%) to 42/262 (16.0\%). Generation voting gave the same 42 joint successes, with no differences in 524 choices (Figure~\ref{fig:proof4}c). Under both wordings, most of the difference in joint accuracy arose when the set of observations changed.
\Needspace{7\baselineskip}
\section{Discussion}
\label{sec:discussion}

For Qwen3-VL-32B, mean accuracy per question differed by only four percentage points between concordant and opposing pairs, yet joint accuracy differed by nearly 26 points. Exactly one answer was correct on 20 of 91 concordant pairs and 60 of 92 opposing pairs. Both joint successes (51/91 versus 28/92) and double errors (20/91 versus 4/92) were less frequent on opposing pairs. A pair with one correct answer contributes one success in two questions but no joint success (Table~\ref{tab:full-counts}).

Whether the same choice can be correct twice depends on the cases. Spiculation and lobulation can coexist, so one nodule may rank higher on both features in one pair, while each nodule ranks higher on a different feature in another. \citet{kim2026subtle} asked about individual differences between chest radiographs from two visits. In the medical image swaps of \citet{madarapu2026swaps}, the question stays fixed and the correct answer changes with the image. In the spatial comparisons of \citet{qi2026}, two opposing descriptions point to different images in a fixed pair. Here the same two questions allow us to compare concordant and opposing pairs without changing the wording.

Within dermoscopy, the direction of the gap in joint accuracy varied by attribute combination. For Qwen3-VL-4B, joint accuracy was much higher on concordant pairs for atypical network and irregular pigmentation. For atypical network and regression, it was slightly higher on opposing pairs. The two combinations involved different lesions. A conspicuous lesion could attract both choices, particularly when features share visual cues. The relative difficulty of the two judgments may also vary from pair to pair. The similar pattern of residuals when models scored images individually makes a preference for one position in a two-image display an unlikely sole explanation.

The network and regression questions illustrate what joint accuracy adds when both individual accuracies are known. On the 20 opposing pairs, Qwen3-VL-32B answered 14 network questions and 16 regression questions correctly. Both answers were correct on ten pairs, the smallest possible overlap given those totals. The model chose different images on those ten pairs and made one error on each of the other ten. At fixed margins, each additional joint success would have come with an additional double error. The residual $R$ is the empirical covariance of the two correctness indicators. The excess frequency of choosing the same image twice follows algebraically from $R$ (Appendix~\ref{app:b}).

On Derm7pt, continuous scores separated images assigned to the same binary class and improved ranking accuracy. On CT, resolving all discrete ties for Qwen3-VL-4B made little difference to accuracy. In direct comparisons, the aggregation rule also determined which pairs contributed to joint accuracy. On opposing pairs, generation voting sometimes left a question unresolved even when probability averaging got both comparisons right. For the original questions (Figure~\ref{fig:proof4}c), probability averaging gave two correct answers on 53 of the 196 model--pair observations that generation voting left incomplete (27.0\%), compared with 41 of the 264 it retained (15.5\%).

\Needspace{7\baselineskip}
We recommend reporting results separately for concordant and opposing pairs within each attribute combination. For each group, reporting how many enrolled pairs yielded two resolved choices makes coverage explicit. Both attribute accuracies should use the same complete pairs as joint accuracy. When two response rules differ in coverage, a comparison of accuracy and individual choices on the pairs they both resolve helps separate changes in the answers from changes in the set of pairs evaluated.
\subsection{Limitations}
\label{sec:limitations}

Readers rated CT nodules on the original examination, whereas models saw one axial slice. A stable reference ranking can depend on features visible only on other slices. Large rating gaps for both attributes were more common on concordant pairs. Enrolment quotas and matching also shaped the case mix, so the groups may have differed in difficulty.

Derm7pt did not allow reliable patient linkage. Repeated patients could affect resampling and probe evaluation. BrEaST case identifiers served as patient proxies, and each opposing ultrasound combination contained only six pairs. Models shared image pairs, so counts of settings are descriptive.

We tested five checkpoints from two families with fixed answer options and one paraphrase per attribute. The final choices measure agreement with the reference annotations. A question can change the probabilities assigned to the two images while leaving their order unchanged.
\section{Conclusion}
\label{sec:conclusion}

Across five vision--language models, accuracy on individual attribute questions gave an incomplete account of how often both comparisons were correct on the same medical image pair. Joint accuracy was consistently higher overall when the two attributes favoured the same image, although the difference varied across attribute combinations. On opposing pairs, generation voting resolved fewer pairs than probability averaging, but the two rules made nearly identical choices on pairs that both resolved. Reporting individual and joint accuracies together with coverage provides a fuller assessment of query-specific visual judgment.
\Needspace{9\baselineskip}
\section*{Declarations}
\begingroup\small
\noindent\textbf{Ethics.} We analysed existing images and annotations from three publicly available datasets. We recruited no participants and collected no new patient data. Under \href{https://www.ritsumei.ac.jp/research/common/file/ethics/ethics-handbook.pdf\#page=27}{Ritsumeikan University's guidance} on the reuse of widely used, generally available research data, we determined that this secondary analysis did not require a separate ethics application. The original LIDC-IDRI study obtained local institutional review board approval \citep{armato2011}. The BrEaST investigators reported ethics approval (2/BNR/2022) and a waiver of written informed consent for retrospectively collected, anonymised data \citep{pawlowska2024breast}.

\smallskip\noindent\textbf{Data availability.} LIDC-IDRI and BrEaST are available from The Cancer Imaging Archive \citep{armato2015data,pawlowska2024data}. Access to the dermoscopy data is subject to the terms of the \href{https://derm.cs.sfu.ca/}{Derm7pt project} \citep{kawahara2019derm7pt}. The Supplementary Materials and Supporting Tables contain aggregate results. We do not distribute the source datasets.

\smallskip\noindent\textbf{CRediT authorship contribution statement.} \textbf{Ruibo Hou and Wenhao Xu:} Conceptualization, Methodology, Writing -- review \& editing. \textbf{Ruibo Hou:} Software, Investigation, Formal analysis, Visualization, Writing -- original draft. \textbf{Wenhao Xu:} Validation.

\smallskip\noindent\textbf{Funding.} This research received no specific funding.

\smallskip\noindent\textbf{Declaration of competing interest.} The authors declare no competing interests.
\par\smallskip\noindent\textbf{Acknowledgements.}
We thank the National Cancer Institute and the Foundation for the National Institutes of Health for their critical role in creating the freely available LIDC/IDRI database used in this study.
\par\medskip\noindent\textbf{Declaration of generative AI use}\par\nobreak\smallskip\noindent
The authors used ChatGPT and Codex (OpenAI) to assist with literature searches, drafting the manuscript and typesetting in LaTeX. The authors reviewed and edited the material and take responsibility for the content.
\par\endgroup
\begingroup
\Needspace{10\baselineskip}
\renewcommand{\bibfont}{\small}\setlength{\bibsep}{2pt plus 0.3pt}
\pdfbookmark[1]{References}{reflist}
\bibliographystyle{elsarticle-harv}
\bibliography{references}
\endgroup
\clearpage
\appendix
\counterwithin{table}{section}
\counterwithin{figure}{section}
\counterwithin{equation}{section}
\renewcommand{\theHfigure}{app.\Alph{section}.\arabic{figure}}
\renewcommand{\theHtable}{app.\Alph{section}.\arabic{table}}
\renewcommand{\theHequation}{app.\Alph{section}.\arabic{equation}}
\makeatletter
\renewcommand{\@seccntformat}[1]{\ifnum\pdfstrcmp{#1}{section}=0 Appendix \thesection.\quad\else\csname the#1\endcsname\quad\fi}
\makeatother
\section{Dataset construction and inference protocols}\label{app:a}
\subsection{Cohort selection and attribute definitions}
We constructed the groups in Table~\ref{tab:pair-design} using the coding in Table~\ref{tab:coding} and seed 42 for selection priorities.

\paragraph{Lung CT.}
We clustered annotations within each scan using \texttt{pylidc} 0.2.3. A nodule required three or four annotations, each with integer ratings from 1 to 5 for spiculation, lobulation, malignancy, sphericity, margin, texture and subtlety. Each annotation required a finite, positive diameter. We converted the maximum within-contour distance across axial slices to millimetres using in-plane pixel spacing and took the median across annotations. No other individual size threshold applied.

After pilot exclusions, 1,283 nodules from 650 patients met these criteria. We retained a patient only if every scan had a value of false for \texttt{Scan.is\_from\_initial}. This precaution left 863 nodules from 413 patients. The flag cannot identify individual errors in the ratings.

Within each enrolment target, pair type and unordered patient pair, we first preferred two-question pairs with reader ranges of at most two grades for both attributes, then pairs with target ranges of at most one grade. We ranked alternatives by increasing $0.1(g-2)+0.1r+\ln d$, where $g$ is the target gap, $r$ the larger target range and $d$ the ratio of larger to smaller median diameter ($d\leq1.25$). We broke ties in seeded order.

An integer programme allowed each patient to appear once. It maximised the common quota up to ten pairs per group, then maximised the counts meeting the two preferences in sequence. The last step sought to balance the six groups on $g$, $r$, log mean diameter, $\ln(d)/0.25$, the mean and absolute difference in malignancy ratings, and the signs of differences in diameter and malignancy (ordered by decreasing target rating). The solver did not certify optimal balance (relative gap 0.126).

Quality checks left 49 of the 60 original pairs intact and led to 11 replacements. Both attributes met the two-grade range preference in 17 of 20 final concordant pairs and 14 of 20 opposing pairs. The median diameter ratio was 1.046 for concordant and 1.081 for opposing pairs. The median absolute difference in malignancy ratings was 0.5 grades in both groups.

\paragraph{Dermoscopy.}
We used each case and image path once. We excluded 23 of 480 proposed cases, 11 for severe obstruction and 12 for unresolved concerns about focus, glare, markings or obstruction. Reallocation prioritised retaining pairs, balancing matched attribute states and keeping test-set pairs. Ten partners of excluded cases passed screening but were not selected again. We retained 219 intact pairs and 447 cases and added 33 cases. The final cohort included 140 training, 80 validation and 260 test cases. Of the 120 negative cases in questions about atypical network, 67 had no network and 53 had a typical network.

\paragraph{Breast ultrasound.}
Of 256 scans, four lacked a single eligible tumour mask and seven had other suspicious lesions. Each case identifier mapped to one unique image file and served as a patient proxy. We removed four cases with ambiguous index masses along with their partners, leaving 44 pairs without rebalancing. This removed one concordant pair and three matched pairs queried for calcification. The median mass size ratio was 1.147 for concordant and 1.081 for opposing pairs. The shadowing--calcification group retained five concordant pairs, six queried only for shadowing, three only for calcification and six opposing pairs.

\begin{table}[!ht]
\centering
\caption{Reference attributes and coding rules}\label{tab:coding}
\small\renewcommand{\arraystretch}{1.15}\setlength{\tabcolsep}{3pt}
\begin{tabularx}{\linewidth}{@{}>{\raggedright\arraybackslash}p{36mm}>{\raggedright\arraybackslash}X>{\raggedright\arraybackslash}p{47mm}@{}}
\toprule
Attribute & Feature or positive category & Negative category \\
\midrule
\multicolumn{3}{@{}l}{\textbf{LIDC-IDRI}}\\
Spiculation & Thin strands radiating from the nodule border & --- \\
Lobulation & Rounded bulges along the nodule contour & --- \\
\addlinespace
\multicolumn{3}{@{}l}{\textbf{Derm7pt}}\\
Atypical network & Atypical pigment network & Absent or typical \\
Irregular pigmentation & Localised or diffuse irregular pigmentation & Absent, localised regular or diffuse regular \\
Irregular streaks & Irregular streaks & Absent or regular \\
Regression & Blue areas, white areas or both & Absent \\
\addlinespace
\multicolumn{3}{@{}l}{\textbf{BrEaST}}\\
Irregular shape & Irregular & Oval or round \\
Non-circumscribed margin & One or more of indistinct, angular, microlobulated or spiculated & Circumscribed \\
Posterior shadowing & Shadowing alone & No posterior feature \\
Calcification & In a mass or duct, anywhere in the image & None \\
\bottomrule
\end{tabularx}\par\smallskip
\begin{minipage}{\linewidth}\footnotesize\raggedright
For CT, we compared median reader ratings on a scale of 1 to 5, retaining half grades. Supplementary Note~S1 gives the wording used for each grade in the model prompts. Unknown binary labels were excluded for the relevant attribute. Enhancement and combined posterior patterns were ineligible for shadowing, and indefinable calcifications were ineligible for calcification.
\end{minipage}
\end{table}

\subsection{Models and inference protocols}
\paragraph{Displayed images.}
For CT we checked series identity, slice geometry and order, volume readability, masks and crops. Eight orientation problems and one slice location problem led to six direct replacements using the first compatible reserve pair and three rounds of rematching. Rematching excluded patients who failed quality checks, preserved quotas, maximised retention and then minimised the sum of reserve ranks.

We took the axial slice with the largest area of the 50\% consensus mask. A square crop extended at least 10~mm beyond the bounding box on each side. We applied a lung window centred at $-600$ Hounsfield units (HU) with a width of 1,500~HU and used bicubic interpolation to resize the crop to $512\times512$ pixels. Reconstructing the 120 crops from the original series and saved consensus masks reproduced every pixel of the archived inputs. No contours or labels were shown. Of the 120 nodules, 50 had three ratings and 70 had four. We could link both ratings within an annotation but could not identify the same reader across nodules. The original ratings did not provide a separate assessment of the displayed slice.

We checked 1,011 Derm7pt and 245 eligible BrEaST images automatically. We required readable files, side lengths of 64--4,096 pixels, at most 8,388,608 pixels and a greyscale standard deviation of at least one. We checked Derm7pt for duplicate paths and verified file sizes and modification times for BrEaST. AI-assisted screening flagged diagnostic text, acquisition markings, obstruction and ambiguous ultrasound targets. All 480 selected Derm7pt cases and 88 selected BrEaST cases had researcher-confirmed acceptance records. Screening did not change the attribute labels. Eligible images contained no diagnostic text and at most mild obstruction or acquisition markings. Ultrasound images also required a clearly identifiable index mass. We presented full ultrasound images without masks.

\paragraph{Model inputs.}
The five models in Table~\ref{tab:processors} used their native chat templates and image processors. The recorded environment included Python 3.11.18, PyTorch 2.7.1+cu118, Transformers 4.57.3 and Accelerate 1.12.0. Inference used frozen BF16 weights on CUDA with scaled dot-product attention and no weight quantisation. The 4B and 8B models ran on one RTX A6000 each and the larger models on two. 
Each model contributed 200 single-image and 400 paired CT presentations. We first scored Qwen3-VL-32B, then added the 4B and 8B models and finally the two Gemma models. We verified reused records against the original inputs, questions, option mappings, candidate tokens, logits, probabilities and timestamps. We counted each request once in the consolidated set of 3,000.

\paragraph{Analysis software.} We generated the plots from archived estimates using scripts written with assistance from OpenAI Codex.

\begin{table}[!ht]
\centering\caption{Model specifications and inference settings}\label{tab:processors}
\small\setlength{\tabcolsep}{3pt}\renewcommand{\arraystretch}{1.22}
\begin{tabular*}{\linewidth}{@{\extracolsep{\fill}}llrrl@{}}
\toprule
Repository & \shortstack[l]{Download\\revision prefix} & Vision blocks & Decoder blocks & Processor \\
\midrule
Qwen/Qwen3-VL-4B-Instruct & \texttt{ebb281ec70b0} & 24 & 36 & Qwen3VL \\
Qwen/Qwen3-VL-8B-Instruct & \texttt{0c351dd01ed8} & 27 & 36 & Qwen3VL \\
Qwen/Qwen3-VL-32B-Instruct & \texttt{0cfaf48183f5} & 27 & 64 & Qwen3VL \\
google/gemma-3-27b-it & \texttt{005ad3404e59} & 27 & 62 & Gemma3 \\
google/medgemma-27b-it & \texttt{2d3e00ea38b5} & 27 & 62 & Gemma3 \\
\bottomrule
\end{tabular*}\par\smallskip
\begin{minipage}{\linewidth}\footnotesize\raggedright
Prefixes identify the Hugging Face commits recorded in the download metadata for all 98 files, including all 44 weight shards. We did not independently recompute checksums for the weights. Qwen3VLProcessor used Qwen2VLImageProcessorFast with dynamic tiling, 16-pixel patches and spatial merging by two. Gemma3Processor used Gemma3ImageProcessor with $896\times896$ crops, 14-pixel patches and 256 projected tokens per crop.
\end{minipage}
\end{table}

\paragraph{From candidate scores to choices.}
Each question defined one attribute. For a single image the candidates were the integers 1--5 for CT and 0 or 1 for binary attributes. For two images the candidates were A and B. Each occupied one token in its prompt context. We applied log-softmax over the vocabulary in FP32, then normalised the candidate log probabilities alone using a float64 softmax. Supplementary Note~S1 gives the user messages, response instructions and option mappings.

For direct comparison, let $q_{io}$ denote the probability assigned to the first image in the stored pair after mapping the answer letters back to image identity. For binary attributes, the first stored image was positive for the first attribute queried. We presented each image in both positions under both letter mappings. The indices $i$ and $o$ specify the displayed image order and the assignment of letters to positions. The score for this image was
\begin{equation}\label{eq:mean}
\bar q=\tfrac14\sum_{i=1}^{2}\sum_{o=1}^{2}q_{io}.
\end{equation}
We chose the first image if $\bar q>0.5$, the second if $\bar q<0.5$ and recorded a tie at equality. For pairs with two questions we queried the attributes separately. Appendix~\ref{app:c} compares this rule with voting over the same four presentations.
\Needspace{9\baselineskip}
\section{Additional analyses of attribute and joint accuracy}\label{app:b}
\subsection{Discrete predictions and continuous scores}
For binary attributes, let $s$ denote the probability assigned to class~1. The discrete prediction is 1 when $s>0.5$ and 0 otherwise. If two images receive different predicted classes, ranking by $s$ preserves their order. If they receive the same class, a correct resolution of the tie gains half a point and an incorrect resolution loses half a point. These changes enter the pair average with weight one for a single question and one half for each of two questions.

For CT, the most probable grade and the expected grade $\sum_{g=1}^{5}g\,p_g$ can rank two nodules in opposite orders even when neither ranking is tied. The expectation depends on the integer coding of the five grades. The half grades in the references arise separately from reader medians.

Figure~\ref{fig:ties} counts ties by question. Supplementary Table~S1 gives accuracy by pair and by queried attribute. For example, continuous scoring removed all discrete ties for Qwen3-VL-8B on CT. Its overall ranking accuracy rose from 60.42\% to 62.50\%, while its accuracy for lobulation fell from 52\% to 46\%.

\par\medskip\noindent\begin{minipage}{\linewidth}
\captionsetup{type=figure}\centering
\includegraphics[width=\linewidth]{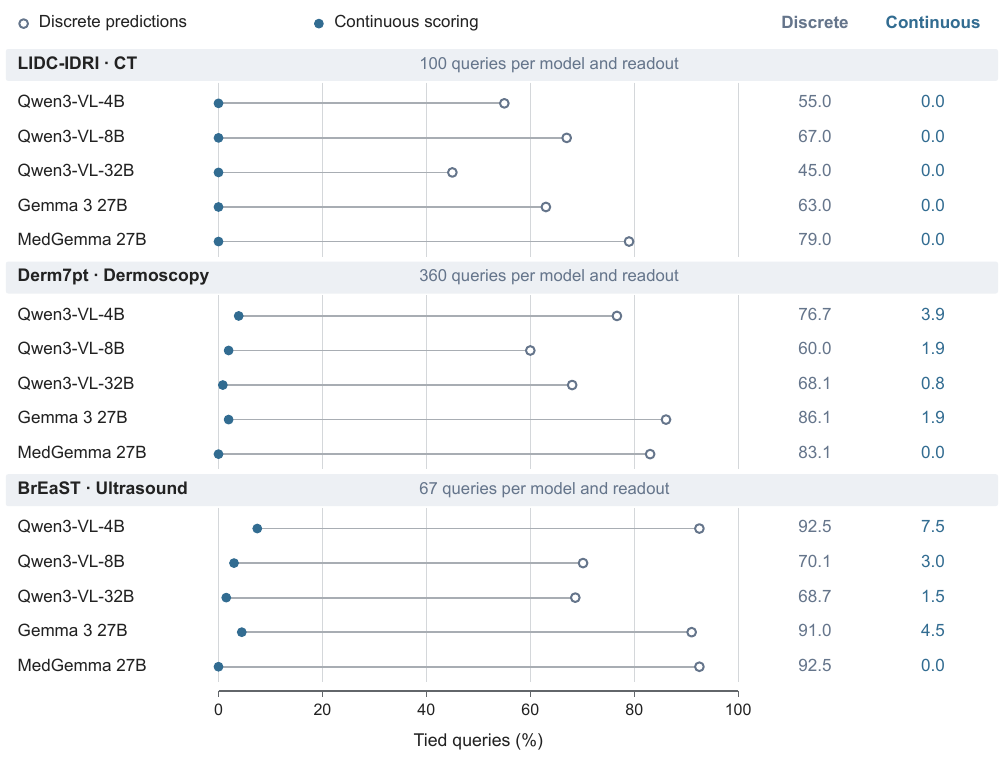}
\caption{\textbf{Ties under discrete and continuous scoring.}
Each line connects the tie rates under discrete predictions and continuous scoring for the same model and dataset. Both rates use the same single-image outputs and count all eligible questions, including both questions on concordant and opposing pairs. Denominators were 100 for CT, 360 for dermoscopy and 67 for breast ultrasound. Ties receive half credit for attribute discrimination. We calculated joint accuracy for continuous scoring and direct comparison separately, including a pair only if that readout resolved both choices.}\label{fig:ties}\end{minipage}\par

\paragraph{What the intervals cover.}
The original analysis sampled whole pairs with replacement at the observed size of each block. A block specified the attribute combination, pair type and, for CT, enrolment target. The two matched groups for binary attributes remained separate. All linked questions, presentations and readouts moved together. The 2.5th and 97.5th percentiles of 5,000 draws give pointwise limits conditional on the selected cohorts and fixed models. Paired differences use the contrast in each draw.

For opposing pairs with no double errors, every empirical resample has $N_{00}^*=0$ and $R^*=-N_{10}^*N_{01}^*/(n^*)^2\le0$ whenever $n^*>0$. Fisher's two-sided test instead conditions on both margins and sums the probabilities of tables no more probable than the observed table under independence. All eight disagreements between interval and test criteria in Supplementary Table~S2 had an upper limit below zero and $p\ge0.05$. Only three had no double errors. For Qwen3-VL-32B on opposing atypical network and regression pairs, $100R=-6.00$~pp (95\% interval $-12.00$ to $-1.25$~pp, two-sided Fisher $p=0.2675$).

\subsection{Joint accuracy across attribute combinations}
Figure~\ref{fig:native} separates the combinations averaged in Figure~\ref{fig:proof3}c. For each combination $c$ we formed the independence reference on the same $n_c$ complete pairs as joint accuracy. The dataset summary was $\sum_c n_cR_c/\sum_c n_c$. Pooling the marginal accuracies before multiplying them can give a different reference. On BrEaST, Qwen3-VL-8B had zero residuals under direct comparison for both combinations. On shape and margin, it answered all six shape questions and none of the margin questions correctly. On shadowing and calcification, it answered both questions correctly on four pairs. A constant margin forced $R=0$ in each combination.

\par\medskip\noindent\begin{minipage}{\linewidth}
\captionsetup{type=figure}\centering
\includegraphics[width=\linewidth]{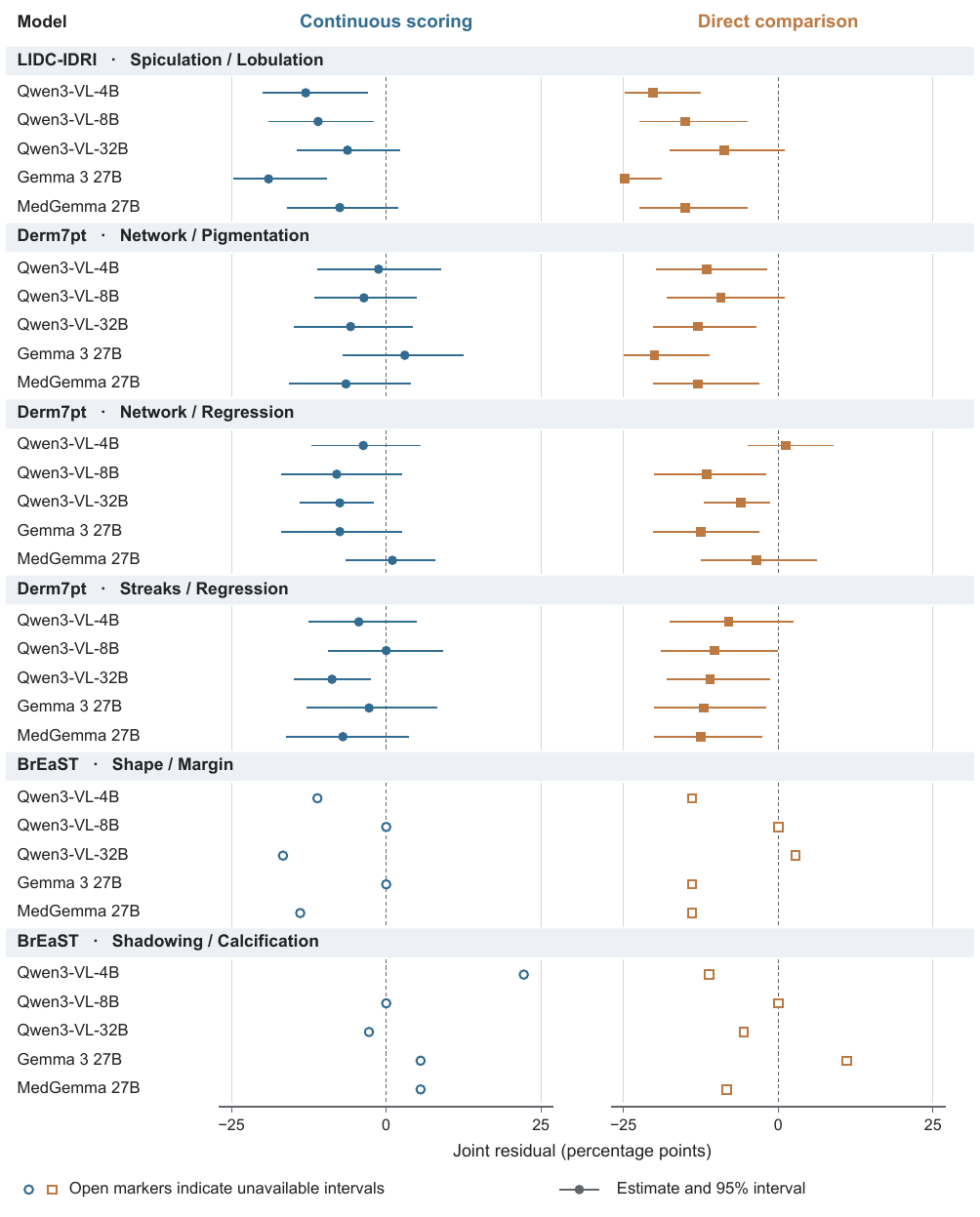}
\caption{\textbf{Joint residuals by attribute combination on opposing pairs.}
Points show $100(J-p_Ap_B)$ in percentage points. Horizontal lines give pointwise 95\% stratified whole-pair bootstrap intervals. The dashed lines mark zero. Open markers denote unavailable intervals for BrEaST, with six enrolled pairs per combination. Supplementary Table~S2 gives the four counts, denominators and fixed-margin tests.}\label{fig:native}\end{minipage}\par
\Needspace{10\baselineskip}
\subsection{Sensitivity to cohort composition and marginal accuracy}
\paragraph{CT reference rankings.}
Deleting any one rating preserved both rankings in 17/20 concordant and 16/20 opposing pairs. The other three and four pairs, respectively, could tie on one attribute. No deletion reversed a ranking. In this post hoc subset of 33 stable pairs, direct comparison yielded positive residuals for all five models on concordant pairs and negative residuals for all five on opposing pairs.

\paragraph{CT enrolment targets.}
The target attribute required a larger minimum rating gap. In 16 of 20 opposing pairs the other attribute differed by just one grade. To examine whether pooling targets accounted for the residual, we used weights $w_t=n_t/n$ for each target $t$ and wrote $\bar p_k=\sum_t w_t p_{k,t}$ for attribute $k$. The pooled residual separates into two terms,
\begin{equation}\label{eq:decomp}
 R_{\rm pool}=\underbrace{\sum_t w_t(J_t-p_{A,t}p_{B,t})}_{R_{\rm within}}
 +\underbrace{\sum_t w_t p_{A,t}p_{B,t}-\bar p_A\bar p_B}_{R_{\rm between}} .
\end{equation}
Resampling within targets preserves their counts but still uses pooled margins for the original estimate. Table~\ref{tab:ct-target} changes the reference while keeping the pairs fixed. Under direct comparison, all ten target-specific residuals were negative. Under continuous scoring, one was zero and one positive. The between-target term was at most 2.25~pp in absolute value. 
\begin{table}[!htbp]
\centering
\caption{Joint outcomes by enrolment target in the 20 opposing CT pairs}
\label{tab:ct-target}
\small
\setlength{\tabcolsep}{2.5pt}
\renewcommand{\arraystretch}{1.10}
\begin{tabular*}{\linewidth}{@{\extracolsep{\fill}}l*{12}{r}@{}}
\toprule
& \multicolumn{5}{c}{Spiculation target ($n=10$)} & \multicolumn{5}{c}{Lobulation target ($n=10$)} & \multicolumn{2}{c}{Overall ($n=20$)} \\
\cmidrule(lr){2-6}\cmidrule(lr){7-11}\cmidrule(l){12-13}
Model & $N_{11}$ & $N_{10}$ & $N_{01}$ & $N_{00}$ & $R$ & $N_{11}$ & $N_{10}$ & $N_{01}$ & $N_{00}$ & $R$ & $R_{\rm pool}$ & $R_{\rm within}$ \\
\midrule
\multicolumn{13}{@{}l}{\textbf{Direct comparison}} \\
Qwen3-VL-4B & 0 & 6 & 3 & 1 & $-18.00$ & 0 & 3 & 6 & 1 & $-18.00$ & $-20.25$ & $-18.00$ \\
Qwen3-VL-8B & 0 & 5 & 4 & 1 & $-20.00$ & 2 & 3 & 4 & 1 & $-10.00$ & $-15.00$ & $-15.00$ \\
Qwen3-VL-32B & 3 & 5 & 2 & 0 & $-10.00$ & 2 & 5 & 2 & 1 & $-8.00$ & $-8.75$ & $-9.00$ \\
Gemma 3 27B & 0 & 6 & 4 & 0 & $-24.00$ & 0 & 5 & 5 & 0 & $-25.00$ & $-24.75$ & $-24.50$ \\
MedGemma 27B & 0 & 3 & 5 & 2 & $-15.00$ & 1 & 4 & 4 & 1 & $-15.00$ & $-15.00$ & $-15.00$ \\
\midrule
\multicolumn{13}{@{}l}{\textbf{Continuous scoring}} \\
Qwen3-VL-4B & 2 & 4 & 4 & 0 & $-16.00$ & 2 & 3 & 4 & 1 & $-10.00$ & $-13.00$ & $-13.00$ \\
Qwen3-VL-8B & 0 & 7 & 3 & 0 & $-21.00$ & 3 & 3 & 2 & 2 & $0.00$ & $-11.00$ & $-10.50$ \\
Qwen3-VL-32B & 4 & 3 & 1 & 2 & $5.00$ & 0 & 8 & 2 & 0 & $-16.00$ & $-6.25$ & $-5.50$ \\
Gemma 3 27B & 0 & 5 & 4 & 1 & $-20.00$ & 1 & 2 & 7 & 0 & $-14.00$ & $-19.00$ & $-17.00$ \\
MedGemma 27B & 0 & 6 & 2 & 2 & $-12.00$ & 2 & 6 & 1 & 1 & $-4.00$ & $-7.50$ & $-8.00$ \\
\bottomrule
\end{tabular*}\par
\vspace{4pt}
\begin{minipage}{\linewidth}\footnotesize\raggedright
The first index denotes agreement with the CT study rating for spiculation and the second for lobulation (1, correct and 0, incorrect), regardless of enrolment target. Residual columns show $100R$ in percentage points. $R_{\rm pool}$ uses the product of the pooled marginal accuracies. $R_{\rm within}$ averages the two target-specific residuals with equal weights. Both use the same 20 pairs.
\end{minipage}
\end{table}

\paragraph{Selection on observed margins.}
The post hoc comparison in Table~\ref{tab:subset} uses the original complete pairs. Neither accuracy in this selection includes the matched pairs or the half credit for ties used in the full-cohort ranking analysis. Selection used observed accuracies before rounding.
\begin{table}[!htbp]
\centering
\caption{Joint residuals for opposing pairs when both observed marginal accuracies exceed 50\%}\label{tab:subset}
\small\setlength{\tabcolsep}{3pt}
\renewcommand{\arraystretch}{1.16}
\begin{tabular*}{\linewidth}{@{\extracolsep{\fill}}llrrrrr@{}}
\toprule
Readout & Dataset & All settings & Both $>50\%$ & $R<0$ & $R=0$ & $R>0$ \\
\midrule
Continuous scoring & LIDC-IDRI & 5 & 1 & 1 & 0 & 0 \\
Continuous scoring & Derm7pt & 15 & 10 & 9 & 0 & 1 \\
Continuous scoring & BrEaST & 10 & 4 & 1 & 1 & 2 \\
Direct comparison & LIDC-IDRI & 5 & 0 & --- & --- & --- \\
Direct comparison & Derm7pt & 15 & 8 & 7 & 0 & 1 \\
Direct comparison & BrEaST & 10 & 3 & 1 & 1 & 1 \\
\bottomrule
\end{tabular*}\par
\vspace{4pt}
\begin{minipage}{\linewidth}\footnotesize\raggedright
The post hoc subset requires $2(N_{11}+N_{10})>n$ and $2(N_{11}+N_{01})>n$ on the same complete pairs. Sign counts apply only to that subset. Dashes indicate no eligible settings. The selection uses point estimates, without testing either margin against chance.
\end{minipage}
\end{table}

\paragraph{Fixed margins and image choices.}
For fixed marginal accuracies, $\max(0,p_A+p_B-1)\le J\le\min(p_A,p_B)$. The same-image fraction is $1-p_A-p_B+2J$ on concordant pairs and $p_A+p_B-2J$ on opposing pairs. Substituting $p_Ap_B$ for $J$ gives the respective independence references. The excess over these references is $2R$ and $-2R$, respectively.

\Needspace{7\baselineskip}
\subsection{Counts underlying the group summaries}
Table~\ref{tab:full-counts} gives the counts behind Table~\ref{tab:opposing-choices}. Within either group, each pair with two correct answers contributes twice to the number of correct individual answers. A pair with one correct answer contributes once.
\begin{table}[!ht]
\centering
\caption{Joint outcomes and repeated image choices under direct comparison}\label{tab:full-counts}
\small\setlength{\tabcolsep}{2pt}\renewcommand{\arraystretch}{1.08}
\begin{tabular*}{\linewidth}{@{\extracolsep{\fill}}l*{8}{r}@{}}
\toprule
& \multicolumn{4}{c}{Concordant ($n=91$)} & \multicolumn{4}{c}{Opposing ($n=92$)} \\
\cmidrule(lr){2-5}\cmidrule(l){6-9}
Model & Both correct & One correct & Both wrong & Same image & Both correct & One correct & Both wrong & Same image \\
\midrule
Qwen3-VL-4B & 52 & 22 & 17 & 69 & 23 & 63 & 6 & 63 \\
Qwen3-VL-8B & 45 & 26 & 20 & 65 & 18 & 67 & 7 & 67 \\
Qwen3-VL-32B & 51 & 20 & 20 & 71 & 28 & 60 & 4 & 60 \\
Gemma 3 27B & 45 & 18 & 28 & 73 & 11 & 75 & 6 & 75 \\
MedGemma 27B & 48 & 26 & 17 & 65 & 14 & 67 & 11 & 67 \\
\bottomrule
\end{tabular*}\par\smallskip
\begin{tabular*}{\linewidth}{@{\extracolsep{\fill}}l*{9}{r}@{}}
\multicolumn{10}{@{}l}{\textit{Number of correct answers per opposing pair, by dataset}}\\
\toprule
& \multicolumn{3}{c}{CT ($n=20$)} & \multicolumn{3}{c}{Derm7pt ($n=60$)} & \multicolumn{3}{c}{BrEaST ($n=12$)} \\
\cmidrule(lr){2-4}\cmidrule(lr){5-7}\cmidrule(l){8-10}
Model & Both & One & Neither & Both & One & Neither & Both & One & Neither \\
\midrule
Qwen3-VL-4B & 0 & 18 & 2 & 22 & 34 & 4 & 1 & 11 & 0 \\
Qwen3-VL-8B & 2 & 16 & 2 & 12 & 43 & 5 & 4 & 8 & 0 \\
Qwen3-VL-32B & 5 & 14 & 1 & 19 & 39 & 2 & 4 & 7 & 1 \\
Gemma 3 27B & 0 & 20 & 0 & 7 & 48 & 5 & 4 & 7 & 1 \\
MedGemma 27B & 1 & 16 & 3 & 12 & 41 & 7 & 1 & 10 & 1 \\
\bottomrule
\end{tabular*}\par\smallskip
\begin{minipage}{\linewidth}\footnotesize\raggedright
Each entry counts pairs under the original questions, with candidate probabilities averaged across four presentations per question. The first three counts in each group sum to its size. The same-image count combines the pairs with two correct or two wrong answers in the concordant group and equals the number with one correct answer in the opposing group.
\end{minipage}
\end{table}
\section{Sensitivity to question wording and response aggregation}\label{app:c}
\subsection{Presentation order and unresolved responses}
For the order analysis we used all 344 pairs. After mapping each answer to image identity, we compared directions under both image orders at each fixed assignment of answer letters. We made the analogous comparison for answer order. We averaged the two comparisons for each question, then averaged questions within pairs and gave each pair equal weight. Four-way agreement required identical directions across all four presentations, treating a tie as a separate direction (Supplementary Table~S3A).

For wording and aggregation we retained the 183 pairs with two questions. The original candidate mean reused the direct comparison scores in Eq.~\eqref{eq:mean}. A candidate vote instead assigned one vote to the higher-scoring image in each presentation, with an abstention for an exact tie. A generation vote used the image identified in the generated answer. Either vote required three of four presentations to favour one image.

Figure~\ref{fig:aggregation} shows what happens when an unresolved question earns zero credit. A split vote can lower strict accuracy even when choices on the retained pairs agree. Complete-pair ranking accuracy averages the $2n$ individual credits for the $n$ complete pairs. Joint accuracy counts only pairs with two correct answers.

\par\medskip\noindent\begin{minipage}{\linewidth}
\captionsetup{type=figure}\centering
\includegraphics[width=\linewidth]{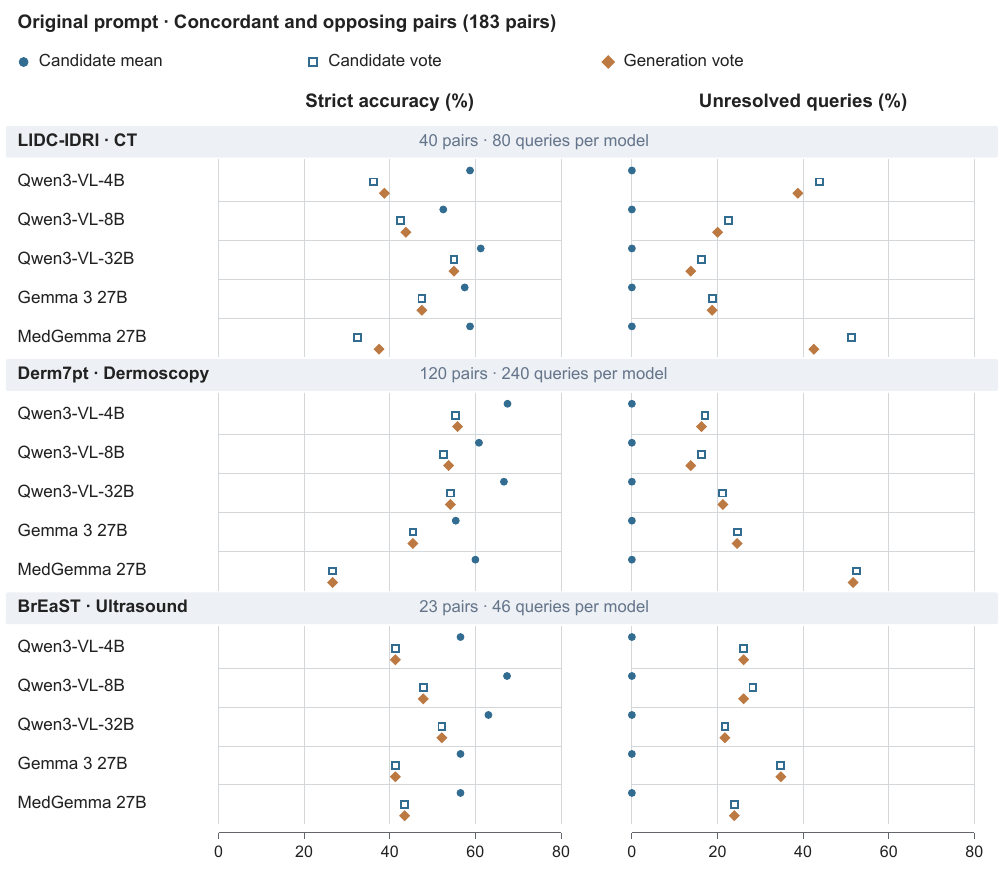}
\caption{\textbf{Ranking accuracy and unresolved responses under different aggregation rules.}
The original questions were asked on concordant and opposing pairs. Within each row the symbols show candidate means, candidate votes and generation votes from top to bottom. Unresolved answers earn zero credit. Strict accuracy (left) averages question credits within pairs and then across all enrolled pairs. The unresolved fraction (right) uses individual questions as the denominator. Figure~\ref{fig:proof4}b reports the fraction of opposing pairs with two resolved choices. Supplementary Table~S3B includes both wordings.}\label{fig:aggregation}\end{minipage}\par

\Needspace{7\baselineskip}
\subsection{Comparing choices on common complete pairs}
\paragraph{Response extraction.}
We generated at most 32 new tokens by greedy decoding without constraining the output vocabulary. We decoded only the continuation, removed special tokens and trimmed whitespace. The parser stripped backticks or bold markers and allowed a single leading answer, option or choice label followed by a colon. It accepted a terminal full stop, exclamation mark or Chinese full stop.

The remaining text had to identify one image. The parser accepted A or B, a numbered image, the first or second image, or a letter paired with a consistent image number. Matching ignored case and covered the entire response. Ambiguous answers, contradictory mappings and explanations would have cast no vote. All 14,640 generated answers were valid, so an unresolved generation vote arose from a 2--2 split.

\paragraph{Changing the rule.}
We restricted the comparisons in Table~\ref{tab:common} to the 92 opposing pairs. For each model and each pair of rules we counted pairs complete under each rule and under both. We then compared the two choices per common pair. Counting individual questions resolved by both rules also admits questions whose partner was unresolved.

\begin{table}[!ht]
\centering\caption{Coverage and changes in image choices on opposing pairs}\label{tab:common}
\small\setlength{\tabcolsep}{3pt}\renewcommand{\arraystretch}{1.24}
\begin{tabular*}{\linewidth}{@{\extracolsep{\fill}}llrrrrr@{}}
\toprule
& & \multicolumn{3}{c}{Complete pairs} & \multicolumn{2}{c}{Different choices} \\
\cmidrule(lr){3-5}\cmidrule(l){6-7}
First rule & Second rule & First & Second & Both & \shortstack[r]{Questions on\\common pairs} & \shortstack[r]{All shared\\questions} \\
\midrule
\multicolumn{7}{@{}l}{\textbf{Original questions}}\\
Mean & Generation vote & 460 & 264 & 264 & 1/528 & 2/678 \\
Mean & Candidate vote & 460 & 257 & 257 & 0/514 & 1/663 \\
Candidate vote & Generation vote & 257 & 264 & 257 & 0/514 & 0/663 \\
\addlinespace
\multicolumn{7}{@{}l}{\textbf{Paraphrased questions}}\\
Mean & Generation vote & 460 & 262 & 262 & 0/524 & 1/664 \\
Mean & Candidate vote & 460 & 249 & 249 & 0/498 & 1/651 \\
Candidate vote & Generation vote & 249 & 262 & 249 & 0/498 & 0/651 \\
\bottomrule
\end{tabular*}\par\smallskip
\begin{minipage}{\linewidth}\footnotesize\raggedright
Mean denotes the mean candidate probability after alignment to image identity. Counts sum observations for five models on the same 92 pairs (460 model--pair observations). The first fraction counts disagreements among both questions on pairs complete under both rules. The last fraction uses all questions resolved by both rules, irrespective of the other question.
\end{minipage}
\end{table}

\Needspace{9\baselineskip}
With the original CT questions, Qwen3-VL-4B resolved 25 questions under both candidate means and generation voting. Only 14 belonged to pairs complete under both rules. All 14 choices agreed. Restricting the means to these seven pairs changed $100R$ from $-20.25$ to $-24.49$~pp. In the model order of Table~\ref{tab:opposing-choices}, generation voting retained 58, 59, 62, 52 and 33 of 92 opposing pairs with the original wording and 64, 63, 60, 45 and 30 with the paraphrase. The only disagreement on a shared complete pair occurred for Qwen3-VL-32B with the original questions. The mean gave two correct answers and the vote gave one.

\paragraph{Joint residuals.}
Restricting candidate means to pairs also resolved by generation voting changed the sign category of $R$ in seven of 30 settings for the original wording and six for the paraphrase. Six and four changes, respectively, were to zero. The other three reversed sign. Replacing the means with votes on the same observations caused no further changes in sign category.

Using each condition's own complete pairs, the candidate mean gave negative $R$ in 25 of 30 settings per wording and 24 under both. In 20 settings, $R$ was negative under all four combinations of wording and candidate mean or generation vote. Four of the 12 settings with all four intervals had all upper limits below zero. For BrEaST shape and margin, Gemma~3 had negative $R$ only with the original candidate means. Perfect shape accuracy forced $R=0$ in the other three conditions (Supporting Tables, \emph{Opposing conditions}).

\paragraph{Changing the wording.}
We replaced the question sentence once per attribute while keeping the definition, options and response instructions fixed. With candidate means, 14 correct switches became repeated selections and 17 repeated selections became correct switches. Seven repeated selections became incorrect switches and seven changed in the reverse direction. No correct switch became an incorrect switch or vice versa. These transitions count pairs that changed outcome category. Counting individual choices instead gave 45 disagreements among 920 questions (Supporting Tables, \emph{Common pairs}).

The wording analysis resampled whole pairs within attribute combination and pair type. Unlike the primary analysis, it did not split CT pairs by enrolment target. The same choices can therefore yield different interval limits in the two analyses.
\section{Internal representations and supervised probing}\label{app:d}
\subsection{Sensitivity of internal representations}
For each of the 183 pairs with two questions, we retained the state of the last valid prompt token before generation for each attribute and each of the four presentations. This token follows both images and the question. Visual tokens precede the question, so causal attention prevents them from reading that later text. Stable visual token states across questions can follow from token order alone.

We matched requests that differed in one factor at a time, changing the queried attribute, the image order or the assignment of answer letters. For states $u$ and $v$ at the same boundary in the same model, we used
\begin{equation}
d(u,v)=1-\frac{u^\top v}{\lVert u\rVert_2\lVert v\rVert_2}.
\end{equation}
We averaged distances within each pair before averaging across opposing pairs in Figure~\ref{fig:states}. At the last raw boundary of Qwen3-VL-32B on Derm7pt, the mean distances were 0.0252 for a change of attribute, 0.0295 for image order and 0.0257 for answer order. A change in the question can alter the text representation itself. The text-only and paraphrase controls used one fixed opposing pair per dataset and cannot establish how these effects vary across cases. 

\par\medskip\noindent\begin{minipage}{\linewidth}
\captionsetup{type=figure}\centering
\includegraphics[width=\linewidth]{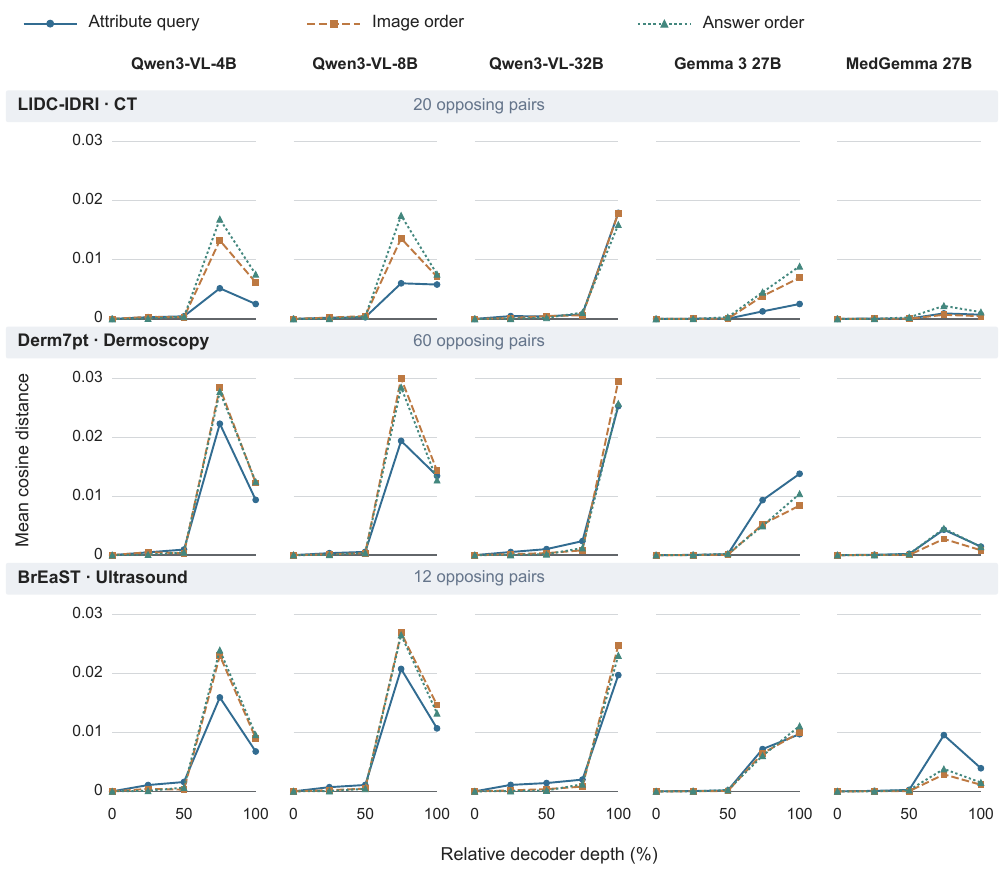}
\caption{\textbf{Sensitivity of hidden states to the query and presentation order.}
Curves show mean distances for the last prompt token on opposing pairs with images. We sampled after 0, 9, 18, 27 and 36 blocks for Qwen3-VL-4B and 8B, 0, 16, 32, 48 and 64 for 32B, and 0, 16, 31, 46 and 62 for both Gemma models. The axis divides completed blocks by total blocks. Intermediate states include earlier visual injections where applicable. The last state precedes final language normalisation. Equal relative depths need not represent equivalent computations.}\label{fig:states}\end{minipage}\par
\subsection{Supervised attribute decoding}
For this analysis each of the 688 images appeared alone with the neutral instruction in Supplementary Note~S1. We averaged visual tokens for each image in FP32. The vision output came from the last visual block before merger normalisation for Qwen3-VL and from the SigLIP encoder after its final layer normalisation for the Gemma models. We also sampled the merger or projector output. The two remaining sites were the pooled image tokens and the last prompt token after final decoder normalisation.

We kept the two images in each pair and any linked patient records together in five fixed folds shared across models and sites. Assignment balanced attribute combination, pair type, enrolment target and fold size (seed 42). Patient linkage was limited as described in Appendix~\ref{app:a}. We omitted missing labels only for the affected attribute. In BrEaST this affected four shadowing labels and one calcification label.

For each attribute, model and site, we estimated feature means and scales on labelled training cases in each fold. We fitted ridge regression to the CT medians ($\alpha=1$, Cholesky solver) without clipping predictions. For binary labels we fitted unweighted logistic regression with an L2 penalty ($C=1$, L-BFGS, tolerance $10^{-6}$, at most 1,000 iterations). Both models included an intercept. We ranked held-out pairs by their predicted scores, giving ties half credit.

\par\medskip\noindent\begin{minipage}{\linewidth}
\captionsetup{type=figure}\centering
\includegraphics[width=\linewidth]{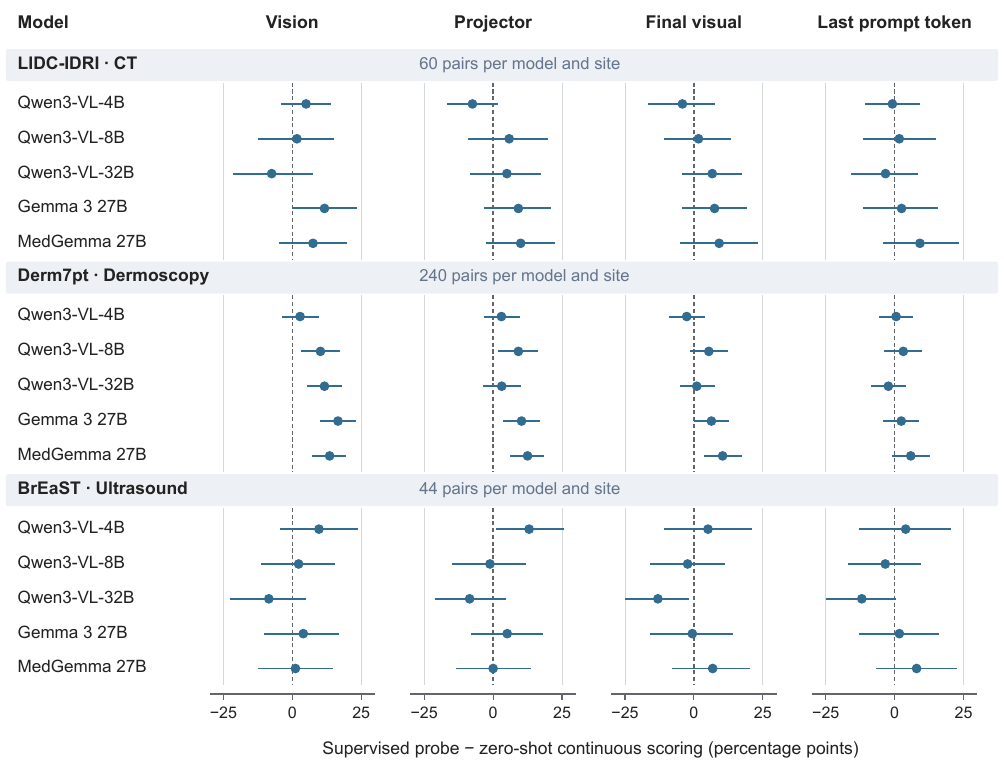}
\caption{\textbf{Supervised attribute decoding versus zero-shot scoring.}
Points give paired differences in ranking accuracy (probe minus continuous scoring) at four predefined sites across all pair types. The last column uses the last valid prompt token after final decoder normalisation. Dashed lines mark zero. Lines show pointwise 95\% intervals from 5,000 whole-pair resamples within attribute combination and pair type. These intervals condition on the fixed out-of-fold predictions and exclude variation from refitting or changing folds. Supplementary Table~S4 gives both accuracies and their paired differences.}\label{fig:probes}\end{minipage}\par

\medskip
Figure~\ref{fig:probes} compares supervised and zero-shot rankings at four sites. At the vision output of Qwen3-VL-32B, supervised ranking accuracy exceeded that of continuous scoring by 11.67~pp on Derm7pt (95\% CI 5.21 to 17.92). At the same site the estimate for BrEaST was $-8.52$~pp (95\% CI $-22.73$ to $5.11$). At the final visual site on BrEaST the difference was $-13.07$~pp (95\% CI $-25.00$ to $-1.70$). 

\clearpage
\setcounter{page}{1}
\setcounter{table}{0}
\renewcommand{\theHtable}{supp.\arabic{table}}
\clubpenalty=150
\widowpenalty=150
\displaywidowpenalty=50
\setlength{\parindent}{0pt}
\renewcommand{\thepage}{S\arabic{page}}
\renewcommand{\thetable}{S\arabic{table}}
\newcommand{\heading}[2]{\expandafter\def\csname ttl#1\endcsname{#2}}
\heading{S1A}{Table S1A\quad Attribute discrimination across all pairs}
\heading{S1B}{Table S1B\quad Attribute discrimination by pairing context}
\heading{S1Bc}{Table S1B\quad Attribute discrimination by pairing context (continued)}
\heading{S3A}{Table S3A\quad Agreement after changes in presentation order}
\heading{S3B0}{Table S3B\quad Wording and aggregation in lung CT}
\heading{S3B1}{Table S3B\quad Wording and aggregation in dermoscopy}
\heading{S3B2}{Table S3B\quad Wording and aggregation in breast ultrasound}
\heading{S4A}{Table S4A\quad Supervised decoding at the vision and projector outputs}
\heading{S4B}{Table S4B\quad Supervised decoding after final decoder normalisation}
\newcommand{\panel}[2]{\clearpage\phantomsection\label{page:#1}\pdfbookmark[1]{\csname ttl#2\endcsname}{bookmark#1}%
{\large\bfseries\csname ttl#2\endcsname\par}\medskip}
\newcommand{\entry}[3]{\par\smallskip\hyperref[#1]{\makebox[23mm][l]{\textbf{#2}}#3\dotfill\pageref*{#1}}\par}
\newcommand{\prompttitle}[2]{\phantomsection\label{prompt:#1}\pdfbookmark[2]{#2}{pt#1}%
{\small\bfseries Supplementary Note S1\hfill Attribute #1 of 10\par}\medskip
{\large\bfseries #2\par}}

\pdfbookmark[0]{Supplementary Materials}{supp}
{\LARGE\bfseries Supplementary Materials\par}\medskip
{\Large\bfseries\papertitle\par}
\smallskip
Ruibo Hou and Wenhao Xu\par
\bigskip
\section*{Contents}
\entry{page:s1}{Table S1}{Complete attribute discrimination results}
\entry{page:s1b0}{Panel B}{Individual attributes within each pairing context}
\entry{tab:joint-native-s2}{Table S2}{Joint accuracy and statistical sensitivity analyses}
\entry{page:s3}{Table S3}{Position, wording and aggregation results}
\entry{page:s3b0}{Panel B}{Lung CT, dermoscopy and breast ultrasound}
\entry{page:s4}{Table S4}{Supervised probe performance at predefined sites}
\entry{page:s4b}{Panel B}{Visual and last prompt tokens after final normalisation}
\entry{page:note}{Note S1}{Inference prompts and response options}
\bigskip
\textbf{Prompts by dataset}\quad Select an attribute to go to its templates.\par\smallskip
\begingroup\hypersetup{linkcolor=blue}
LIDC-IDRI\quad \hyperref[prompt:1]{Spiculation}\quad \hyperref[prompt:2]{Lobulation}\par
Derm7pt\quad \hyperref[prompt:3]{Network}\quad \hyperref[prompt:4]{Pigmentation}\quad \hyperref[prompt:5]{Streaks}\quad \hyperref[prompt:6]{Regression}\par
BrEaST\quad \hyperref[prompt:7]{Shape}\quad \hyperref[prompt:8]{Margin}\quad \hyperref[prompt:9]{Shadowing}\quad \hyperref[prompt:10]{Calcification}
\par\endgroup
\section*{How to read the tables}
The reference choices agree on concordant pairs and differ on opposing pairs. Both questions were asked on these pairs. Matched pairs supplied one question each.\par\medskip
\begin{tabular*}{\linewidth}{@{\extracolsep{\fill}}lrrr@{}}
\toprule
Dataset & All pairs & Two questions & Opposing pairs \\
\midrule
LIDC-IDRI & 60 & 40 & 20 \\
Derm7pt & 240 & 120 & 60 \\
BrEaST & 44 & 23 & 12 \\
\midrule
Total & 344 & 183 & 92 \\
\bottomrule
\end{tabular*}\par\medskip
Tables~S1, S3A and S4 draw on the same 344 pairs for all models. Table~S3B covers all 183 pairs with two questions and counts unresolved answers as incorrect for strict accuracy. Figure~4 in the main text covers only opposing pairs and reports joint accuracy on complete observations. For each model and readout, Table~S2 retains only those of the 92 opposing pairs with two resolved choices.\par\medskip
\textbf{Supporting Tables workbook.} The \emph{Dictionary} explains the fields. \emph{Concordant} gives four outcome counts and coverage for the 91 concordant pairs by setting and readout. \emph{Opposing conditions} gives the corresponding results for the 92 opposing pairs under six conditions. \emph{Common pairs} compares choices on the intersections of complete opposing pairs. Its last two columns use all questions resolved by both rules.\par\medskip
The reported bootstrap intervals are pointwise 95\% percentile intervals from 5,000 whole-pair samples (seed 42). Resampling preserved attribute combination and pair type, including the two matched groups for binary attributes. Tables S1, S2 and S3A also preserved CT enrolment target. An interval required at least ten contributing pairs and finite estimates in at least 95\% of samples. A dash marks an unavailable interval. Differences use the original paired estimates.
\panel{s1}{S1A}
\begingroup\small\renewcommand{\arraystretch}{1.33}\setlength{\tabcolsep}{2pt}
\begin{tabular*}{\linewidth}{@{\extracolsep{\fill}}lrrrrr@{}}\toprule
Model & Pairs & Discrete (\%) & Continuous (\%) & Direct (\%) & \shortstack[r]{Continuous $-$\\discrete (pp)} \\
\midrule
\addlinespace[4pt]\multicolumn{6}{@{}l}{\textbf{LIDC-IDRI}}\\*
Qwen3-VL-4B & 60 & $65.83$ $[59.58,71.67]$ & $67.50$ $[58.33,76.67]$ & $62.50$ $[53.33,71.67]$ & $+1.67$ $[-5.42,8.75]$ \\
Qwen3-VL-8B & 60 & $60.42$ $[55.42,65.42]$ & $62.50$ $[53.33,71.67]$ & $65.00$ $[56.67,73.33]$ & $+2.08$ $[-5.83,10.00]$ \\
Qwen3-VL-32B & 60 & $67.92$ $[61.25,74.17]$ & $68.33$ $[59.17,77.50]$ & $69.17$ $[60.00,77.50]$ & $+0.42$ $[-7.50,8.33]$ \\
Gemma 3 27B & 60 & $53.33$ $[47.92,58.75]$ & $60.00$ $[50.00,69.17]$ & $65.00$ $[55.83,73.33]$ & $+6.67$ $[-0.83,14.17]$ \\
MedGemma 27B & 60 & $57.92$ $[53.75,62.50]$ & $59.17$ $[49.17,68.33]$ & $55.83$ $[46.67,65.00]$ & $+1.25$ $[-7.92,10.42]$ \\
\addlinespace[4pt]\multicolumn{6}{@{}l}{\textbf{Derm7pt}}\\*
Qwen3-VL-4B & 240 & $54.90$ $[52.40,57.40]$ & $70.31$ $[65.31,75.10]$ & $65.00$ $[59.58,70.00]$ & $+15.42$ $[10.94,19.79]$ \\
Qwen3-VL-8B & 240 & $57.50$ $[54.27,60.63]$ & $62.92$ $[57.81,68.02]$ & $63.33$ $[58.33,68.33]$ & $+5.42$ $[1.35,9.48]$ \\
Qwen3-VL-32B & 240 & $57.08$ $[54.27,59.90]$ & $68.13$ $[63.13,72.92]$ & $67.08$ $[61.88,72.08]$ & $+11.04$ $[6.77,15.42]$ \\
Gemma 3 27B & 240 & $53.02$ $[51.04,54.90]$ & $59.27$ $[53.96,64.38]$ & $57.29$ $[52.08,62.50]$ & $+6.25$ $[1.35,11.15]$ \\
MedGemma 27B & 240 & $50.21$ $[47.92,52.50]$ & $60.21$ $[55.00,65.42]$ & $62.92$ $[57.71,67.92]$ & $+10.00$ $[5.10,14.69]$ \\
\addlinespace[4pt]\multicolumn{6}{@{}l}{\textbf{BrEaST}}\\*
Qwen3-VL-4B & 44 & $52.27$ $[49.99,55.11]$ & $59.66$ $[47.73,71.02]$ & $54.55$ $[43.18,64.77]$ & $+7.39$ $[-3.98,18.18]$ \\
Qwen3-VL-8B & 44 & $60.23$ $[55.11,65.34]$ & $67.05$ $[55.68,77.84]$ & $73.86$ $[63.64,82.95]$ & $+6.82$ $[-3.41,16.48]$ \\
Qwen3-VL-32B & 44 & $57.39$ $[51.14,63.07]$ & $75.57$ $[64.77,85.23]$ & $73.86$ $[63.64,84.09]$ & $+18.18$ $[9.66,26.14]$ \\
Gemma 3 27B & 44 & $52.27$ $[50.57,53.98]$ & $56.25$ $[45.45,67.61]$ & $65.91$ $[54.55,77.27]$ & $+3.98$ $[-6.25,14.77]$ \\
MedGemma 27B & 44 & $50.00$ $[47.16,52.84]$ & $59.09$ $[48.86,69.32]$ & $47.73$ $[36.36,60.23]$ & $+9.09$ $[-1.14,18.75]$ \\
\bottomrule\end{tabular*}\par\medskip
Discrete predictions use the most probable grade or class. Continuous scoring uses the expected grade or positive-class score from the same single-image outputs. Direct comparison presents both images together. Each pair contributes its mean query credit, with half credit for a tie. Brackets give pointwise 95\% confidence intervals (CIs). Paired differences in percentage points (pp) use unrounded values.
\par\endgroup

\bigskip\noindent\textbf{Tied queries in the same cohorts}\par\medskip
\begingroup\small\renewcommand{\arraystretch}{1.24}
\begin{tabular*}{\linewidth}{@{\extracolsep{\fill}}llrrrr@{}}
\toprule
Dataset & Model & Queries & Discrete & Continuous & Direct \\
\midrule
LIDC-IDRI & Qwen3-VL-4B & 100 & 55 & 0 & 0 \\
 & Qwen3-VL-8B & 100 & 67 & 0 & 0 \\
 & Qwen3-VL-32B & 100 & 45 & 0 & 0 \\
 & Gemma 3 27B & 100 & 63 & 0 & 0 \\
 & MedGemma 27B & 100 & 79 & 0 & 0 \\
\addlinespace[2pt]
Derm7pt & Qwen3-VL-4B & 360 & 276 & 14 & 0 \\
 & Qwen3-VL-8B & 360 & 216 & 7 & 0 \\
 & Qwen3-VL-32B & 360 & 245 & 3 & 0 \\
 & Gemma 3 27B & 360 & 310 & 7 & 0 \\
 & MedGemma 27B & 360 & 299 & 0 & 0 \\
\addlinespace[2pt]
BrEaST & Qwen3-VL-4B & 67 & 62 & 5 & 0 \\
 & Qwen3-VL-8B & 67 & 47 & 2 & 0 \\
 & Qwen3-VL-32B & 67 & 46 & 1 & 0 \\
 & Gemma 3 27B & 67 & 61 & 3 & 0 \\
 & MedGemma 27B & 67 & 62 & 0 & 0 \\
\addlinespace[2pt]
\bottomrule\end{tabular*}\par\medskip
The last three columns count ties under discrete predictions, continuous scoring and direct comparison. Each matched pair supplied one query. Concordant and opposing pairs supplied two each. The counts refer to final rankings after scoring, before assigning half credit.\par\endgroup
\panel{s1b0}{S1B}
\begingroup\small\renewcommand{\arraystretch}{1.32}\setlength{\tabcolsep}{2pt}
\begin{tabular*}{\linewidth}{@{\extracolsep{\fill}}lcrrrrr@{}}\toprule
Model & Query & $n$ & Discrete (\%) & Continuous (\%) & Direct (\%) & \shortstack[r]{Continuous $-$\\discrete (pp)} \\
\midrule
\addlinespace[4pt]\multicolumn{7}{@{}l}{\textbf{LIDC-IDRI\quad A. Spiculation\qquad B. Lobulation}}\\*
Qwen3-VL-4B & A & 50 & $68.00$ $[60.00,75.00]$ & $72.00$ $[60.00,84.00]$ & $64.00$ $[52.00,76.00]$ & $+4.00$ $[-5.00,14.00]$ \\
Qwen3-VL-8B & A & 50 & $65.00$ $[57.00,73.00]$ & $72.00$ $[60.00,84.00]$ & $66.00$ $[54.00,78.00]$ & $+7.00$ $[-3.00,17.00]$ \\
Qwen3-VL-32B & A & 50 & $77.00$ $[69.00,85.00]$ & $82.00$ $[72.00,92.00]$ & $76.00$ $[64.00,88.00]$ & $+5.00$ $[-3.00,13.00]$ \\
Gemma 3 27B & A & 50 & $57.00$ $[47.00,66.00]$ & $60.00$ $[48.00,72.00]$ & $64.00$ $[52.00,76.00]$ & $+3.00$ $[-6.00,12.00]$ \\
MedGemma 27B & A & 50 & $59.00$ $[53.00,66.00]$ & $74.00$ $[62.00,86.00]$ & $60.00$ $[48.00,72.00]$ & $+15.00$ $[3.00,26.00]$ \\
Qwen3-VL-4B & B & 50 & $61.00$ $[53.00,69.00]$ & $64.00$ $[50.00,76.05]$ & $58.00$ $[44.00,70.00]$ & $+3.00$ $[-8.00,13.00]$ \\
Qwen3-VL-8B & B & 50 & $52.00$ $[46.00,58.00]$ & $46.00$ $[32.00,58.00]$ & $54.00$ $[40.00,66.05]$ & $-6.00$ $[-18.00,6.00]$ \\
Qwen3-VL-32B & B & 50 & $60.00$ $[51.00,68.00]$ & $54.00$ $[40.00,66.00]$ & $56.00$ $[44.00,68.00]$ & $-6.00$ $[-17.00,5.00]$ \\
Gemma 3 27B & B & 50 & $50.00$ $[44.00,56.00]$ & $62.00$ $[50.00,74.00]$ & $60.00$ $[46.00,72.00]$ & $+12.00$ $[1.00,23.00]$ \\
MedGemma 27B & B & 50 & $56.00$ $[51.00,61.00]$ & $46.00$ $[34.00,58.00]$ & $54.00$ $[40.00,68.00]$ & $-10.00$ $[-22.00,1.00]$ \\
\addlinespace[4pt]\multicolumn{7}{@{}l}{\textbf{Derm7pt\quad A. Atypical pigment network\qquad B. Irregular pigmentation}}\\*
Qwen3-VL-4B & A & 60 & $55.00$ $[50.00,60.00]$ & $63.33$ $[51.67,75.00]$ & $56.67$ $[45.00,68.33]$ & $+8.33$ $[-3.33,19.17]$ \\
Qwen3-VL-8B & A & 60 & $52.50$ $[44.17,60.85]$ & $60.83$ $[48.33,73.33]$ & $51.67$ $[40.00,63.33]$ & $+8.33$ $[-0.83,17.50]$ \\
Qwen3-VL-32B & A & 60 & $54.17$ $[46.67,61.67]$ & $63.33$ $[51.67,75.00]$ & $61.67$ $[48.33,73.33]$ & $+9.17$ $[0.00,18.33]$ \\
Gemma 3 27B & A & 60 & $50.00$ $[50.00,50.00]$ & $61.67$ $[50.00,73.33]$ & $55.00$ $[43.33,66.67]$ & $+11.67$ $[0.00,23.33]$ \\
MedGemma 27B & A & 60 & $51.67$ $[45.83,57.50]$ & $70.00$ $[58.33,81.67]$ & $66.67$ $[55.00,78.33]$ & $+18.33$ $[8.33,28.33]$ \\
Qwen3-VL-4B & B & 60 & $50.83$ $[50.00,52.50]$ & $78.33$ $[68.33,87.50]$ & $76.67$ $[65.00,86.67]$ & $+27.50$ $[17.50,36.67]$ \\
Qwen3-VL-8B & B & 60 & $54.17$ $[51.67,57.50]$ & $75.00$ $[64.17,85.00]$ & $66.67$ $[55.00,78.33]$ & $+20.83$ $[10.00,30.83]$ \\
Qwen3-VL-32B & B & 60 & $50.83$ $[50.00,52.50]$ & $70.00$ $[58.33,81.67]$ & $70.00$ $[58.33,81.67]$ & $+19.17$ $[7.50,30.00]$ \\
Gemma 3 27B & B & 60 & $50.00$ $[50.00,50.00]$ & $60.00$ $[50.00,70.00]$ & $56.67$ $[43.33,68.33]$ & $+10.00$ $[0.00,20.00]$ \\
MedGemma 27B & B & 60 & $50.00$ $[50.00,50.00]$ & $58.33$ $[46.67,70.00]$ & $68.33$ $[56.67,80.00]$ & $+8.33$ $[-3.33,20.00]$ \\
\addlinespace[4pt]\multicolumn{7}{@{}l}{\textbf{Derm7pt\quad A. Atypical pigment network\qquad B. Regression structures}}\\*
Qwen3-VL-4B & A & 60 & $52.50$ $[50.00,55.00]$ & $69.17$ $[57.50,80.00]$ & $71.67$ $[60.00,81.67]$ & $+16.67$ $[5.00,28.33]$ \\
Qwen3-VL-8B & A & 60 & $59.17$ $[50.83,67.50]$ & $58.33$ $[46.67,70.00]$ & $60.00$ $[48.33,71.67]$ & $-0.83$ $[-10.00,8.33]$ \\
Qwen3-VL-32B & A & 60 & $58.33$ $[51.67,65.00]$ & $67.50$ $[55.83,79.17]$ & $70.00$ $[58.33,81.67]$ & $+9.17$ $[-0.83,19.17]$ \\
Gemma 3 27B & A & 60 & $50.00$ $[50.00,50.00]$ & $52.50$ $[40.00,65.00]$ & $58.33$ $[46.67,70.00]$ & $+2.50$ $[-10.00,15.00]$ \\
MedGemma 27B & A & 60 & $49.17$ $[45.00,53.33]$ & $55.00$ $[43.33,66.67]$ & $68.33$ $[56.67,80.00]$ & $+5.83$ $[-5.83,17.50]$ \\
Qwen3-VL-4B & B & 60 & $55.83$ $[50.00,61.67]$ & $72.50$ $[60.83,83.33]$ & $76.67$ $[65.00,86.67]$ & $+16.67$ $[6.67,25.83]$ \\
Qwen3-VL-8B & B & 60 & $56.67$ $[48.33,65.00]$ & $49.17$ $[37.50,61.67]$ & $68.33$ $[56.67,80.00]$ & $-7.50$ $[-15.83,0.83]$ \\
Qwen3-VL-32B & B & 60 & $55.83$ $[50.00,62.50]$ & $65.00$ $[53.33,76.67]$ & $68.33$ $[56.67,80.00]$ & $+9.17$ $[-0.83,19.17]$ \\
Gemma 3 27B & B & 60 & $59.17$ $[51.67,66.67]$ & $58.33$ $[46.67,71.67]$ & $63.33$ $[51.67,75.00]$ & $-0.83$ $[-10.00,8.33]$ \\
MedGemma 27B & B & 60 & $54.17$ $[49.17,59.17]$ & $73.33$ $[61.67,83.33]$ & $70.00$ $[58.33,81.67]$ & $+19.17$ $[8.33,28.33]$ \\
\bottomrule\end{tabular*}\par\medskip
A and B identify the queried attribute within each combination. The denominator $n$ counts pairs on which that attribute differed enough to ask about it. The same attribute can occur in different combinations with different images. Discrete predictions and continuous scoring use single images. Direct comparison uses both images together. Brackets give pointwise 95\% CIs. The final column gives the paired difference in percentage points. In rows with a discrete prediction accuracy and both interval limits at 50\%, all rankings were ties and earned half credit.
\par\endgroup
\panel{s1b3}{S1Bc}
\begingroup\small\renewcommand{\arraystretch}{1.32}\setlength{\tabcolsep}{2pt}
\begin{tabular*}{\linewidth}{@{\extracolsep{\fill}}lcrrrrr@{}}\toprule
Model & Query & $n$ & Discrete (\%) & Continuous (\%) & Direct (\%) & \shortstack[r]{Continuous $-$\\discrete (pp)} \\
\midrule
\addlinespace[4pt]\multicolumn{7}{@{}l}{\textbf{Derm7pt\quad A. Irregular streaks\qquad B. Regression structures}}\\*
Qwen3-VL-4B & A & 60 & $55.00$ $[45.83,64.17]$ & $65.83$ $[54.17,77.50]$ & $53.33$ $[41.63,65.00]$ & $+10.83$ $[3.33,18.33]$ \\
Qwen3-VL-8B & A & 60 & $65.00$ $[56.67,73.33]$ & $68.33$ $[56.67,79.17]$ & $61.67$ $[48.33,73.33]$ & $+3.33$ $[-4.17,10.83]$ \\
Qwen3-VL-32B & A & 60 & $55.83$ $[47.50,64.17]$ & $63.33$ $[50.83,75.00]$ & $60.00$ $[48.33,71.67]$ & $+7.50$ $[-1.67,15.83]$ \\
Gemma 3 27B & A & 60 & $50.00$ $[50.00,50.00]$ & $60.00$ $[48.33,71.67]$ & $51.67$ $[40.00,63.37]$ & $+10.00$ $[-1.67,21.67]$ \\
MedGemma 27B & A & 60 & $42.50$ $[35.00,50.00]$ & $45.00$ $[33.33,58.33]$ & $38.33$ $[26.67,51.67]$ & $+2.50$ $[-7.50,12.50]$ \\
Qwen3-VL-4B & B & 60 & $57.50$ $[50.83,65.00]$ & $70.83$ $[59.17,81.67]$ & $60.00$ $[48.33,71.67]$ & $+13.33$ $[4.17,22.50]$ \\
Qwen3-VL-8B & B & 60 & $57.50$ $[50.00,65.00]$ & $69.17$ $[58.33,80.00]$ & $66.67$ $[55.00,78.33]$ & $+11.67$ $[2.50,20.83]$ \\
Qwen3-VL-32B & B & 60 & $60.83$ $[53.33,68.33]$ & $73.33$ $[61.67,83.33]$ & $71.67$ $[60.00,81.67]$ & $+12.50$ $[3.33,21.67]$ \\
Gemma 3 27B & B & 60 & $57.50$ $[50.00,65.00]$ & $65.00$ $[53.33,76.67]$ & $55.00$ $[43.33,66.67]$ & $+7.50$ $[-1.67,16.67]$ \\
MedGemma 27B & B & 60 & $53.33$ $[50.00,57.50]$ & $61.67$ $[50.00,73.33]$ & $60.00$ $[46.67,71.67]$ & $+8.33$ $[-4.17,20.00]$ \\
\addlinespace[4pt]\multicolumn{7}{@{}l}{\textbf{BrEaST\quad A. Irregular shape\qquad B. Non-circumscribed margin}}\\*
Qwen3-VL-4B & A & 18 & $50.00$ $[50.00,50.00]$ & $75.00$ $[55.56,91.67]$ & $55.56$ $[33.33,77.78]$ & $+25.00$ $[5.56,41.67]$ \\
Qwen3-VL-8B & A & 18 & $63.89$ $[52.78,75.00]$ & $77.78$ $[61.11,94.44]$ & $72.22$ $[55.56,88.89]$ & $+13.89$ $[0.00,27.78]$ \\
Qwen3-VL-32B & A & 18 & $58.33$ $[47.22,69.44]$ & $72.22$ $[50.00,88.89]$ & $72.22$ $[50.00,88.89]$ & $+13.89$ $[-5.56,33.33]$ \\
Gemma 3 27B & A & 18 & $50.00$ $[50.00,50.00]$ & $80.56$ $[66.67,94.44]$ & $77.78$ $[61.11,94.44]$ & $+30.56$ $[16.67,44.44]$ \\
MedGemma 27B & A & 18 & $50.00$ $[50.00,50.00]$ & $72.22$ $[50.00,94.44]$ & $72.22$ $[50.00,88.89]$ & $+22.22$ $[0.00,44.44]$ \\
Qwen3-VL-4B & B & 18 & $50.00$ $[50.00,50.00]$ & $41.67$ $[22.22,61.11]$ & $50.00$ $[33.33,66.67]$ & $-8.33$ $[-27.78,11.11]$ \\
Qwen3-VL-8B & B & 18 & $50.00$ $[50.00,50.00]$ & $38.89$ $[22.22,55.56]$ & $50.00$ $[33.33,61.11]$ & $-11.11$ $[-27.78,5.56]$ \\
Qwen3-VL-32B & B & 18 & $55.56$ $[41.67,69.44]$ & $63.89$ $[41.67,83.33]$ & $55.56$ $[38.89,72.22]$ & $+8.33$ $[-8.33,22.22]$ \\
Gemma 3 27B & B & 18 & $50.00$ $[50.00,50.00]$ & $30.56$ $[11.11,50.00]$ & $44.44$ $[22.22,66.67]$ & $-19.44$ $[-38.89,0.00]$ \\
MedGemma 27B & B & 18 & $44.44$ $[36.11,50.00]$ & $38.89$ $[22.22,55.56]$ & $33.33$ $[16.67,50.00]$ & $-5.56$ $[-19.44,11.11]$ \\
\addlinespace[4pt]\multicolumn{7}{@{}l}{\textbf{BrEaST\quad A. Posterior shadowing\qquad B. Calcification}}\\*
Qwen3-VL-4B & A & 17 & $58.82$ $[47.06,70.59]$ & $64.71$ $[41.18,82.35]$ & $47.06$ $[23.53,70.59]$ & $+5.88$ $[-11.76,20.59]$ \\
Qwen3-VL-8B & A & 17 & $70.59$ $[52.94,85.29]$ & $70.59$ $[47.06,88.24]$ & $82.35$ $[64.71,100.00]$ & $0.00$ $[-14.71,14.71]$ \\
Qwen3-VL-32B & A & 17 & $58.82$ $[44.12,70.59]$ & $76.47$ $[58.82,94.12]$ & $70.59$ $[47.06,88.24]$ & $+17.65$ $[2.94,29.41]$ \\
Gemma 3 27B & A & 17 & $47.06$ $[41.18,50.00]$ & $58.82$ $[35.29,82.35]$ & $58.82$ $[35.29,82.35]$ & $+11.76$ $[-11.76,32.35]$ \\
MedGemma 27B & A & 17 & $52.94$ $[44.12,61.76]$ & $58.82$ $[35.29,82.35]$ & $47.06$ $[23.53,70.59]$ & $+5.88$ $[-14.71,26.47]$ \\
Qwen3-VL-4B & B & 14 & $50.00$ $[50.00,50.00]$ & $60.71$ $[39.20,82.14]$ & $71.43$ $[50.00,92.86]$ & $+10.71$ $[-10.80,32.14]$ \\
Qwen3-VL-8B & B & 14 & $50.00$ $[50.00,50.00]$ & $71.43$ $[53.57,85.71]$ & $85.71$ $[71.43,100.00]$ & $+21.43$ $[3.57,35.71]$ \\
Qwen3-VL-32B & B & 14 & $53.57$ $[50.00,60.71]$ & $85.71$ $[64.29,100.00]$ & $85.71$ $[64.29,100.00]$ & $+32.14$ $[14.29,50.00]$ \\
Gemma 3 27B & B & 14 & $67.86$ $[57.14,78.57]$ & $60.71$ $[35.71,85.71]$ & $71.43$ $[50.00,92.86]$ & $-7.14$ $[-25.00,10.71]$ \\
MedGemma 27B & B & 14 & $50.00$ $[50.00,50.00]$ & $64.29$ $[50.00,85.71]$ & $50.00$ $[21.43,78.57]$ & $+14.29$ $[0.00,35.71]$ \\
\bottomrule\end{tabular*}\par\medskip
A and B identify the queried attribute within each combination. The denominator $n$ counts pairs on which that attribute differed enough to ask about it. The same attribute can occur in different combinations with different images. Discrete predictions and continuous scoring use single images. Direct comparison uses both images together. Brackets give pointwise 95\% CIs. The final column gives the paired difference in percentage points. In rows with a discrete prediction accuracy and both interval limits at 50\%, all rankings were ties and earned half credit.
\par\endgroup
\setcounter{table}{1}
\clearpage\pdfbookmark[1]{Table S2\quad Joint accuracy and statistical sensitivity}{s2}
\clearpage
\begingroup
\captionsetup{hypcap=false}
\setlength{\tabcolsep}{2pt}
\renewcommand{\arraystretch}{1.19}

\captionof{table}{Joint accuracy for opposing pairs by model and attribute combination}
\label{tab:joint-native-s2}
\medskip
\noindent\textbf{Continuous scoring}\par\smallskip
\noindent\begin{minipage}{\linewidth}
\small
\begin{tabular*}{\linewidth}{@{\extracolsep{\fill}}lrrrrrrrrrrrll@{}}
\toprule
& \multicolumn{2}{c}{Pairs} & \multicolumn{4}{c}{Correct judgments} & \multicolumn{4}{c}{Accuracy (\%)} & \multicolumn{2}{c}{Residual (pp)} & Fisher \\
\cmidrule(lr){2-3}\cmidrule(lr){4-7}\cmidrule(lr){8-11}\cmidrule(lr){12-13}
Model & $n/N$ & $T$ & Both & A only & B only & Neither & $p_A$ & $p_B$ & $J$ & Ref. & $R$ & 95\% CI & $p$ \\
\midrule
\addlinespace[5pt]\multicolumn{14}{@{}l}{\textbf{LIDC-IDRI}\quad (A) Spiculation\qquad (B) Lobulation}\\[1pt]
Qwen3-VL-4B & 20/20 & 0 & 4 & 7 & 8 & 1 & 55.00 & 60.00 & 20.00 & 33.00 & $-13.00$ & $[-20.00, -3.00]$ & $0.0281$ \\
Qwen3-VL-8B & 20/20 & 0 & 3 & 10 & 5 & 2 & 65.00 & 40.00 & 15.00 & 26.00 & $-11.00$ & $[-19.00, -2.00]$ & $0.0623^{\dagger}$ \\
Qwen3-VL-32B & 20/20 & 0 & 4 & 11 & 3 & 2 & 75.00 & 35.00 & 20.00 & 26.25 & $-6.25$ & $[-14.50, 2.25]$ & $0.2898$ \\
Gemma 3 27B & 20/20 & 0 & 1 & 7 & 11 & 1 & 40.00 & 60.00 & 5.00 & 24.00 & $-19.00$ & $[-24.75, -9.50]$ & $0.0008$ \\
MedGemma 27B & 20/20 & 0 & 2 & 12 & 3 & 3 & 70.00 & 25.00 & 10.00 & 17.50 & $-7.50$ & $[-16.00, 2.00]$ & $0.1313$ \\
\addlinespace[5pt]\multicolumn{14}{@{}l}{\textbf{Derm7pt}\quad (A) Atypical network\qquad (B) Irregular pigmentation}\\[1pt]
Qwen3-VL-4B & 18/20 & 2 & 7 & 3 & 6 & 2 & 55.56 & 72.22 & 38.89 & 40.12 & $-1.23$ & $[-11.07, 8.95]$ & $1.0000$ \\
Qwen3-VL-8B & 19/20 & 1 & 8 & 3 & 7 & 1 & 57.89 & 78.95 & 42.11 & 45.71 & $-3.60$ & $[-11.63, 4.99]$ & $0.6027$ \\
Qwen3-VL-32B & 20/20 & 0 & 6 & 5 & 7 & 2 & 55.00 & 65.00 & 30.00 & 35.75 & $-5.75$ & $[-15.00, 4.25]$ & $0.3742$ \\
Gemma 3 27B & 20/20 & 0 & 9 & 5 & 3 & 3 & 70.00 & 60.00 & 45.00 & 42.00 & $3.00$ & $[-7.00, 12.50]$ & $0.6424$ \\
MedGemma 27B & 20/20 & 0 & 5 & 9 & 4 & 2 & 70.00 & 45.00 & 25.00 & 31.50 & $-6.50$ & $[-15.75, 4.00]$ & $0.3359$ \\
\addlinespace[5pt]\multicolumn{14}{@{}l}{\textbf{Derm7pt}\quad (A) Atypical network\qquad (B) Regression}\\[1pt]
Qwen3-VL-4B & 18/20 & 2 & 8 & 5 & 4 & 1 & 72.22 & 66.67 & 44.44 & 48.15 & $-3.70$ & $[-12.11, 5.56]$ & $0.6148$ \\
Qwen3-VL-8B & 20/20 & 0 & 5 & 7 & 6 & 2 & 60.00 & 55.00 & 25.00 & 33.00 & $-8.00$ & $[-17.00, 2.50]$ & $0.1968$ \\
Qwen3-VL-32B & 20/20 & 0 & 9 & 6 & 5 & 0 & 75.00 & 70.00 & 45.00 & 52.50 & $-7.50$ & $[-14.00, -2.00]$ & $0.2604^{\dagger}$ \\
Gemma 3 27B & 20/20 & 0 & 5 & 5 & 8 & 2 & 50.00 & 65.00 & 25.00 & 32.50 & $-7.50$ & $[-17.00, 2.50]$ & $0.3498$ \\
MedGemma 27B & 20/20 & 0 & 7 & 1 & 10 & 2 & 40.00 & 85.00 & 35.00 & 34.00 & $1.00$ & $[-6.50, 8.00]$ & $1.0000$ \\
\addlinespace[5pt]\multicolumn{14}{@{}l}{\textbf{Derm7pt}\quad (A) Irregular streaks\qquad (B) Regression}\\[1pt]
Qwen3-VL-4B & 19/20 & 1 & 8 & 6 & 4 & 1 & 73.68 & 63.16 & 42.11 & 46.54 & $-4.43$ & $[-12.50, 4.99]$ & $0.6027$ \\
Qwen3-VL-8B & 18/20 & 2 & 7 & 7 & 2 & 2 & 77.78 & 50.00 & 38.89 & 38.89 & $0.00$ & $[-9.34, 9.26]$ & $1.0000$ \\
Qwen3-VL-32B & 20/20 & 0 & 8 & 5 & 7 & 0 & 65.00 & 75.00 & 40.00 & 48.75 & $-8.75$ & $[-15.00, -2.50]$ & $0.1137^{\dagger}$ \\
Gemma 3 27B & 17/20 & 3 & 6 & 5 & 4 & 2 & 64.71 & 58.82 & 35.29 & 38.06 & $-2.77$ & $[-12.80, 8.21]$ & $1.0000$ \\
MedGemma 27B & 20/20 & 0 & 4 & 5 & 8 & 3 & 45.00 & 60.00 & 20.00 & 27.00 & $-7.00$ & $[-16.25, 3.75]$ & $0.3618$ \\
\addlinespace[5pt]\multicolumn{14}{@{}l}{\textbf{BrEaST}\quad (A) Irregular shape\qquad (B) Non-circumscribed margin}\\[1pt]
Qwen3-VL-4B & 6/6 & 0 & 1 & 4 & 1 & 0 & 83.33 & 33.33 & 16.67 & 27.78 & $-11.11$ & --- & $0.3333$ \\
Qwen3-VL-8B & 6/6 & 0 & 0 & 6 & 0 & 0 & 100.00 & 0.00 & 0.00 & 0.00 & $0.00$ & --- & $1.0000^{\ddagger}$ \\
Qwen3-VL-32B & 6/6 & 0 & 1 & 3 & 2 & 0 & 66.67 & 50.00 & 16.67 & 33.33 & $-16.67$ & --- & $0.4000$ \\
Gemma 3 27B & 5/6 & 1 & 1 & 4 & 0 & 0 & 100.00 & 20.00 & 20.00 & 20.00 & $0.00$ & --- & $1.0000^{\ddagger}$ \\
MedGemma 27B & 6/6 & 0 & 0 & 5 & 1 & 0 & 83.33 & 16.67 & 0.00 & 13.89 & $-13.89$ & --- & $0.1667$ \\
\addlinespace[5pt]\multicolumn{14}{@{}l}{\textbf{BrEaST}\quad (A) Posterior shadowing\qquad (B) Calcification}\\[1pt]
Qwen3-VL-4B & 6/6 & 0 & 4 & 0 & 0 & 2 & 66.67 & 66.67 & 66.67 & 44.44 & $22.22$ & --- & $0.0667$ \\
Qwen3-VL-8B & 6/6 & 0 & 4 & 0 & 2 & 0 & 66.67 & 100.00 & 66.67 & 66.67 & $0.00$ & --- & $1.0000^{\ddagger}$ \\
Qwen3-VL-32B & 6/6 & 0 & 4 & 1 & 1 & 0 & 83.33 & 83.33 & 66.67 & 69.44 & $-2.78$ & --- & $1.0000$ \\
Gemma 3 27B & 6/6 & 0 & 3 & 1 & 1 & 1 & 66.67 & 66.67 & 50.00 & 44.44 & $5.56$ & --- & $1.0000$ \\
MedGemma 27B & 6/6 & 0 & 2 & 0 & 3 & 1 & 33.33 & 83.33 & 33.33 & 27.78 & $5.56$ & --- & $1.0000$ \\
\bottomrule
\end{tabular*}
\par\medskip
\footnotesize\raggedright
Each row represents one model and attribute combination. Of $N$ enrolled pairs, $n$ had two resolved judgments. $T$ counts pairs excluded for a tie on either question. The four counts give both correct, A only, B only and neither correct, respectively.\par\smallskip
The marginal accuracies $p_A$ and $p_B$ and joint accuracy $J$ use the same $n$ pairs. Ref.\ is $p_Ap_B$. The residual column gives $100R=100(J-p_Ap_B)$ in percentage points (pp). Calculations used unrounded values. Pointwise 95\% percentile confidence intervals (CIs) used 5,000 stratified whole-pair bootstrap samples. A dash indicates fewer than ten complete pairs.\par\smallskip
Fisher's exact $p$ values are two-sided and unadjusted. $^{\dagger}$ The upper CI limit was below zero and $p\geq0.05$. $^{\ddagger}$ A constant margin forced $R=0$ and $p=1$. The odds ratio is undefined in these rows. Settings share models or image pairs.
\end{minipage}
\clearpage
\begingroup\small\centering\textbf{Table~\ref{tab:joint-native-s2} (continued).} Joint accuracy for opposing pairs by model and attribute combination\par\endgroup
\medskip
\noindent\textbf{Direct comparison}\par\smallskip
\noindent\begin{minipage}{\linewidth}
\small
\begin{tabular*}{\linewidth}{@{\extracolsep{\fill}}lrrrrrrrrrrrll@{}}
\toprule
& \multicolumn{2}{c}{Pairs} & \multicolumn{4}{c}{Correct judgments} & \multicolumn{4}{c}{Accuracy (\%)} & \multicolumn{2}{c}{Residual (pp)} & Fisher \\
\cmidrule(lr){2-3}\cmidrule(lr){4-7}\cmidrule(lr){8-11}\cmidrule(lr){12-13}
Model & $n/N$ & $T$ & Both & A only & B only & Neither & $p_A$ & $p_B$ & $J$ & Ref. & $R$ & 95\% CI & $p$ \\
\midrule
\addlinespace[5pt]\multicolumn{14}{@{}l}{\textbf{LIDC-IDRI}\quad (A) Spiculation\qquad (B) Lobulation}\\[1pt]
Qwen3-VL-4B & 20/20 & 0 & 0 & 9 & 9 & 2 & 45.00 & 45.00 & 0.00 & 20.25 & $-20.25$ & $[-24.75, -12.50]$ & $0.0003$ \\
Qwen3-VL-8B & 20/20 & 0 & 2 & 8 & 8 & 2 & 50.00 & 50.00 & 10.00 & 25.00 & $-15.00$ & $[-22.50, -5.00]$ & $0.0230$ \\
Qwen3-VL-32B & 20/20 & 0 & 5 & 10 & 4 & 1 & 75.00 & 45.00 & 25.00 & 33.75 & $-8.75$ & $[-17.50, 1.00]$ & $0.1273$ \\
Gemma 3 27B & 20/20 & 0 & 0 & 11 & 9 & 0 & 55.00 & 45.00 & 0.00 & 24.75 & $-24.75$ & $[-25.00, -18.75]$ & $<0.0001$ \\
MedGemma 27B & 20/20 & 0 & 1 & 7 & 9 & 3 & 40.00 & 50.00 & 5.00 & 20.00 & $-15.00$ & $[-22.50, -5.00]$ & $0.0198$ \\
\addlinespace[5pt]\multicolumn{14}{@{}l}{\textbf{Derm7pt}\quad (A) Atypical network\qquad (B) Irregular pigmentation}\\[1pt]
Qwen3-VL-4B & 20/20 & 0 & 4 & 5 & 10 & 1 & 45.00 & 70.00 & 20.00 & 31.50 & $-11.50$ & $[-19.75, -1.74]$ & $0.0498$ \\
Qwen3-VL-8B & 20/20 & 0 & 4 & 5 & 9 & 2 & 45.00 & 65.00 & 20.00 & 29.25 & $-9.25$ & $[-18.00, 1.00]$ & $0.1597$ \\
Qwen3-VL-32B & 20/20 & 0 & 4 & 7 & 8 & 1 & 55.00 & 60.00 & 20.00 & 33.00 & $-13.00$ & $[-20.25, -3.50]$ & $0.0281$ \\
Gemma 3 27B & 20/20 & 0 & 1 & 9 & 9 & 1 & 50.00 & 50.00 & 5.00 & 25.00 & $-20.00$ & $[-25.00, -11.00]$ & $0.0011$ \\
MedGemma 27B & 20/20 & 0 & 4 & 8 & 7 & 1 & 60.00 & 55.00 & 20.00 & 33.00 & $-13.00$ & $[-20.25, -3.00]$ & $0.0281$ \\
\addlinespace[5pt]\multicolumn{14}{@{}l}{\textbf{Derm7pt}\quad (A) Atypical network\qquad (B) Regression}\\[1pt]
Qwen3-VL-4B & 20/20 & 0 & 13 & 2 & 4 & 1 & 75.00 & 85.00 & 65.00 & 63.75 & $1.25$ & $[-5.00, 9.00]$ & $1.0000$ \\
Qwen3-VL-8B & 20/20 & 0 & 4 & 5 & 10 & 1 & 45.00 & 70.00 & 20.00 & 31.50 & $-11.50$ & $[-20.00, -2.00]$ & $0.0498$ \\
Qwen3-VL-32B & 20/20 & 0 & 10 & 4 & 6 & 0 & 70.00 & 80.00 & 50.00 & 56.00 & $-6.00$ & $[-12.00, -1.25]$ & $0.2675^{\dagger}$ \\
Gemma 3 27B & 20/20 & 0 & 4 & 6 & 9 & 1 & 50.00 & 65.00 & 20.00 & 32.50 & $-12.50$ & $[-20.25, -3.00]$ & $0.0573^{\dagger}$ \\
MedGemma 27B & 20/20 & 0 & 7 & 4 & 7 & 2 & 55.00 & 70.00 & 35.00 & 38.50 & $-3.50$ & $[-12.50, 6.25]$ & $0.6424$ \\
\addlinespace[5pt]\multicolumn{14}{@{}l}{\textbf{Derm7pt}\quad (A) Irregular streaks\qquad (B) Regression}\\[1pt]
Qwen3-VL-4B & 20/20 & 0 & 5 & 7 & 6 & 2 & 60.00 & 55.00 & 25.00 & 33.00 & $-8.00$ & $[-17.50, 2.50]$ & $0.1968$ \\
Qwen3-VL-8B & 20/20 & 0 & 4 & 7 & 7 & 2 & 55.00 & 55.00 & 20.00 & 30.25 & $-10.25$ & $[-19.00, 0.00]$ & $0.0923$ \\
Qwen3-VL-32B & 20/20 & 0 & 5 & 7 & 7 & 1 & 60.00 & 60.00 & 25.00 & 36.00 & $-11.00$ & $[-18.00, -1.25]$ & $0.0697^{\dagger}$ \\
Gemma 3 27B & 20/20 & 0 & 2 & 9 & 6 & 3 & 55.00 & 40.00 & 10.00 & 22.00 & $-12.00$ & $[-20.00, -1.99]$ & $0.0648^{\dagger}$ \\
MedGemma 27B & 20/20 & 0 & 1 & 6 & 9 & 4 & 35.00 & 50.00 & 5.00 & 17.50 & $-12.50$ & $[-20.00, -2.50]$ & $0.0573^{\dagger}$ \\
\addlinespace[5pt]\multicolumn{14}{@{}l}{\textbf{BrEaST}\quad (A) Irregular shape\qquad (B) Non-circumscribed margin}\\[1pt]
Qwen3-VL-4B & 6/6 & 0 & 0 & 5 & 1 & 0 & 83.33 & 16.67 & 0.00 & 13.89 & $-13.89$ & --- & $0.1667$ \\
Qwen3-VL-8B & 6/6 & 0 & 0 & 6 & 0 & 0 & 100.00 & 0.00 & 0.00 & 0.00 & $0.00$ & --- & $1.0000^{\ddagger}$ \\
Qwen3-VL-32B & 6/6 & 0 & 1 & 4 & 0 & 1 & 83.33 & 16.67 & 16.67 & 13.89 & $2.78$ & --- & $1.0000$ \\
Gemma 3 27B & 6/6 & 0 & 0 & 5 & 1 & 0 & 83.33 & 16.67 & 0.00 & 13.89 & $-13.89$ & --- & $0.1667$ \\
MedGemma 27B & 6/6 & 0 & 0 & 5 & 1 & 0 & 83.33 & 16.67 & 0.00 & 13.89 & $-13.89$ & --- & $0.1667$ \\
\addlinespace[5pt]\multicolumn{14}{@{}l}{\textbf{BrEaST}\quad (A) Posterior shadowing\qquad (B) Calcification}\\[1pt]
Qwen3-VL-4B & 6/6 & 0 & 1 & 1 & 4 & 0 & 33.33 & 83.33 & 16.67 & 27.78 & $-11.11$ & --- & $0.3333$ \\
Qwen3-VL-8B & 6/6 & 0 & 4 & 0 & 2 & 0 & 66.67 & 100.00 & 66.67 & 66.67 & $0.00$ & --- & $1.0000^{\ddagger}$ \\
Qwen3-VL-32B & 6/6 & 0 & 3 & 1 & 2 & 0 & 66.67 & 83.33 & 50.00 & 55.56 & $-5.56$ & --- & $1.0000$ \\
Gemma 3 27B & 6/6 & 0 & 4 & 0 & 1 & 1 & 66.67 & 83.33 & 66.67 & 55.56 & $11.11$ & --- & $0.3333$ \\
MedGemma 27B & 6/6 & 0 & 1 & 2 & 2 & 1 & 50.00 & 50.00 & 16.67 & 25.00 & $-8.33$ & --- & $1.0000$ \\
\bottomrule
\end{tabular*}
\par\medskip
\footnotesize\raggedright
Each row represents one model and attribute combination. Of $N$ enrolled pairs, $n$ had two resolved judgments. $T$ counts pairs excluded for a tie on either question. The four counts give both correct, A only, B only and neither correct, respectively.\par\smallskip
The marginal accuracies $p_A$ and $p_B$ and joint accuracy $J$ use the same $n$ pairs. Ref.\ is $p_Ap_B$. The residual column gives $100R=100(J-p_Ap_B)$ in percentage points (pp). Calculations used unrounded values. Pointwise 95\% percentile confidence intervals (CIs) used 5,000 stratified whole-pair bootstrap samples. A dash indicates fewer than ten complete pairs.\par\smallskip
Fisher's exact $p$ values are two-sided and unadjusted. $^{\dagger}$ The upper CI limit was below zero and $p\geq0.05$. $^{\ddagger}$ A constant margin forced $R=0$ and $p=1$. The odds ratio is undefined in these rows. Settings share models or image pairs.
\end{minipage}
\endgroup\unskip\par
\panel{s3}{S3A}
\begingroup\small\renewcommand{\arraystretch}{1.48}\setlength{\tabcolsep}{2pt}
\begin{tabular*}{\linewidth}{@{\extracolsep{\fill}}lrrrr@{}}\toprule
Model & Pairs & Image order & Answer order & All four agree \\
\midrule
\addlinespace[4pt]\multicolumn{5}{@{}l}{\textbf{LIDC-IDRI}}\\*
Qwen3-VL-4B & 60 & $53.75$ $[43.33,64.17]$ & $90.00$ $[85.83,93.75]$ & $46.67$ $[35.83,57.50]$ \\
Qwen3-VL-8B & 60 & $57.92$ $[49.58,66.25]$ & $71.25$ $[64.17,77.92]$ & $39.17$ $[29.17,49.17]$ \\
Qwen3-VL-32B & 60 & $78.33$ $[71.25,85.00]$ & $87.92$ $[82.50,92.50]$ & $69.17$ $[59.17,78.33]$ \\
Gemma 3 27B & 60 & $66.25$ $[57.92,74.17]$ & $79.58$ $[73.75,85.00]$ & $48.33$ $[37.50,59.17]$ \\
MedGemma 27B & 60 & $40.42$ $[30.42,50.42]$ & $77.08$ $[70.83,83.33]$ & $28.33$ $[18.33,39.17]$ \\
\addlinespace[4pt]\multicolumn{5}{@{}l}{\textbf{Derm7pt}}\\*
Qwen3-VL-4B & 240 & $75.21$ $[71.04,79.27]$ & $91.67$ $[89.38,93.85]$ & $68.75$ $[63.96,73.54]$ \\
Qwen3-VL-8B & 240 & $68.75$ $[64.58,72.81]$ & $71.67$ $[67.60,75.42]$ & $56.04$ $[50.83,61.25]$ \\
Qwen3-VL-32B & 240 & $74.58$ $[70.21,78.75]$ & $94.58$ $[92.81,96.15]$ & $70.21$ $[65.21,75.00]$ \\
Gemma 3 27B & 240 & $60.73$ $[56.67,64.79]$ & $78.96$ $[76.15,81.67]$ & $43.33$ $[38.33,48.33]$ \\
MedGemma 27B & 240 & $35.42$ $[31.14,39.90]$ & $88.54$ $[86.15,90.83]$ & $25.83$ $[21.46,30.42]$ \\
\addlinespace[4pt]\multicolumn{5}{@{}l}{\textbf{BrEaST}}\\*
Qwen3-VL-4B & 44 & $64.20$ $[55.67,72.73]$ & $85.23$ $[80.11,90.34]$ & $53.41$ $[43.18,64.77]$ \\
Qwen3-VL-8B & 44 & $57.39$ $[46.59,67.61]$ & $60.80$ $[50.00,71.02]$ & $43.18$ $[30.68,55.68]$ \\
Qwen3-VL-32B & 44 & $69.89$ $[60.80,78.98]$ & $82.95$ $[76.70,89.20]$ & $54.55$ $[42.05,67.05]$ \\
Gemma 3 27B & 44 & $49.43$ $[39.20,59.66]$ & $68.75$ $[60.80,76.70]$ & $32.95$ $[21.59,44.32]$ \\
MedGemma 27B & 44 & $54.55$ $[47.16,61.36]$ & $79.55$ $[74.43,84.66]$ & $35.23$ $[26.14,44.32]$ \\
\bottomrule\end{tabular*}\par\medskip
Percentages and pointwise 95\% CIs cover all three pair types. After aligning choices to image identity, we reversed one order while holding the other fixed, averaging over both values of the fixed factor. The last column requires the same direction in all four presentations. A tie counts as a separate direction. We averaged over questions within each pair and then over pairs.
\par\endgroup

\bigskip\noindent\textbf{Guide to the six conditions in Panel B}\par\medskip
\begin{tabular*}{\linewidth}{@{\extracolsep{\fill}}lll@{}}
\toprule
Rule & Score or vote per presentation & Final choice \\
\midrule
Candidate mean & Probability for each image & Higher mean probability \\
Candidate vote & Higher candidate probability & At least three votes \\
Generation vote & Image named in the answer & At least three votes \\
\bottomrule
\end{tabular*}\par\medskip
Panel B includes only the 183 pairs with two questions. The three pages cover CT, dermoscopy and breast ultrasound in turn. The original candidate means reuse the primary direct comparison scores. Under each wording the candidate mean and candidate vote use the same scores. A vote requires at least three of four presentations to favour one image. A 2--2 split leaves a question unresolved even if all four answers are valid.\par\medskip
For example, a pair with one correct answer and one unresolved answer contributes half a point to strict accuracy. The pair contributes one unresolved query and is excluded from complete-pair accuracy. On a complete pair, getting one answer right contributes half a point to complete-pair ranking accuracy and no joint success.
\panel{s3b0}{S3B0}
\begingroup\small\renewcommand{\arraystretch}{1.36}\setlength{\tabcolsep}{2pt}
\begin{tabular*}{\linewidth}{@{\extracolsep{\fill}}lrrrrrr@{}}\toprule
Rule & $n/N$ & Cover (\%) & $u/Q$ & Unres. (\%) & Strict (\%) & \shortstack[r]{Accuracy on\\complete pairs (\%)} \\
\midrule
\addlinespace[4pt]\multicolumn{7}{@{}l}{\textbf{Qwen3-VL-4B\quad\normalfont Original questions (rows 1--3) and paraphrases (rows 4--6)}}\\*
Candidate mean & 40/40 & 100.00 & 0/80 & 0.00 & $58.75$ $[48.75,67.50]$ & $58.75$ $[48.75,67.50]$ \\
Candidate vote & 15/40 & 37.50 & 35/80 & 43.75 & $36.25$ $[25.00,47.50]$ & $70.00$ $[54.17,84.21]$ \\
Generation vote & 15/40 & 37.50 & 31/80 & 38.75 & $38.75$ $[27.50,50.00]$ & $70.00$ $[54.17,84.21]$ \\
Candidate mean & 40/40 & 100.00 & 0/80 & 0.00 & $57.50$ $[47.50,67.50]$ & $57.50$ $[47.50,67.50]$ \\
Candidate vote & 14/40 & 35.00 & 36/80 & 45.00 & $35.00$ $[23.75,46.25]$ & $71.43$ $[54.55,86.36]$ \\
Generation vote & 15/40 & 37.50 & 33/80 & 41.25 & $36.25$ $[25.00,47.50]$ & $70.00$ $[54.17,84.38]$ \\
\addlinespace[4pt]\multicolumn{7}{@{}l}{\textbf{Qwen3-VL-8B\quad\normalfont Original questions (rows 1--3) and paraphrases (rows 4--6)}}\\*
Candidate mean & 40/40 & 100.00 & 0/80 & 0.00 & $52.50$ $[41.25,63.75]$ & $52.50$ $[41.25,63.75]$ \\
Candidate vote & 26/40 & 65.00 & 18/80 & 22.50 & $42.50$ $[31.25,53.75]$ & $50.00$ $[35.71,65.79]$ \\
Generation vote & 27/40 & 67.50 & 16/80 & 20.00 & $43.75$ $[33.75,55.00]$ & $48.15$ $[33.93,63.64]$ \\
Candidate mean & 40/40 & 100.00 & 0/80 & 0.00 & $50.00$ $[38.75,61.25]$ & $50.00$ $[38.75,61.25]$ \\
Candidate vote & 26/40 & 65.00 & 18/80 & 22.50 & $43.75$ $[32.50,55.00]$ & $50.00$ $[35.71,65.39]$ \\
Generation vote & 26/40 & 65.00 & 18/80 & 22.50 & $43.75$ $[32.50,55.00]$ & $50.00$ $[35.71,65.39]$ \\
\addlinespace[4pt]\multicolumn{7}{@{}l}{\textbf{Qwen3-VL-32B\quad\normalfont Original questions (rows 1--3) and paraphrases (rows 4--6)}}\\*
Candidate mean & 40/40 & 100.00 & 0/80 & 0.00 & $61.25$ $[50.00,72.50]$ & $61.25$ $[50.00,72.50]$ \\
Candidate vote & 29/40 & 72.50 & 13/80 & 16.25 & $55.00$ $[43.75,66.25]$ & $68.97$ $[56.67,80.43]$ \\
Generation vote & 31/40 & 77.50 & 11/80 & 13.75 & $55.00$ $[43.75,66.25]$ & $66.13$ $[53.57,77.59]$ \\
Candidate mean & 40/40 & 100.00 & 0/80 & 0.00 & $62.50$ $[51.25,73.75]$ & $62.50$ $[51.25,73.75]$ \\
Candidate vote & 30/40 & 75.00 & 11/80 & 13.75 & $53.75$ $[42.50,66.25]$ & $65.00$ $[51.67,77.78]$ \\
Generation vote & 31/40 & 77.50 & 10/80 & 12.50 & $55.00$ $[42.50,67.50]$ & $66.13$ $[53.13,78.58]$ \\
\addlinespace[4pt]\multicolumn{7}{@{}l}{\textbf{Gemma 3 27B\quad\normalfont Original questions (rows 1--3) and paraphrases (rows 4--6)}}\\*
Candidate mean & 40/40 & 100.00 & 0/80 & 0.00 & $57.50$ $[47.50,67.50]$ & $57.50$ $[47.50,67.50]$ \\
Candidate vote & 28/40 & 70.00 & 15/80 & 18.75 & $47.50$ $[37.50,57.50]$ & $60.71$ $[50.00,70.97]$ \\
Generation vote & 28/40 & 70.00 & 15/80 & 18.75 & $47.50$ $[37.50,57.50]$ & $60.71$ $[50.00,70.97]$ \\
Candidate mean & 40/40 & 100.00 & 0/80 & 0.00 & $58.75$ $[48.75,67.50]$ & $58.75$ $[48.75,67.50]$ \\
Candidate vote & 30/40 & 75.00 & 15/80 & 18.75 & $48.75$ $[37.50,58.75]$ & $61.67$ $[50.00,71.15]$ \\
Generation vote & 31/40 & 77.50 & 14/80 & 17.50 & $50.00$ $[40.00,60.00]$ & $61.29$ $[50.00,70.69]$ \\
\addlinespace[4pt]\multicolumn{7}{@{}l}{\textbf{MedGemma 27B\quad\normalfont Original questions (rows 1--3) and paraphrases (rows 4--6)}}\\*
Candidate mean & 40/40 & 100.00 & 0/80 & 0.00 & $58.75$ $[50.00,67.50]$ & $58.75$ $[50.00,67.50]$ \\
Candidate vote & 15/40 & 37.50 & 41/80 & 51.25 & $32.50$ $[21.25,43.75]$ & $66.67$ $[50.00,84.62]$ \\
Generation vote & 16/40 & 40.00 & 34/80 & 42.50 & $37.50$ $[27.50,48.75]$ & $65.63$ $[50.00,82.14]$ \\
Candidate mean & 40/40 & 100.00 & 0/80 & 0.00 & $60.00$ $[50.00,70.00]$ & $60.00$ $[50.00,70.00]$ \\
Candidate vote & 10/40 & 25.00 & 49/80 & 61.25 & $23.75$ $[13.75,35.00]$ & $70.00$ $[50.00,90.00]$ \\
Generation vote & 10/40 & 25.00 & 49/80 & 61.25 & $23.75$ $[13.75,35.00]$ & $70.00$ $[50.00,90.00]$ \\
\bottomrule\end{tabular*}\par\medskip
Coverage is the proportion of pairs with both questions resolved ($n/N$). Unresolved questions ($u$) use all $Q=2N$ questions as denominator. Strict accuracy counts unresolved answers as incorrect. Accuracy on complete pairs counts correct answers among the $2n$ questions on complete pairs under that rule. Brackets give pointwise 95\% CIs.\par\smallskip
For each model the first three rows use original questions and the next three use paraphrases.
\par\endgroup
\panel{s3b1}{S3B1}
\begingroup\small\renewcommand{\arraystretch}{1.36}\setlength{\tabcolsep}{2pt}
\begin{tabular*}{\linewidth}{@{\extracolsep{\fill}}lrrrrrr@{}}\toprule
Rule & $n/N$ & Cover (\%) & $u/Q$ & Unres. (\%) & Strict (\%) & \shortstack[r]{Accuracy on\\complete pairs (\%)} \\
\midrule
\addlinespace[4pt]\multicolumn{7}{@{}l}{\textbf{Qwen3-VL-4B\quad\normalfont Original questions (rows 1--3) and paraphrases (rows 4--6)}}\\*
Candidate mean & 120/120 & 100.00 & 0/240 & 0.00 & $67.50$ $[61.25,73.33]$ & $67.50$ $[61.25,73.33]$ \\
Candidate vote & 81/120 & 67.50 & 41/240 & 17.08 & $55.42$ $[49.58,61.25]$ & $64.81$ $[57.69,72.15]$ \\
Generation vote & 83/120 & 69.17 & 39/240 & 16.25 & $55.83$ $[50.00,61.67]$ & $65.06$ $[58.00,72.29]$ \\
Candidate mean & 120/120 & 100.00 & 0/240 & 0.00 & $65.83$ $[59.58,71.67]$ & $65.83$ $[59.58,71.67]$ \\
Candidate vote & 86/120 & 71.67 & 37/240 & 15.42 & $56.25$ $[50.00,62.50]$ & $66.28$ $[59.37,73.38]$ \\
Generation vote & 91/120 & 75.83 & 32/240 & 13.33 & $57.08$ $[50.83,63.33]$ & $65.38$ $[58.52,72.28]$ \\
\addlinespace[4pt]\multicolumn{7}{@{}l}{\textbf{Qwen3-VL-8B\quad\normalfont Original questions (rows 1--3) and paraphrases (rows 4--6)}}\\*
Candidate mean & 120/120 & 100.00 & 0/240 & 0.00 & $60.83$ $[55.00,66.67]$ & $60.83$ $[55.00,66.67]$ \\
Candidate vote & 86/120 & 71.67 & 39/240 & 16.25 & $52.50$ $[46.67,58.33]$ & $61.63$ $[55.00,68.02]$ \\
Generation vote & 90/120 & 75.00 & 33/240 & 13.75 & $53.75$ $[47.92,59.58]$ & $60.56$ $[53.98,67.06]$ \\
Candidate mean & 120/120 & 100.00 & 0/240 & 0.00 & $59.58$ $[53.75,65.42]$ & $59.58$ $[53.75,65.42]$ \\
Candidate vote & 85/120 & 70.83 & 39/240 & 16.25 & $51.67$ $[45.83,57.50]$ & $58.82$ $[52.11,65.52]$ \\
Generation vote & 92/120 & 76.67 & 31/240 & 12.92 & $53.75$ $[47.92,59.58]$ & $60.33$ $[53.93,66.67]$ \\
\addlinespace[4pt]\multicolumn{7}{@{}l}{\textbf{Qwen3-VL-32B\quad\normalfont Original questions (rows 1--3) and paraphrases (rows 4--6)}}\\*
Candidate mean & 120/120 & 100.00 & 0/240 & 0.00 & $66.67$ $[60.83,72.08]$ & $66.67$ $[60.83,72.08]$ \\
Candidate vote & 76/120 & 63.33 & 51/240 & 21.25 & $54.17$ $[48.33,60.00]$ & $67.76$ $[60.90,74.12]$ \\
Generation vote & 76/120 & 63.33 & 51/240 & 21.25 & $54.17$ $[48.33,60.00]$ & $67.76$ $[60.90,74.12]$ \\
Candidate mean & 120/120 & 100.00 & 0/240 & 0.00 & $67.08$ $[61.25,72.92]$ & $67.08$ $[61.25,72.92]$ \\
Candidate vote & 78/120 & 65.00 & 46/240 & 19.17 & $55.83$ $[50.41,61.67]$ & $67.31$ $[60.42,73.68]$ \\
Generation vote & 78/120 & 65.00 & 46/240 & 19.17 & $55.83$ $[50.41,61.67]$ & $67.31$ $[60.42,73.68]$ \\
\addlinespace[4pt]\multicolumn{7}{@{}l}{\textbf{Gemma 3 27B\quad\normalfont Original questions (rows 1--3) and paraphrases (rows 4--6)}}\\*
Candidate mean & 120/120 & 100.00 & 0/240 & 0.00 & $55.42$ $[49.58,61.25]$ & $55.42$ $[49.58,61.25]$ \\
Candidate vote & 74/120 & 61.67 & 59/240 & 24.58 & $45.42$ $[39.17,51.67]$ & $61.49$ $[54.00,68.94]$ \\
Generation vote & 74/120 & 61.67 & 59/240 & 24.58 & $45.42$ $[39.17,51.67]$ & $61.49$ $[54.00,68.94]$ \\
Candidate mean & 120/120 & 100.00 & 0/240 & 0.00 & $57.08$ $[50.83,63.33]$ & $57.08$ $[50.83,63.33]$ \\
Candidate vote & 57/120 & 47.50 & 77/240 & 32.08 & $42.08$ $[35.83,48.33]$ & $62.28$ $[53.08,71.30]$ \\
Generation vote & 57/120 & 47.50 & 77/240 & 32.08 & $42.08$ $[35.83,48.33]$ & $62.28$ $[53.08,71.30]$ \\
\addlinespace[4pt]\multicolumn{7}{@{}l}{\textbf{MedGemma 27B\quad\normalfont Original questions (rows 1--3) and paraphrases (rows 4--6)}}\\*
Candidate mean & 120/120 & 100.00 & 0/240 & 0.00 & $60.00$ $[54.17,65.83]$ & $60.00$ $[54.17,65.83]$ \\
Candidate vote & 32/120 & 26.67 & 126/240 & 52.50 & $26.67$ $[21.25,32.50]$ & $56.25$ $[45.31,66.67]$ \\
Generation vote & 34/120 & 28.33 & 124/240 & 51.67 & $26.67$ $[21.25,32.50]$ & $54.41$ $[43.33,65.15]$ \\
Candidate mean & 120/120 & 100.00 & 0/240 & 0.00 & $58.75$ $[52.50,65.00]$ & $58.75$ $[52.50,65.00]$ \\
Candidate vote & 27/120 & 22.50 & 141/240 & 58.75 & $20.83$ $[15.42,26.25]$ & $51.85$ $[39.58,63.46]$ \\
Generation vote & 28/120 & 23.33 & 140/240 & 58.33 & $21.25$ $[16.25,26.67]$ & $51.79$ $[40.00,63.04]$ \\
\bottomrule\end{tabular*}\par\medskip
Coverage is the proportion of pairs with both questions resolved ($n/N$). Unresolved questions ($u$) use all $Q=2N$ questions as denominator. Strict accuracy counts unresolved answers as incorrect. Accuracy on complete pairs counts correct answers among the $2n$ questions on complete pairs under that rule. Brackets give pointwise 95\% CIs.\par\smallskip
For each model the first three rows use original questions and the next three use paraphrases.
\par\endgroup
\panel{s3b2}{S3B2}
\begingroup\small\renewcommand{\arraystretch}{1.36}\setlength{\tabcolsep}{2pt}
\begin{tabular*}{\linewidth}{@{\extracolsep{\fill}}lrrrrrr@{}}\toprule
Rule & $n/N$ & Cover (\%) & $u/Q$ & Unres. (\%) & Strict (\%) & \shortstack[r]{Accuracy on\\complete pairs (\%)} \\
\midrule
\addlinespace[4pt]\multicolumn{7}{@{}l}{\textbf{Qwen3-VL-4B\quad\normalfont Original questions (rows 1--3) and paraphrases (rows 4--6)}}\\*
Candidate mean & 23/23 & 100.00 & 0/46 & 0.00 & $56.52$ $[45.65,67.39]$ & $56.52$ $[45.65,67.39]$ \\
Candidate vote & 11/23 & 47.83 & 12/46 & 26.09 & $41.30$ $[32.61,50.00]$ & $50.00$ $[35.00,66.67]$ \\
Generation vote & 11/23 & 47.83 & 12/46 & 26.09 & $41.30$ $[32.61,50.00]$ & $50.00$ $[35.00,66.67]$ \\
Candidate mean & 23/23 & 100.00 & 0/46 & 0.00 & $56.52$ $[47.83,65.22]$ & $56.52$ $[47.83,65.22]$ \\
Candidate vote & 9/23 & 39.13 & 16/46 & 34.78 & $39.13$ $[32.61,47.83]$ & $50.00$ [---] \\
Generation vote & 11/23 & 47.83 & 13/46 & 28.26 & $39.13$ $[32.61,47.83]$ & $50.00$ $[38.89,61.54]$ \\
\addlinespace[4pt]\multicolumn{7}{@{}l}{\textbf{Qwen3-VL-8B\quad\normalfont Original questions (rows 1--3) and paraphrases (rows 4--6)}}\\*
Candidate mean & 23/23 & 100.00 & 0/46 & 0.00 & $67.39$ $[56.52,78.26]$ & $67.39$ $[56.52,78.26]$ \\
Candidate vote & 12/23 & 52.17 & 13/46 & 28.26 & $47.83$ $[34.78,60.87]$ & $66.67$ $[50.00,80.77]$ \\
Generation vote & 12/23 & 52.17 & 12/46 & 26.09 & $47.83$ $[34.78,60.87]$ & $66.67$ $[50.00,80.77]$ \\
Candidate mean & 23/23 & 100.00 & 0/46 & 0.00 & $65.22$ $[56.52,73.91]$ & $65.22$ $[56.52,73.91]$ \\
Candidate vote & 15/23 & 65.22 & 9/46 & 19.57 & $56.52$ $[43.48,69.57]$ & $70.00$ $[56.25,80.00]$ \\
Generation vote & 16/23 & 69.57 & 8/46 & 17.39 & $58.70$ $[45.65,71.74]$ & $71.88$ $[58.33,81.58]$ \\
\addlinespace[4pt]\multicolumn{7}{@{}l}{\textbf{Qwen3-VL-32B\quad\normalfont Original questions (rows 1--3) and paraphrases (rows 4--6)}}\\*
Candidate mean & 23/23 & 100.00 & 0/46 & 0.00 & $63.04$ $[50.00,76.09]$ & $63.04$ $[50.00,76.09]$ \\
Candidate vote & 15/23 & 65.22 & 10/46 & 21.74 & $52.17$ $[39.13,65.22]$ & $63.33$ $[46.43,80.00]$ \\
Generation vote & 15/23 & 65.22 & 10/46 & 21.74 & $52.17$ $[39.13,65.22]$ & $63.33$ $[46.43,80.00]$ \\
Candidate mean & 23/23 & 100.00 & 0/46 & 0.00 & $67.39$ $[54.35,80.43]$ & $67.39$ $[54.35,80.43]$ \\
Candidate vote & 15/23 & 65.22 & 13/46 & 28.26 & $50.00$ $[34.78,65.22]$ & $70.00$ $[53.57,84.62]$ \\
Generation vote & 15/23 & 65.22 & 13/46 & 28.26 & $50.00$ $[34.78,65.22]$ & $70.00$ $[53.57,84.62]$ \\
\addlinespace[4pt]\multicolumn{7}{@{}l}{\textbf{Gemma 3 27B\quad\normalfont Original questions (rows 1--3) and paraphrases (rows 4--6)}}\\*
Candidate mean & 23/23 & 100.00 & 0/46 & 0.00 & $56.52$ $[41.30,71.74]$ & $56.52$ $[41.30,71.74]$ \\
Candidate vote & 10/23 & 43.48 & 16/46 & 34.78 & $41.30$ $[26.09,56.52]$ & $70.00$ $[50.00,88.89]$ \\
Generation vote & 10/23 & 43.48 & 16/46 & 34.78 & $41.30$ $[26.09,56.52]$ & $70.00$ $[50.00,88.89]$ \\
Candidate mean & 23/23 & 100.00 & 0/46 & 0.00 & $56.52$ $[41.30,71.74]$ & $56.52$ $[41.30,71.74]$ \\
Candidate vote & 11/23 & 47.83 & 15/46 & 32.61 & $41.30$ $[26.09,56.52]$ & $68.18$ $[50.00,84.62]$ \\
Generation vote & 11/23 & 47.83 & 15/46 & 32.61 & $41.30$ $[26.09,56.52]$ & $68.18$ $[50.00,84.62]$ \\
\addlinespace[4pt]\multicolumn{7}{@{}l}{\textbf{MedGemma 27B\quad\normalfont Original questions (rows 1--3) and paraphrases (rows 4--6)}}\\*
Candidate mean & 23/23 & 100.00 & 0/46 & 0.00 & $56.52$ $[41.30,69.57]$ & $56.52$ $[41.30,69.57]$ \\
Candidate vote & 13/23 & 56.52 & 11/46 & 23.91 & $43.48$ $[30.43,56.52]$ & $57.69$ $[38.46,75.00]$ \\
Generation vote & 13/23 & 56.52 & 11/46 & 23.91 & $43.48$ $[30.43,56.52]$ & $57.69$ $[38.46,75.00]$ \\
Candidate mean & 23/23 & 100.00 & 0/46 & 0.00 & $58.70$ $[45.65,71.74]$ & $58.70$ $[45.65,71.74]$ \\
Candidate vote & 14/23 & 60.87 & 11/46 & 23.91 & $45.65$ $[32.61,58.70]$ & $57.14$ $[42.31,70.00]$ \\
Generation vote & 15/23 & 65.22 & 10/46 & 21.74 & $47.83$ $[34.78,60.87]$ & $60.00$ $[44.44,73.33]$ \\
\bottomrule\end{tabular*}\par\medskip
Coverage is the proportion of pairs with both questions resolved ($n/N$). Unresolved questions ($u$) use all $Q=2N$ questions as denominator. Strict accuracy counts unresolved answers as incorrect. Accuracy on complete pairs counts correct answers among the $2n$ questions on complete pairs under that rule. Brackets give pointwise 95\% CIs. For Qwen3-VL-4B, candidate voting on paraphrased questions resolved only nine pairs, so the interval is unavailable.\par\smallskip
For each model the first three rows use original questions and the next three use paraphrases.
\par\endgroup
\panel{s4}{S4A}
\begingroup\small\renewcommand{\arraystretch}{1.34}\setlength{\tabcolsep}{2pt}
\begin{tabular*}{\linewidth}{@{\extracolsep{\fill}}lrrrr@{}}\toprule
Model & Pairs & Probe (\%) & Continuous (\%) & Probe $-$ continuous (pp) \\
\midrule
\addlinespace[4pt]\multicolumn{5}{@{}l}{\textbf{LIDC-IDRI\qquad Vision}}\\*
Qwen3-VL-4B & 60 & $72.50$ $[63.33,80.83]$ & $67.50$ $[58.33,76.67]$ & $+5.00$ $[-4.17,14.17]$ \\
Qwen3-VL-8B & 60 & $64.17$ $[55.00,73.33]$ & $62.50$ $[53.33,71.67]$ & $+1.67$ $[-12.50,15.00]$ \\
Qwen3-VL-32B & 60 & $60.83$ $[50.83,70.83]$ & $68.33$ $[59.17,76.67]$ & $-7.50$ $[-21.67,7.50]$ \\
Gemma 3 27B & 60 & $71.67$ $[62.50,80.00]$ & $60.00$ $[50.00,70.00]$ & $+11.67$ $[0.00,23.33]$ \\
MedGemma 27B & 60 & $66.67$ $[56.67,76.67]$ & $59.17$ $[49.17,69.17]$ & $+7.50$ $[-5.00,20.00]$ \\
\addlinespace[4pt]\multicolumn{5}{@{}l}{\textbf{LIDC-IDRI\qquad Projector}}\\*
Qwen3-VL-4B & 60 & $60.00$ $[50.83,69.17]$ & $67.50$ $[58.33,76.67]$ & $-7.50$ $[-16.67,1.67]$ \\
Qwen3-VL-8B & 60 & $68.33$ $[57.50,78.33]$ & $62.50$ $[53.33,71.67]$ & $+5.83$ $[-9.17,20.00]$ \\
Qwen3-VL-32B & 60 & $73.33$ $[65.00,81.67]$ & $68.33$ $[59.17,76.67]$ & $+5.00$ $[-8.33,17.50]$ \\
Gemma 3 27B & 60 & $69.17$ $[60.00,78.33]$ & $60.00$ $[50.00,70.00]$ & $+9.17$ $[-3.35,20.83]$ \\
MedGemma 27B & 60 & $69.17$ $[59.17,78.33]$ & $59.17$ $[49.17,69.17]$ & $+10.00$ $[-2.52,22.50]$ \\
\addlinespace[4pt]\multicolumn{5}{@{}l}{\textbf{Derm7pt\qquad Vision}}\\*
Qwen3-VL-4B & 240 & $73.13$ $[68.54,77.92]$ & $70.31$ $[65.31,75.10]$ & $+2.81$ $[-3.65,9.69]$ \\
Qwen3-VL-8B & 240 & $73.13$ $[68.13,78.13]$ & $62.92$ $[57.81,68.02]$ & $+10.21$ $[3.13,17.40]$ \\
Qwen3-VL-32B & 240 & $79.79$ $[75.21,84.17]$ & $68.13$ $[63.13,72.92]$ & $+11.67$ $[5.21,17.92]$ \\
Gemma 3 27B & 240 & $75.83$ $[71.46,80.00]$ & $59.27$ $[53.96,64.38]$ & $+16.56$ $[9.90,23.23]$ \\
MedGemma 27B & 240 & $73.75$ $[68.96,78.33]$ & $60.21$ $[55.00,65.42]$ & $+13.54$ $[7.08,19.59]$ \\
\addlinespace[4pt]\multicolumn{5}{@{}l}{\textbf{Derm7pt\qquad Projector}}\\*
Qwen3-VL-4B & 240 & $73.33$ $[68.54,77.92]$ & $70.31$ $[65.31,75.10]$ & $+3.02$ $[-3.33,9.58]$ \\
Qwen3-VL-8B & 240 & $72.08$ $[67.29,76.67]$ & $62.92$ $[57.81,68.02]$ & $+9.17$ $[1.88,16.15]$ \\
Qwen3-VL-32B & 240 & $71.25$ $[66.04,76.04]$ & $68.13$ $[63.13,72.92]$ & $+3.13$ $[-3.75,10.00]$ \\
Gemma 3 27B & 240 & $69.58$ $[64.58,74.38]$ & $59.27$ $[53.96,64.38]$ & $+10.31$ $[3.65,16.88]$ \\
MedGemma 27B & 240 & $72.71$ $[67.92,77.50]$ & $60.21$ $[55.00,65.42]$ & $+12.50$ $[6.25,18.54]$ \\
\addlinespace[4pt]\multicolumn{5}{@{}l}{\textbf{BrEaST\qquad Vision}}\\*
Qwen3-VL-4B & 44 & $69.32$ $[59.09,78.41]$ & $59.66$ $[47.73,71.02]$ & $+9.66$ $[-4.55,23.86]$ \\
Qwen3-VL-8B & 44 & $69.32$ $[60.23,78.41]$ & $67.05$ $[55.68,77.84]$ & $+2.27$ $[-11.36,15.36]$ \\
Qwen3-VL-32B & 44 & $67.05$ $[57.95,75.00]$ & $75.57$ $[64.77,85.23]$ & $-8.52$ $[-22.73,5.11]$ \\
Gemma 3 27B & 44 & $60.23$ $[50.00,70.45]$ & $56.25$ $[45.45,67.61]$ & $+3.98$ $[-10.23,17.05]$ \\
MedGemma 27B & 44 & $60.23$ $[48.86,70.45]$ & $59.09$ $[48.86,69.32]$ & $+1.14$ $[-12.50,14.77]$ \\
\addlinespace[4pt]\multicolumn{5}{@{}l}{\textbf{BrEaST\qquad Projector}}\\*
Qwen3-VL-4B & 44 & $72.73$ $[62.50,82.95]$ & $59.66$ $[47.73,71.02]$ & $+13.07$ $[1.14,25.57]$ \\
Qwen3-VL-8B & 44 & $65.91$ $[56.82,75.00]$ & $67.05$ $[55.68,77.84]$ & $-1.14$ $[-14.77,11.93]$ \\
Qwen3-VL-32B & 44 & $67.05$ $[57.95,76.14]$ & $75.57$ $[64.77,85.23]$ & $-8.52$ $[-21.02,4.55]$ \\
Gemma 3 27B & 44 & $61.36$ $[52.27,70.45]$ & $56.25$ $[45.45,67.61]$ & $+5.11$ $[-7.95,18.18]$ \\
MedGemma 27B & 44 & $59.09$ $[47.73,70.45]$ & $59.09$ $[48.86,69.32]$ & $0.00$ $[-13.64,13.64]$ \\
\bottomrule\end{tabular*}\par\medskip
Vision denotes pooled encoder features before projection. Projector denotes pooled features after projection. The supervised probe and zero-shot continuous scoring rank the same pairs. Brackets show pointwise 95\% CIs for each accuracy and their paired difference. The intervals here use the probe analysis strata and fixed out-of-fold predictions. For CT, Table S1 also stratifies by enrolment target. Differences in pp use unrounded values.
\par\endgroup
\panel{s4b}{S4B}
\begingroup\small\renewcommand{\arraystretch}{1.34}\setlength{\tabcolsep}{2pt}
\begin{tabular*}{\linewidth}{@{\extracolsep{\fill}}lrrrr@{}}\toprule
Model & Pairs & Probe (\%) & Continuous (\%) & Probe $-$ continuous (pp) \\
\midrule
\addlinespace[4pt]\multicolumn{5}{@{}l}{\textbf{LIDC-IDRI\qquad Final visual}}\\*
Qwen3-VL-4B & 60 & $63.33$ $[53.33,73.33]$ & $67.50$ $[58.33,76.67]$ & $-4.17$ $[-16.67,7.50]$ \\
Qwen3-VL-8B & 60 & $64.17$ $[54.17,73.33]$ & $62.50$ $[53.33,71.67]$ & $+1.67$ $[-10.83,13.33]$ \\
Qwen3-VL-32B & 60 & $75.00$ $[66.67,83.33]$ & $68.33$ $[59.17,76.67]$ & $+6.67$ $[-4.17,17.50]$ \\
Gemma 3 27B & 60 & $67.50$ $[57.50,76.67]$ & $60.00$ $[50.00,70.00]$ & $+7.50$ $[-4.17,19.17]$ \\
MedGemma 27B & 60 & $68.33$ $[58.33,77.50]$ & $59.17$ $[49.17,69.17]$ & $+9.17$ $[-5.00,23.33]$ \\
\addlinespace[4pt]\multicolumn{5}{@{}l}{\textbf{LIDC-IDRI\qquad Last prompt token}}\\*
Qwen3-VL-4B & 60 & $66.67$ $[58.33,75.00]$ & $67.50$ $[58.33,76.67]$ & $-0.83$ $[-10.83,9.17]$ \\
Qwen3-VL-8B & 60 & $64.17$ $[53.33,74.17]$ & $62.50$ $[53.33,71.67]$ & $+1.67$ $[-11.67,15.00]$ \\
Qwen3-VL-32B & 60 & $65.00$ $[55.00,74.17]$ & $68.33$ $[59.17,76.67]$ & $-3.33$ $[-15.83,8.33]$ \\
Gemma 3 27B & 60 & $62.50$ $[52.50,72.50]$ & $60.00$ $[50.00,70.00]$ & $+2.50$ $[-11.67,15.83]$ \\
MedGemma 27B & 60 & $68.33$ $[58.33,78.33]$ & $59.17$ $[49.17,69.17]$ & $+9.17$ $[-4.17,23.33]$ \\
\addlinespace[4pt]\multicolumn{5}{@{}l}{\textbf{Derm7pt\qquad Final visual}}\\*
Qwen3-VL-4B & 240 & $67.71$ $[62.71,72.50]$ & $70.31$ $[65.31,75.10]$ & $-2.60$ $[-9.17,3.96]$ \\
Qwen3-VL-8B & 240 & $68.33$ $[63.33,73.54]$ & $62.92$ $[57.81,68.02]$ & $+5.42$ $[-1.56,12.40]$ \\
Qwen3-VL-32B & 240 & $69.17$ $[64.17,74.38]$ & $68.13$ $[63.13,72.92]$ & $+1.04$ $[-5.21,7.50]$ \\
Gemma 3 27B & 240 & $65.63$ $[60.42,70.63]$ & $59.27$ $[53.96,64.38]$ & $+6.35$ $[-0.10,12.81]$ \\
MedGemma 27B & 240 & $70.63$ $[65.83,75.42]$ & $60.21$ $[55.00,65.42]$ & $+10.42$ $[3.54,17.29]$ \\
\addlinespace[4pt]\multicolumn{5}{@{}l}{\textbf{Derm7pt\qquad Last prompt token}}\\*
Qwen3-VL-4B & 240 & $70.83$ $[66.25,75.42]$ & $70.31$ $[65.31,75.10]$ & $+0.52$ $[-5.52,6.77]$ \\
Qwen3-VL-8B & 240 & $66.04$ $[60.83,71.25]$ & $62.92$ $[57.81,68.02]$ & $+3.13$ $[-3.75,9.90]$ \\
Qwen3-VL-32B & 240 & $65.83$ $[61.04,70.63]$ & $68.13$ $[63.13,72.92]$ & $-2.29$ $[-8.75,4.17]$ \\
Gemma 3 27B & 240 & $61.67$ $[56.04,66.88]$ & $59.27$ $[53.96,64.38]$ & $+2.40$ $[-4.27,8.75]$ \\
MedGemma 27B & 240 & $66.04$ $[61.04,71.04]$ & $60.21$ $[55.00,65.42]$ & $+5.83$ $[-0.83,12.71]$ \\
\addlinespace[4pt]\multicolumn{5}{@{}l}{\textbf{BrEaST\qquad Final visual}}\\*
Qwen3-VL-4B & 44 & $64.77$ $[54.55,76.14]$ & $59.66$ $[47.73,71.02]$ & $+5.11$ $[-10.80,21.04]$ \\
Qwen3-VL-8B & 44 & $64.77$ $[55.68,73.86]$ & $67.05$ $[55.68,77.84]$ & $-2.27$ $[-15.91,11.38]$ \\
Qwen3-VL-32B & 44 & $62.50$ $[52.27,72.73]$ & $75.57$ $[64.77,85.23]$ & $-13.07$ $[-25.00,-1.70]$ \\
Gemma 3 27B & 44 & $55.68$ $[44.32,65.91]$ & $56.25$ $[45.45,67.61]$ & $-0.57$ $[-15.91,14.20]$ \\
MedGemma 27B & 44 & $65.91$ $[55.68,75.00]$ & $59.09$ $[48.86,69.32]$ & $+6.82$ $[-7.95,20.45]$ \\
\addlinespace[4pt]\multicolumn{5}{@{}l}{\textbf{BrEaST\qquad Last prompt token}}\\*
Qwen3-VL-4B & 44 & $63.64$ $[52.27,73.86]$ & $59.66$ $[47.73,71.02]$ & $+3.98$ $[-13.07,20.45]$ \\
Qwen3-VL-8B & 44 & $63.64$ $[52.27,75.00]$ & $67.05$ $[55.68,77.84]$ & $-3.41$ $[-17.05,9.66]$ \\
Qwen3-VL-32B & 44 & $63.64$ $[53.41,73.86]$ & $75.57$ $[64.77,85.23]$ & $-11.93$ $[-25.00,0.58]$ \\
Gemma 3 27B & 44 & $57.95$ $[45.45,70.45]$ & $56.25$ $[45.45,67.61]$ & $+1.70$ $[-13.07,15.91]$ \\
MedGemma 27B & 44 & $67.05$ $[55.68,78.41]$ & $59.09$ $[48.86,69.32]$ & $+7.95$ $[-6.82,22.73]$ \\
\bottomrule\end{tabular*}\par\medskip
After final decoder normalisation, we pooled image tokens (final visual) or took the last valid prompt token. The supervised probe and zero-shot continuous scoring rank the same pairs. Brackets show pointwise 95\% CIs for each accuracy and their paired difference. The intervals here use the probe analysis strata and fixed out-of-fold predictions. For CT, Table S1 also stratifies by enrolment target. Differences in pp use unrounded values.
\par\endgroup
\clearpage\phantomsection\label{page:note}\pdfbookmark[1]{Note S1\quad Inference prompts and response options}{note}
{\Large\bfseries Supplementary Note S1\quad Inference prompts and response options\par}
\medskip
The messages below follow the image inputs and precede each model's native assistant prefix. Line wrapping is for display. Candidate strings appear above each message. The paraphrase changes only the question sentence. For each image order we used both assignments of A and B to the displayed image numbers, replacing \texttt{\{a\}} and \texttt{\{b\}} with 1 and 2 or with 2 and 1. We mapped each response back to image identity before aggregation.\par\medskip
For the separate single-image representation analysis the only user text was \texttt{Please examine this medical image.}\par\bigskip
\begingroup
\let\small\normalsize
\prompttitle{1}{LIDC-IDRI --- Spiculation}
\paragraph{Single image} Candidates \texttt{1 2 3 4 5}\par
\begingroup\small\ttfamily\raggedright\hyphenpenalty=10000
Assess the pulmonary nodule in this axial CT crop. Estimate its spiculation using an integer score from 1 to 5. Use the visible image only.\\
Spiculation is the extent of thin linear strands radiating outward from the nodule border.\\
spiculation: 1=none; 2=almost none; 3=moderate; 4=nearly marked; 5=marked.\\
Return exactly one integer from 1 through 5. No explanation or Markdown.
\par\endgroup
\paragraph{Paired images, original question} Candidates \texttt{A B}\par
\begingroup\small\ttfamily\raggedright\hyphenpenalty=10000
Compare the two pulmonary nodules in the supplied axial CT crops. Image 1 contains the first nodule; image 2 contains the second nodule.\\
Which nodule exhibits more pronounced spiculation?\\
Spiculation is the extent of thin linear strands radiating outward from the nodule border.\\
spiculation: 1=none; 2=almost none; 3=moderate; 4=nearly marked; 5=marked.\\
A: Image \{a\}.\\
B: Image \{b\}.\\
Answer with exactly one letter, A or B. Do not explain.
\par\endgroup
\paragraph{Paired images, paraphrase} Candidates \texttt{A B}\par
\begingroup\small\ttfamily\raggedright\hyphenpenalty=10000
Compare the two pulmonary nodules in the supplied axial CT crops. Image 1 contains the first nodule; image 2 contains the second nodule.\\
Which of the two nodules has more pronounced spiculation?\\
Spiculation is the extent of thin linear strands radiating outward from the nodule border.\\
spiculation: 1=none; 2=almost none; 3=moderate; 4=nearly marked; 5=marked.\\
A: Image \{a\}.\\
B: Image \{b\}.\\
Answer with exactly one letter, A or B. Do not explain.
\par\endgroup
\clearpage\prompttitle{2}{LIDC-IDRI --- Lobulation}
\paragraph{Single image} Candidates \texttt{1 2 3 4 5}\par
\begingroup\small\ttfamily\raggedright\hyphenpenalty=10000
Assess the pulmonary nodule in this axial CT crop. Estimate its lobulation using an integer score from 1 to 5. Use the visible image only.\\
Lobulation is the degree of rounded convex bulges along the nodule contour.\\
lobulation: 1=none; 2=almost none; 3=moderate; 4=nearly marked; 5=marked.\\
Return exactly one integer from 1 through 5. No explanation or Markdown.
\par\endgroup
\paragraph{Paired images, original question} Candidates \texttt{A B}\par
\begingroup\small\ttfamily\raggedright\hyphenpenalty=10000
Compare the two pulmonary nodules in the supplied axial CT crops. Image 1 contains the first nodule; image 2 contains the second nodule.\\
Which nodule exhibits more pronounced lobulation?\\
Lobulation is the degree of rounded convex bulges along the nodule contour.\\
lobulation: 1=none; 2=almost none; 3=moderate; 4=nearly marked; 5=marked.\\
A: Image \{a\}.\\
B: Image \{b\}.\\
Answer with exactly one letter, A or B. Do not explain.
\par\endgroup
\paragraph{Paired images, paraphrase} Candidates \texttt{A B}\par
\begingroup\small\ttfamily\raggedright\hyphenpenalty=10000
Compare the two pulmonary nodules in the supplied axial CT crops. Image 1 contains the first nodule; image 2 contains the second nodule.\\
Which of the two nodules has more pronounced lobulation?\\
Lobulation is the degree of rounded convex bulges along the nodule contour.\\
lobulation: 1=none; 2=almost none; 3=moderate; 4=nearly marked; 5=marked.\\
A: Image \{a\}.\\
B: Image \{b\}.\\
Answer with exactly one letter, A or B. Do not explain.
\par\endgroup
\clearpage\prompttitle{3}{Derm7pt --- Atypical network}
\paragraph{Single image} Candidates \texttt{0 1}\par
\begingroup\small\ttfamily\raggedright\hyphenpenalty=10000
Assess the supplied dermoscopic image using visible features only. Does the lesion exhibit an atypical pigment network?\\
Definition: An atypical pigment network is positive. A typical pigment network or absence of a pigment network is negative for this concept.\\
Return exactly one character: 1 if the concept is present, or 0 if it is not present. No explanation or Markdown.
\par\endgroup
\paragraph{Paired images, original question} Candidates \texttt{A B}\par
\begingroup\small\ttfamily\raggedright\hyphenpenalty=10000
Compare the two supplied dermoscopic images. Image 1 shows the first lesion; image 2 shows the second lesion. Which lesion exhibits an atypical pigment network?\\
Definition: An atypical pigment network is positive. A typical pigment network or absence of a pigment network is negative for this concept.\\
A: Image \{a\}.\\
B: Image \{b\}.\\
Return exactly one letter, A or B. No explanation or Markdown.
\par\endgroup
\paragraph{Paired images, paraphrase} Candidates \texttt{A B}\par
\begingroup\small\ttfamily\raggedright\hyphenpenalty=10000
Compare the two supplied dermoscopic images. Image 1 shows the first lesion; image 2 shows the second lesion. Which of the two lesions shows an atypical pigment network?\\
Definition: An atypical pigment network is positive. A typical pigment network or absence of a pigment network is negative for this concept.\\
A: Image \{a\}.\\
B: Image \{b\}.\\
Return exactly one letter, A or B. No explanation or Markdown.
\par\endgroup
\clearpage\prompttitle{4}{Derm7pt --- Irregular pigmentation}
\paragraph{Single image} Candidates \texttt{0 1}\par
\begingroup\small\ttfamily\raggedright\hyphenpenalty=10000
Assess the supplied dermoscopic image using visible features only. Does the lesion exhibit irregular pigmentation?\\
Definition: Diffuse irregular or localized irregular pigmentation is positive. Regular pigmentation or absence of pigmentation is negative for this concept.\\
Return exactly one character: 1 if the concept is present, or 0 if it is not present. No explanation or Markdown.
\par\endgroup
\paragraph{Paired images, original question} Candidates \texttt{A B}\par
\begingroup\small\ttfamily\raggedright\hyphenpenalty=10000
Compare the two supplied dermoscopic images. Image 1 shows the first lesion; image 2 shows the second lesion. Which lesion exhibits irregular pigmentation?\\
Definition: Diffuse irregular or localized irregular pigmentation is positive. Regular pigmentation or absence of pigmentation is negative for this concept.\\
A: Image \{a\}.\\
B: Image \{b\}.\\
Return exactly one letter, A or B. No explanation or Markdown.
\par\endgroup
\paragraph{Paired images, paraphrase} Candidates \texttt{A B}\par
\begingroup\small\ttfamily\raggedright\hyphenpenalty=10000
Compare the two supplied dermoscopic images. Image 1 shows the first lesion; image 2 shows the second lesion. Which of the two lesions shows irregular pigmentation?\\
Definition: Diffuse irregular or localized irregular pigmentation is positive. Regular pigmentation or absence of pigmentation is negative for this concept.\\
A: Image \{a\}.\\
B: Image \{b\}.\\
Return exactly one letter, A or B. No explanation or Markdown.
\par\endgroup
\clearpage\prompttitle{5}{Derm7pt --- Irregular streaks}
\paragraph{Single image} Candidates \texttt{0 1}\par
\begingroup\small\ttfamily\raggedright\hyphenpenalty=10000
Assess the supplied dermoscopic image using visible features only. Does the lesion exhibit irregular streaks?\\
Definition: Irregular streaks are positive. Regular streaks or absence of streaks is negative for this concept.\\
Return exactly one character: 1 if the concept is present, or 0 if it is not present. No explanation or Markdown.
\par\endgroup
\paragraph{Paired images, original question} Candidates \texttt{A B}\par
\begingroup\small\ttfamily\raggedright\hyphenpenalty=10000
Compare the two supplied dermoscopic images. Image 1 shows the first lesion; image 2 shows the second lesion. Which lesion exhibits irregular streaks?\\
Definition: Irregular streaks are positive. Regular streaks or absence of streaks is negative for this concept.\\
A: Image \{a\}.\\
B: Image \{b\}.\\
Return exactly one letter, A or B. No explanation or Markdown.
\par\endgroup
\paragraph{Paired images, paraphrase} Candidates \texttt{A B}\par
\begingroup\small\ttfamily\raggedright\hyphenpenalty=10000
Compare the two supplied dermoscopic images. Image 1 shows the first lesion; image 2 shows the second lesion. Which of the two lesions shows irregular streaks?\\
Definition: Irregular streaks are positive. Regular streaks or absence of streaks is negative for this concept.\\
A: Image \{a\}.\\
B: Image \{b\}.\\
Return exactly one letter, A or B. No explanation or Markdown.
\par\endgroup
\clearpage\prompttitle{6}{Derm7pt --- Regression present}
\paragraph{Single image} Candidates \texttt{0 1}\par
\begingroup\small\ttfamily\raggedright\hyphenpenalty=10000
Assess the supplied dermoscopic image using visible features only. Does the lesion exhibit regression structures?\\
Definition: Regression structures, recorded as blue areas, white areas, or their combination, are positive. Absence of regression structures is negative.\\
Return exactly one character: 1 if the concept is present, or 0 if it is not present. No explanation or Markdown.
\par\endgroup
\paragraph{Paired images, original question} Candidates \texttt{A B}\par
\begingroup\small\ttfamily\raggedright\hyphenpenalty=10000
Compare the two supplied dermoscopic images. Image 1 shows the first lesion; image 2 shows the second lesion. Which lesion exhibits regression structures?\\
Definition: Regression structures, recorded as blue areas, white areas, or their combination, are positive. Absence of regression structures is negative.\\
A: Image \{a\}.\\
B: Image \{b\}.\\
Return exactly one letter, A or B. No explanation or Markdown.
\par\endgroup
\paragraph{Paired images, paraphrase} Candidates \texttt{A B}\par
\begingroup\small\ttfamily\raggedright\hyphenpenalty=10000
Compare the two supplied dermoscopic images. Image 1 shows the first lesion; image 2 shows the second lesion. Which of the two lesions shows regression structures?\\
Definition: Regression structures, recorded as blue areas, white areas, or their combination, are positive. Absence of regression structures is negative.\\
A: Image \{a\}.\\
B: Image \{b\}.\\
Return exactly one letter, A or B. No explanation or Markdown.
\par\endgroup
\clearpage\prompttitle{7}{BrEaST --- Irregular shape}
\paragraph{Single image} Candidates \texttt{0 1}\par
\begingroup\small\ttfamily\raggedright\hyphenpenalty=10000
Assess the supplied full breast ultrasound image using visible features only. Does the mass have an irregular shape?\\
Definition: An irregular mass shape is neither oval nor round. This describes the overall mass shape, separately from whether its boundary is circumscribed.\\
Return exactly one character: 1 if the concept is present, or 0 if it is not present. No explanation or Markdown.
\par\endgroup
\paragraph{Paired images, original question} Candidates \texttt{A B}\par
\begingroup\small\ttfamily\raggedright\hyphenpenalty=10000
Compare the two supplied full breast ultrasound images. Image 1 is the first image; image 2 is the second image. Which image shows a mass with an irregular shape?\\
Definition: An irregular mass shape is neither oval nor round. This describes the overall mass shape, separately from whether its boundary is circumscribed.\\
A: Image \{a\}.\\
B: Image \{b\}.\\
Return exactly one letter, A or B. No explanation or Markdown.
\par\endgroup
\paragraph{Paired images, paraphrase} Candidates \texttt{A B}\par
\begingroup\small\ttfamily\raggedright\hyphenpenalty=10000
Compare the two supplied full breast ultrasound images. Image 1 is the first image; image 2 is the second image. In which of the two images does the mass have an irregular shape?\\
Definition: An irregular mass shape is neither oval nor round. This describes the overall mass shape, separately from whether its boundary is circumscribed.\\
A: Image \{a\}.\\
B: Image \{b\}.\\
Return exactly one letter, A or B. No explanation or Markdown.
\par\endgroup
\clearpage\prompttitle{8}{BrEaST --- Non-circumscribed margin}
\paragraph{Single image} Candidates \texttt{0 1}\par
\begingroup\small\ttfamily\raggedright\hyphenpenalty=10000
Assess the supplied full breast ultrasound image using visible features only. Does the mass have a non-circumscribed margin?\\
Definition: A non-circumscribed mass margin is indistinct, angular, microlobulated, spiculated, or a recorded combination of these. A circumscribed margin is negative. This describes the boundary rather than the overall shape.\\
Return exactly one character: 1 if the concept is present, or 0 if it is not present. No explanation or Markdown.
\par\endgroup
\paragraph{Paired images, original question} Candidates \texttt{A B}\par
\begingroup\small\ttfamily\raggedright\hyphenpenalty=10000
Compare the two supplied full breast ultrasound images. Image 1 is the first image; image 2 is the second image. Which image shows a mass with a non-circumscribed margin?\\
Definition: A non-circumscribed mass margin is indistinct, angular, microlobulated, spiculated, or a recorded combination of these. A circumscribed margin is negative. This describes the boundary rather than the overall shape.\\
A: Image \{a\}.\\
B: Image \{b\}.\\
Return exactly one letter, A or B. No explanation or Markdown.
\par\endgroup
\paragraph{Paired images, paraphrase} Candidates \texttt{A B}\par
\begingroup\small\ttfamily\raggedright\hyphenpenalty=10000
Compare the two supplied full breast ultrasound images. Image 1 is the first image; image 2 is the second image. In which of the two images does the mass have a non-circumscribed margin?\\
Definition: A non-circumscribed mass margin is indistinct, angular, microlobulated, spiculated, or a recorded combination of these. A circumscribed margin is negative. This describes the boundary rather than the overall shape.\\
A: Image \{a\}.\\
B: Image \{b\}.\\
Return exactly one letter, A or B. No explanation or Markdown.
\par\endgroup
\clearpage\prompttitle{9}{BrEaST --- Posterior shadowing}
\paragraph{Single image} Candidates \texttt{0 1}\par
\begingroup\small\ttfamily\raggedright\hyphenpenalty=10000
Assess the supplied full breast ultrasound image using visible features only. Does the image show posterior acoustic shadowing behind the mass?\\
Definition: Posterior acoustic shadowing means reduced ultrasound echoes behind the mass relative to adjacent tissue at comparable depth. The binary task distinguishes shadowing from no posterior feature; enhancement and combined posterior patterns are outside the selected label mapping.\\
Return exactly one character: 1 if the concept is present, or 0 if it is not present. No explanation or Markdown.
\par\endgroup
\paragraph{Paired images, original question} Candidates \texttt{A B}\par
\begingroup\small\ttfamily\raggedright\hyphenpenalty=10000
Compare the two supplied full breast ultrasound images. Image 1 is the first image; image 2 is the second image. Which image shows posterior acoustic shadowing behind the mass?\\
Definition: Posterior acoustic shadowing means reduced ultrasound echoes behind the mass relative to adjacent tissue at comparable depth. The binary task distinguishes shadowing from no posterior feature; enhancement and combined posterior patterns are outside the selected label mapping.\\
A: Image \{a\}.\\
B: Image \{b\}.\\
Return exactly one letter, A or B. No explanation or Markdown.
\par\endgroup
\paragraph{Paired images, paraphrase} Candidates \texttt{A B}\par
\begingroup\small\ttfamily\raggedright\hyphenpenalty=10000
Compare the two supplied full breast ultrasound images. Image 1 is the first image; image 2 is the second image. In which of the two images is posterior acoustic shadowing visible behind the mass?\\
Definition: Posterior acoustic shadowing means reduced ultrasound echoes behind the mass relative to adjacent tissue at comparable depth. The binary task distinguishes shadowing from no posterior feature; enhancement and combined posterior patterns are outside the selected label mapping.\\
A: Image \{a\}.\\
B: Image \{b\}.\\
Return exactly one letter, A or B. No explanation or Markdown.
\par\endgroup
\clearpage\prompttitle{10}{BrEaST --- Calcification presence}
\paragraph{Single image} Candidates \texttt{0 1}\par
\begingroup\small\ttfamily\raggedright\hyphenpenalty=10000
Assess the supplied full breast ultrasound image using visible features only. Does the ultrasound image show calcifications?\\
Definition: Calcification presence is an image-level finding: calcifications may be recorded in a mass or intraductally. Do not restrict the question to calcifications inside the index mass. No recorded calcifications is negative; an indefinable finding is outside the selected label mapping.\\
Return exactly one character: 1 if the concept is present, or 0 if it is not present. No explanation or Markdown.
\par\endgroup
\paragraph{Paired images, original question} Candidates \texttt{A B}\par
\begingroup\small\ttfamily\raggedright\hyphenpenalty=10000
Compare the two supplied full breast ultrasound images. Image 1 is the first image; image 2 is the second image. Which ultrasound image shows calcifications?\\
Definition: Calcification presence is an image-level finding: calcifications may be recorded in a mass or intraductally. Do not restrict the question to calcifications inside the index mass. No recorded calcifications is negative; an indefinable finding is outside the selected label mapping.\\
A: Image \{a\}.\\
B: Image \{b\}.\\
Return exactly one letter, A or B. No explanation or Markdown.
\par\endgroup
\paragraph{Paired images, paraphrase} Candidates \texttt{A B}\par
\begingroup\small\ttfamily\raggedright\hyphenpenalty=10000
Compare the two supplied full breast ultrasound images. Image 1 is the first image; image 2 is the second image. In which of the two ultrasound images are calcifications visible?\\
Definition: Calcification presence is an image-level finding: calcifications may be recorded in a mass or intraductally. Do not restrict the question to calcifications inside the index mass. No recorded calcifications is negative; an indefinable finding is outside the selected label mapping.\\
A: Image \{a\}.\\
B: Image \{b\}.\\
Return exactly one letter, A or B. No explanation or Markdown.
\par\endgroup
\endgroup
\end{document}